%% file: arxiv.tex
\documentclass{article}
\usepackage[utf8]{inputenc}
\usepackage[T1]{fontenc}
\usepackage{microtype}

\usepackage{amsmath,amsfonts,amssymb}
\usepackage{amsthm}
\usepackage{bm}
\usepackage{bbm}
\usepackage{nicefrac}
\usepackage{dsfont}

\usepackage{graphicx}
\usepackage{caption}
\usepackage{booktabs}
\usepackage{tabulary,multirow}
\usepackage{makecell}
\usepackage{tabularx}
\usepackage{tablefootnote}
\usepackage{array}
\usepackage{subcaption}

\usepackage{enumitem}
\usepackage{algorithm}
\usepackage{algorithmic}
\usepackage{thm-restate}

\usepackage[margin=1in]{geometry}
\usepackage{parskip}
\usepackage{authblk}
\usepackage{tcolorbox}

\usepackage[hyphens]{url}
\usepackage{hyperref}
\usepackage{natbib}

\usepackage{xcolor}

\usepackage
{natbib}

\theoremstyle{definition}
\newtheorem{definition}{Definition}[section]
\newtheorem{lemma}{Lemma}[section]

\newtheorem{remark}{Remark}     
\newtheorem{theorem}{Theorem}

\input{preamble2.tex}

\date{}
\title{Trust-Aware Recommenders in Multi-Armed Bandits}
\author{
  Lee Cohen\thanks{Stanford University. Email: \href{mailto:leecohencs@gmail.com}{\nolinkurl{leecohencs@gmail.com}}.}\hspace*{1cm}
  Connie Hong\thanks{University of Maryland. Work done while previously at Stanford University.
  Email: \href{mailto:conniehg@umd.edu }{\nolinkurl{conniehg@umd.edu }}.}\hspace*{1cm}
  Sigal Oren\thanks{The Stein Faculty of Computer and Information Science, Ben-Gurion University of the Negev. 
  Email: \href{mailto:conniehg@stanford.edu }{\nolinkurl{sigal3@gmail.com }}.}\hspace*{1cm}
  }
\begin{document}

\maketitle
\input{paper}

\end{document}

%% file: preamble2.tex
\usepackage{cleveref}
\usepackage{bm}
\usepackage{mathtools}      

\newcommand{\one}[1][]{\mathds{1}
    \ifthenelse{\equal{#1}{}}
        {}              
        {\brackets{#1}} 
}

\newcommand{\brackets}[1]{\left[ #1 \right]}

\newtheorem{fact}{Fact}

%% file: paper.tex
\maketitle

\begin{abstract}
    Many settings involve repeated interaction between a human and an AI agent, in which the AI recommends actions and the human decides whether to follow them. Prior work has studied how the AI should adapt its recommendations to the human’s learning process. We focus on another central component of this interaction: trust. We introduce a multi-armed bandit model in which a human follows recommendations with a probability determined by their trust, which evolves according to the outcomes of past recommendations. We show that trust-blind versions of UCB, MOSS, and Thompson Sampling recommenders can cause trust to collapse with positive probability, leading to linear regret. We then introduce a trust-aware policy that temporarily aligns with the human’s preferred action when trust is low. We derive a general regret upper bound in terms of the behavior of the base recommender and show that, for UCB, MOSS, and Thompson Sampling, the trust-aware policy retains the standard dependence on the time horizon.  
\end{abstract}

\section{Introduction}
\label{sec:intro}
\input{introduction}

\subsection{Related Work}
\paragraph{Human Learning in AI-Assisted Decision Making.}
Prior work studies how algorithmic advice affects a human who learns
from repeated interactions
\citep{Noti_2025,pandya2019human,chan2019assistive}.
In particular, \citet{Noti_2025} study how an algorithm should select
information for a learning human, while
\citet{bordt2022bandit} model human--machine decision making as a
two-player learning problem. These works do not model an evolving trust
state that determines whether the human follows the algorithm's
recommendation.

\subsubsection{Trust in Algorithmic Settings.}

Trust affects whether humans rely on algorithmic advice in domains
including AI-assisted decision making, online platforms, and
human--robot interaction. In AI-assisted decision making,
\citet{Zhuoyan-human-trust} model trust as a latent state that evolves
over repeated interactions and affects the human's reliance on the AI
\citep[see also][]{gonzalez2026toward}. In an online-platform setting,
\citet{jalaly2017learningtrustauctionmarkets} study whether advertisers
follow bids recommended by Zillow. They find that a significant
proportion deviate from the recommendation: among those who
deviate, roughly half incur greater regret than they would have incurred
by following it. Trust has also been studied  in
human--robot interaction
\citep{williams_robot_trust,chentrust,kox_trust_violation}. For example,
\citet{chentrust} model human trust as a latent state in a partially
observable Markov decision process and plan robot actions that
account for their effects on trust.

\subsubsection{Multi-armed Bandits.}

For general background on multi-armed bandits, we refer the reader to
\citet{slivkins2024introductionmultiarmedbandits} and
\citet{lattimore2020bandit}. Our analysis builds on standard tools and
proof techniques from this literature, adapting the regret analyses of
classical bandit algorithms to a setting in which the recommended and
observed arms may differ.

Our work is also related to extensions of
multi-armed bandits in which a recommender influences but does not
directly control the action taken
\citep{KremerMP13, mansour2019bayesianincentivecompatiblebanditexploration, CohenM19, MansourSSW22,
Zhou_2025_nah_bandit, ChakarovCS26}, work on user departure following
unfavorable outcomes
\citep{benporat2024modelingattritionrecommendersystems} and
principal--agent bandits in which the principal influences arm choice
through incentives
\citep{scheid2024incentivizedlearningprincipalagentbandit,
dogan2023repeatedprincipalagentgamesunobserved, wangpayments}.

The closest paper is \citet{cai2024minimax}, who also study dynamic
trust in a bandit model. Their model assumes a fixed, unobserved trust set containing an optimal arm, whereas in our model both the human's preferred arm and trust evolve through observed rewards: in Appendix~\ref{app:discussion}, we discuss how our trust model changes the regret analysis.

\section{Model Formulation}
\label{sec:model}
We model the interaction between a human and an algorithmic recommender as a stochastic \(K\)-armed bandit problem. Each arm \(i\in[K]\) has an unknown Bernoulli reward distribution with mean \(\mu_i\in[0,1]\). For each arm $i$, rewards \(r_{i,t}\) are drawn i.i.d. from \(\mathrm{Bernoulli}(\mu_i)\) independently across arms.


To initialize the human's empirical estimates and the recommender's bandit policy, each arm \(i\in[K]\) is pulled once, yielding a reward $r_{i,0}$ that is observed by both the human and the recommender. We then consider $T$ rounds of interaction between the human and recommender, indexed by $t \in [T]$: in essence, we define $T$ to be the \textit{interaction horizon}. The complete procedure hence consists of $K+T$ rounds.

At each round \(t\), the human has a preferred arm \(a_t^h\in[K]\), maximizing the current estimated mean. The recommender has a preferred arm
$a_t^a$ based on its base bandit policy, i.e. the arm it would select without a human intermediary. The arm recommended to the human, denoted by $a_t^r$, may differ from the base policy's choice $a_t^a$.
The final human-pulled arm is then denoted by \(a_t^c\), where $a_t^c\in\{a_t^r,a_t^h\}$, for which the reward $r_t:=r_{a_t^c,t}$ is then observed.

Let $\mathcal H_0:=(r_{i,0}:i\in[K])$ denote the information obtained during initialization. For each $t\in[T]$, then
\[
\mathcal H_t
:=
(
\mathcal H_0, 
\left(
a_s^a,a_s^h,a_s^c, a_s^r, r_s
\right)_{s=1}^t
)
\]
denote the history through interaction round $t$.

Throughout the analysis, we assume that the optimal arm is unique. Without loss of generality, let arm \(1\) be optimal, so that \(\mu_1>\mu_i\) for all \(i\neq 1\).
The suboptimality gap of arm \(i\) is then $\Delta_i := \mu_1-\mu_i$ where $\Delta_1 = 0$. As in a standard bandit setting, the objective is to minimize the expected cumulative regret incurred over the (T)-round interaction horizon together with the (K) initialization pulls.
\[
    \mathbb{E}[R(T)], \quad \text{where} \quad R(T)
    :=
    \sum_{i =2}^K \Delta_i n_i(T).
\]
and where \(n_i(t):=1+\sum_{s=1}^t \mathbf{1}\{a_s^c=i\}\) is the total number of pulls of arm i through interaction round \(t\), including its initialization pull. We also set $n_i(0):=1$ as there always exists one initialization pull of every arm $i$. The expectation is over reward randomness, recommender randomness, and any randomness in the final chosen arms at time $t$ (i.e. $a_t^c$). After round $t$, the corresponding empirical mean is then:
\[
    \widehat\mu_i(t)
    :=
    \frac{
        r_{i, 0}+\sum_{s=1}^t r_{i, s} \mathbf 1\{a_s^c=i\}
    }{
        n_i(t)
    }.
\]
These empirical means shape the human's preferred arm $a_{t+1}^h$,
the recommended arm $a_{t+1}^r$, and the final choice $a_{t+1}^c$.

\subsection{Recommender Policies.}
\label{sec:recommender_policies}
A recommender policy $\pi_t(\cdot\mid \mathcal{H}_{t-1})$ 
specifies a distribution over arms conditional on the history $\mathcal{H}_{t-1}$. At round $t$, the recommender's preferred arm $a_t^a$ is drawn according to $a_t^a\sim \pi_t(\cdot\mid \mathcal{H}_{t-1})$.

We consider the following three choices of the base recommender policy used to determine the recommender's preferred arm \(a_t^a\): UCB, MOSS, and Thompson Sampling. For Thompson sampling, $\pi_t(\cdot\mid \mathcal{H}_{t-1})$ is generally nondegenerate, whereas for UCB and MOSS, $\pi_t(\cdot\mid \mathcal{H}_{t-1})$ is a point mass once $\mathcal{H}_{t-1}$ and the tie-breaking rule are fixed. 

\textit{UCB.} At round $t$, the recommender prefers the arm with the highest UCB index, i.e.
\begin{align*}
a_t^a
\in
\arg\max_{i\in[K]} 
\widehat{\mu}_i(t-1)
+
2\sqrt{
\frac{\ln T}
{n_i(t-1)}
}
\end{align*}

\textit{MOSS.} We also consider a MOSS recommender policy, which obtains optimal problem-independent regret guarantees in a classical MAB setting.
Namely, MOSS prefers $a_t^a$ that has the highest MOSS index, i.e. $a_t^a$ is selected from:
\begin{align*}
\arg\max_{i\in[K]}
\widehat{\mu}_i(t-1)
+
\sqrt{
\frac{4}{n_i(t-1)}
\ln^+\left(
\frac{T}{K n_i(t-1)}
\right)
}
\end{align*}
where $\ln^+(x):=\max\{\ln x,0\}$.

\textit{Thompson Sampling with Beta Priors.}
At round $t$, the recommender independently samples
\[\theta_i(t)\sim\operatorname{Beta}\bigl(S_i(t-1)+1,F_i(t-1)+1\bigr),\quad \forall i\in[K]\]
where $S_i(t-1)$ and $F_i(t-1)$ denotes the numbers of success and failures, respectively, of arm $i$ until time $t-1$. The recommended arm $a_t^a$ is then selected by:
\[a_t^a\in\arg\max_{i\in[K]}\theta_i(t)\]

\subsection{Human's Policy.} At each round \(t\), the human's preferred arm is the arm with the largest empirical mean based on the information available up to round \(t-1\), with ties broken in favor of the smallest-indexed arm:
\[
    a_t^h := \min\left(\arg\max_{i\in[K]} \widehat{\mu}_i(t-1)\right)
\]

This greedy rule is meant to capture a simple, experience-driven human decision rule. As a result, the human may prematurely favor arms that appear good early on.

\paragraph{Interaction and Trust.}
At each round \(t\), the human receives a recommendation \(a_t^r\). We model the human's willingness to follow this recommendation through a trust parameter \(\tau_t\), representing trust at the beginning of round \(t\). If \(a_t^r\neq a_t^h\), the human follows the recommendation with probability \(\tau_t\) and selects their preferred arm otherwise:
\[
\mathbb{P}(a_t^c=a_t^r\mid 
a_t^r \neq a_t^h, \mathcal H_{t-1}, Z_t)=\tau_t.
\]
where $Z_t$ denotes any current random draws at step $t$ to form $a_t^a$.  If \(a_t^r=a_t^h\), the recommended arm is selected. After each round, \(\tau_{t+1}\) is updated based on whether the recommended and preferred arms agree, whether the recommendation is followed, and the realized reward.
\paragraph{Trust Update Mechanism.} 
\label{sec:trust-update}
We assume that the human tends to trust a recommender more when its recommendation agrees with their own assessment, since such agreement validates the human's judgment. Thus, when the recommended and preferred arms agree, trust increases, and it increases more when the realized reward is \(1\) than when it is \(0\). When the human follows a recommendation that differs from their preferred arm, trust increases if the realized reward is \(1\), as the favorable outcome supports the recommender's assessment, but decreases if it is \(0\), as the recommendation led the human away from their preferred choice and resulted in a poor outcome. If the human rejects the recommendation, trust remains constant. These principles are summarized in \Cref{alg:trust_update}, where
$\eta \in (0,\tfrac{1}{2}]$ determines the step size for trust updates.

\begin{algorithm}[tb]
\caption{TrustUpdate($\tau_t, a_t^r, a_t^h, a_t^c, r_{a_t^c, t}$)}
\label{alg:trust_update}
\textbf{Input}: Fix parameters of trust-step size $\eta\in(0,\frac{1}{2}]$, and input current trust \(\tau_t\), recommended arm \(a_t^r\), human arm \(a_t^h\), chosen arm \(a_t^c\), reward \(r_t\).\\
\textbf{Output}: Updated trust \(\tau_{t+1}\)
\begin{algorithmic}[1] 
    \IF{\(\tau_t = 0\)}
        \STATE \(\tau_{t+1} \gets 0\)
    \ELSE
        \IF{\(a_t^r = a_t^h\)}
            \IF{\(r_t = 1\)}
                \STATE \(\tau_{t+1} \gets \min(\tau_t + 2\eta, 1)\)
            \ELSIF{\(r_t = 0\)}
                \STATE \(\tau_{t+1} \gets \min(\tau_t + \eta, 1)\)
            \ENDIF
        \ELSIF{\(a_t^c = a_t^r \neq a_t^h\)}
            \IF{\(r_t = 1\)}
                \STATE \(\tau_{t+1} \gets \min(\tau_t + 2\eta, 1)\)
            \ELSIF{\(r_t = 0\)}
                \STATE \(\tau_{t+1} \gets \max(0, \tau_t - 2\eta)\)
            \ENDIF
        \ELSE
            \STATE \(\tau_{t+1} \gets \tau_t\) 
        \ENDIF
    \ENDIF
    \STATE \textbf{return} \(\tau_{t+1}\)
\end{algorithmic}
\end{algorithm}

We assume that zero is an absorbing state for trust, so if \(\tau_t=0\) at some \(t\), then \(\tau_k=0\) for all \(k\geq t\). This modeling choice captures situations in which, after sufficiently poor experiences with a recommender, the human stops considering its recommendations altogether. Related reductions in reliance on algorithmic recommendations have been observed in settings ranging from algorithmic decision support \citep{dietvorst2015algorithm} to mobile applications \citep{disuse_in_apps}. A similar absorbing state appears in models of user attrition, where users
permanently depart after unsatisfactory recommendations 
\citep{benporat2024modelingattritionrecommendersystems}. In our model, by contrast, the human continues to
act after trust collapses but no longer follows the recommender. Thus, a trust-aware recommender must prevent trust from reaching zero, since it cannot be rebuilt afterward.

\section{Trust-Blind Suboptimality}
\label{sec:results_linear_regret}

A natural baseline is to apply the base bandit recommender while
ignoring trust. We denote this setup as a trust-blind protocol, in which
the recommender always recommends its \textit{own} preferred arm
(i.e., $a_t^r=a_t^a$ for all $t\in[T]$). One might expect that, as
trust reflects the perceived quality of the recommender's performance,
the standard regret guarantees of the base recommender policy would suffice.
However, as shown in
\Cref{thm:trust-blind-linear-informal}, with positive probability trust
collapses while the human prefers a suboptimal arm; once this occurs,
the human continues selecting that arm and the resulting regret is
linear.

\begin{theorem}[Trust-Blind Recommenders Can Incur Linear Regret, Informal]
\label{thm:trust-blind-linear-informal}
Fix $\eta \in (0,\tfrac{1}{2}]$ and let $\tau_1 = 2\eta$.
For each base recommender $\pi \in \{\mathrm{UCB},\mathrm{MOSS}, \mathrm{TS}\}$,
there exists a 2-armed Bernoulli bandit instance on which the trust-blind
version of $\pi$ incurs linear expected regret when interacting with
the human:
\[
    \mathbb{E}[R(T)] = \Omega(T).
\]
\end{theorem}


\noindent
\textit{Proof Outline.}
Consider an instance with means $\mu_1 = 0.8,$ and $\mu_2=0.2$,
along with the initialization event: $E_{init}:=\{r_{1, 0}=0;r_{2,0}=1\}$. Recall that $r_{i, 0}$ denotes the reward for arm $i$ observed in the $K$ initialization rounds (here $K=2$).

Note that $E_{\mathrm{init}}$ ensures that the human prefers the suboptimal arm at the start of the recommender-human interactions. For each of the three recommender policies, we then identify a positive-probability sequence of recommendations, chosen arms, and rewards under the trust-blind protocol that causes trust to collapse to zero while the human still prefers arm $2$. We finally show that, on this event, the human continues choosing the suboptimal arm in every subsequent round, leading to linear regret (refer to Appendix~\ref{appendix:trust-blind} for the full trust-blind protocol, and resulting theorems and proofs). 

Due to the failure of the trust-blind protocol, the standard exploration–exploitation tradeoff is insufficient. One must also account for how exploratory recommenders and their outcomes affect trust, preventing adverse sequences from driving trust to zero.

\section{Trust-Aware Recommender Protocol}\label{subsec:Trust-Aware-template}
\label{sec:trust_aware}
To avoid the above failure, we introduce
a trust-aware modification that can be applied to any base bandit recommender.

At each round \(t\), recall that $a_t^a$ denotes the arm preferred by the base recommendation policy, and $a_t^h$ represents the arm preferred by the human: the trust-aware recommender then selects \(a_t^r\) according to the following threshold rule
\[
    a_t^r
    =
    \begin{cases}
        a_t^a, & \text{if } \tau_t>\tau_{\min},\\
        a_t^h, & \text{if } \tau_t\leq \tau_{\min}.
    \end{cases}
\]
where $\tau_{\min}\in(0,1]$ is a fixed threshold. Thus, when trust is high, the recommender follows the base bandit policy; when trust is low, it temporarily aligns its recommendation with the human's preference. 

The motivation for this modification is simple: when trust is low, the recommender temporarily ignores its  base recommendation and instead
recommends the human's preferred arm, so that \(a_t^r=a_t^h\).
This forces agreement between the recommender and the human. Under the trust update rule, each such argreement round satisfies $\tau_{t+1} \geq \min\{\tau_t + \eta, 1\}$, when $\tau_t>0$. As a result, the system maintains a strictly positive probability that future recommendations are accepted. This nonzero acceptance probability is what preserves adequate exploration by the base recommender policy, which we will show in the following section, then avoids the worst-case linear-regret failure of trust-blind recommender.\footnote{Refer to Appendix~\ref{sec:trust_aware_general_alg} for the complete Trust-Aware protocol.
} Next, we establish a general regret bound for the trust-aware protocol
and specialize it to UCB, MOSS, and Thompson sampling. 
\subsection{A General Regret Bound}
\label{subsec:general-regret-decomposition}
To express the regret of the trust-aware protocol in terms of the regret
contribution of the base recommender, we introduce the term $A_T$,
defined as:
\begin{align*}
    A_T := \mathbb{E}[\sum_{i=2}^K\Delta_i \sum_{t=1}^T \mathbf{1}(a_t^c = i, a_t^a=i, \tau_t > \tau_{\min})]
\end{align*} 
Intuitively, $A_T$ denotes the regret incurred on high-trust rounds in which the human follows the recommendation. On these rounds, the regret is governed by the arm selected by the base recommender policy, allowing us to build on the standard regret analysis techniques of these policies.

The remaining regret of the trust-aware protocol arises from two sources: high-trust rounds on which the human rejects the recommendation in favor of the preferred arm (w.p. $1-\tau_t$), and low-trust rounds on which the recommendation is determined by the human’s preferred arm.

These two sources of regret are hence incorporated into the following upper regret bound for the Trust-Aware protocol.

\begin{theorem}[General Trust-Aware Protocol Regret Bound]
\label{thm:general_regret}
Suppose that $\tau_1>0$, $\eta \in (0, \frac{1}{4}]$, and
$\tau_{\min}\in[2\eta,1-2\eta]$. Then, on any $K$-armed Bernoulli
bandit instance, the Trust-Aware Protocol, chosen with any base-recommender policy, satisfies
$$
\mathbb{E}[R(T)]
\leq
K+C_\tau+\alpha_\tau A_T+\beta_\tau G_T,
$$
where
$$
C_\tau:=\left\lceil\frac{\tau_{\min}}{\eta}\right\rceil;
\alpha_\tau:=2+\frac{1}{\tau_{\min}};
\beta_\tau:=3+\frac{1}{\tau_{\min}}
$$
and
\begin{align*}
&G_T
:=
\min\left\{
\sum_{(i,j)\in\mathcal P}\frac{2}{\gamma_{ij}},
\sqrt{2KT}
\right\}, \quad \gamma_{ij}:=\mu_j-\mu_i \\
&\mathcal P
:=
\left\{
(i,j)\in[K]^2:\gamma_{ij}>0
\right\}
\end{align*}
\end{theorem}
We now highlight three key features of the above regret upper bound, and describe their significance below. After introducing the recommender-policy dependent results, we later explain their origins in the proof of \Cref{thm:general_regret}.

\begin{enumerate}
    \item \textbf{Dependence on the Horizon $T$:} The additional disagreement contribution satisfies
    $$
    G_T
    =
    \min\left\{
    \sum_{(i,j)\in\mathcal P}\frac{2}{\gamma_{ij}},
    \sqrt{2KT}
    \right\}.
    $$
    For any fixed bandit instance, the first term is independent of $T$, so 
    the asymptotic dependence on the horizon is determined by the base recommender contribution $A_T$. Alternatively, the second term corresponds to a problem-independent bound $G_T=O(\sqrt{KT})$. Consequently, for the recommender policies considered in this work, the trust-aware protocol preserves their principal dependence on $T$, up to trust-dependent
    multiplicative factors and the initialization term $K$.

    \item \textbf{Suboptimality Gap-Dependent Terms:} The trust-aware protocol incurs an additional pairwise term
    $$ \sum_{(i,j)\in\mathcal P}\gamma_{ij}^{-1}
    $$
    multiplied by constants depending only on $\tau_{\min}$ (the minimum trust threshold). We can infer this term, which is independent of T, to be an artifact from disagreement in this human-AI model formulation.
    
    \item \textbf{Trust-Aware Terms:} For fixed $\eta$,   increasing $\tau_{min}$ first weakly increases $C_\tau$: this term bounds the length of the initial low-trust block (i.e. if $\tau_1 \leq \tau_{min}$) and is independent of $T$. More importantly, increasing $\tau_{min}$ also reduces $\alpha_\tau$, the multiplicative factor on $A_T$ that arises from rejected high-trust recommendations, and the contribution of $\beta_\tau G_T$, which bounds the regret arising from the human's suboptimal preference.
\end{enumerate}

\subsection{Recommender-Policy Dependent Regret Bounds}
\label{subsec:recommender_specific}
The general regret bound in \Cref{thm:general_regret} separates the trust-dependent cost of the interaction from the regret contribution $A_T$ of the base recommender policy. Substituting the policy-specific bounds on $A_T$ into \Cref{thm:general_regret} yields regret guarantees for the trust-aware protocols adapted to UCB, MOSS, and Thompson sampling, denoted by:
\[\mathbb{E}[R_{\text{UCB}}(T)], \mathbb{E}[R_{\text{MOSS}}(T)], \mathbb{E}[R_{\text{TS}}(T)].\]

The standard regret bounds of the base recommenders do not directly apply to $A_T$ under the trust-aware protocol. For UCB and MOSS, $A_T$ counts rounds with strictly increasing, but not necessarily consecutive, pull counts of each arm. For Thompson sampling, a recommended optimal arm is chosen with probability at least 
$\tau_{\min}$ on high-trust rounds, introducing an additional $1/\tau_{\min}$ factor in the bound on $A_T$. We state these recommender-specific results below.

\begin{theorem}[Trust-Aware UCB Based Regret Bound]
\label{thm:ucb_trust_aware}
Suppose that the Trust-Aware Protocol is used with UCB as the base recommender, under the conditions of \Cref{thm:general_regret}. Then:
\begin{align*}
    \mathbb{E}[R_{UCB}(T)] \leq&\alpha_\tau (3\sum_{i=2}^K\Delta_i+16\ln T
    \sum_{i=2}^K\frac{1}{\Delta_i})\\
    &+K+C_\tau+\beta_\tau G_T
\end{align*}

Consequently, for every fixed bandit instance,
$$
\mathbb{E}[R_{\mathrm{UCB}}(T)]
= O\!\left( \sum_{i=2}^{K} \frac{\ln T}{\Delta_i} \right),
$$
where the order notation suppresses dependence on $\tau_{\min}$.

\end{theorem}
\begin{theorem}[Trust-Aware MOSS Based Regret Bound]
\label{thm:moss_trust_aware}
Suppose that the Trust-Aware Protocol is used with MOSS as the
base recommender, under the conditions of \Cref{thm:general_regret}. Then:
\begin{align*}
    \mathbb{E}[R_{MOSS}(T)] \leq&\alpha_\tau (39\sqrt{KT}+\sum_{i=2}^K\Delta_i)\\
    &+K+C_\tau+\beta_\tau G_T
\end{align*}
In particular, if $T\geq K$, then
    $$
    \mathbb{E}[R_{\mathrm{MOSS}}(T)]
    \leq
    C_\tau + (87+\frac{42}{\tau_{\min}})\sqrt{KT}
    $$
Consequently:
\begin{align*}
   \mathbb{E}[R_{\mathrm{MOSS}}(T)]
    =
    O_{\tau_{\min},\eta}(\sqrt{KT})
\end{align*}
where the order notation suppresses dependence on the \textit{trust}-based constants of $\tau_{\min}$ and $\eta$.
\end{theorem}

\begin{theorem}[Trust-Aware TS Based Regret Bound]
\label{thm:ts_trust_aware} Suppose that the Trust-Aware Protocol is used with Thompson Sampling as the base recommender, under the conditions of \Cref{thm:general_regret}. Then, when $\mu_1<1$ and $\forall \varepsilon'\in(0,3)$:
    \begin{align*}
    \mathbb{E}[R_{\mathrm{TS}}(T)]
    &\leq O_{\boldsymbol{\mu},K,\tau_{\min},\varepsilon'}(1)+
    K+C_\tau
    +
    \beta_\tau G_T\\
   &+ \alpha_\tau(1+\varepsilon')\ln T
    \sum_{i=2}^K
    \frac{\Delta_i}{d(\mu_i,\mu_1)}
    \end{align*}
    Hence,
     $$
    \limsup_{T\to\infty}
    \frac{\mathbb{E}[R_{\mathrm{TS}}(T)]}{\ln T}
    \leq
    \alpha_\tau
    \sum_{i=2}^K
    \frac{\Delta_i}{d(\mu_i,\mu_1)}.
    $$
    where $d(a, b)$ describes the KL-divergence between 2 binary probability distributions with success probabilities $a,b$.
\end{theorem}
Full proofs for these 3 results can be found in Appendix~\ref{app:trust_aware_recommender_specific}. In summary, the trust-aware protocol preserves the principal regret rate of each base recommender up to trust-dependent parameters. Specifically, the standard time-dependence for each base recommender policy term is preserved by its $A_T$ regret contribution, assuming that all problem-dependent terms of $(\mu_i, \Delta_i, \ldots)$ are treated as constants. Notably, trust-aware UCB retains logarithmic instance-dependent regret (\Cref{thm:ucb_trust_aware}), trust-aware MOSS retains the classical problem-independent upper-bound dependence on $\sqrt{KT}$ (\Cref{thm:moss_trust_aware}), and
trust-aware Thompson sampling retains the Lai-Robbins logarithmic rate up to the multiplicative factor $\alpha_\tau:=2+\frac{1}{\tau_{\min}}$ (\Cref{thm:ts_trust_aware}).
\subsection{Trust-Aware Regret Analysis: Proof of \Cref{thm:general_regret}}
\label{sec:general_proof}
Recall that the preceding algorithm-specific guarantees are obtained by applying \Cref{thm:general_regret} to the corresponding regret bounds derived from UCB, MOSS, and Thompson Sampling with respect to the term $A_T$. We now return to the general trust-aware regret of \Cref{thm:general_regret} and explain the decomposition needed to derive our final results.

The subsequent proof decomposes the pulls of each arm into high-trust and low-trust rounds. This decomposition is necessary because, unlike in a standard bandit model, the arm proposed by the base recommender policy is not always chosen. In particular, during low-trust rounds, the Trust-Aware protocol recommends the human’s preferred arm rather than the arm proposed by the base recommender policy. On high-trust rounds, we first distinguish between rounds on which the recommendation is chosen,
\[\mathbf{1}(a_t^c=i, a_t^a=i, \tau_t > \tau_{\min})\]
and on rounds on which it is rejected:
\[\mathbf{1}(a_t^c=i, a_t^a\neq i,  \tau_t > \tau_{\min})\]

The regret from the former rounds is governed by the performance of the base recommender policy. Similar to the low-trust rounds, the latter contribution must again be bounded separately, since the chosen arm is the human’s preferred arm rather than the recommended arm. To control the high-trust rejection term, the proof then uses the following property of the Trust-Aware protocol.

\begin{lemma}[Acceptance-charging inequality]
\label{lem:acceptance-charging}
Fix two distinct arms \(i,j\in[K]\), and for every round \(t\), define:
$$B_t^{ij} := \mathbf 1\{
        a_t^h=i,\;
        a_t^a=j,\;
        \tau_t>\tau_{\min}
\}$$
and $X_t^j:=\mathbf 1\{a_t^c=j\}$. Let \(w_t^{ij}\geq0\) be any constant or random variable measurable with respect to the filtration \(\mathcal F_t^-\), where $\mathcal F_t^-
    :=
    \sigma\!\left(
        \mathcal{H}_{t-1},
        a_t^h,
        a_t^a,
        \tau_t
    \right)$.
Then, via the Trust-Aware protocol, we have that:
\begin{align*}
    \mathbb E\left[
        \sum_{t=1}^T
        w_t^{ij}B_t^{ij}(1-X_t^j)
    \right]\leq
    \frac{1-\tau_{\min}}{\tau_{\min}}
    \mathbb E\left[
        \sum_{t=1}^T
        w_t^{ij}B_t^{ij}X_t^j.
    \right]
\end{align*}
\end{lemma}
On a high-trust disagreement round with preferred arm $i$ and recommended
arm $j$, applying \Cref{lem:acceptance-charging} with
$w_t^{ij}=\Delta_j$ maps the $\Delta_j$  component of the regret incurred when recommendation $j$ is rejected (and hence the preferred arm $i$ is pulled) to corresponding rounds on which $j$ is accepted and chosen. Any remaining difference between $\Delta_i$ and $\Delta_j$ is then covered by the remaining gap-based terms of $\gamma_{ij}$. Indeed, on
$B_t^{ij}X_t^j=1$, we have $
a_t^c=a_t^a=j$ and $\tau_t>\tau_{\min}$,
so the right-hand side of the acceptance-charging inequality is bounded
by a weighted version of $A_T$. 
A related argument is used to control the low-trust contribution.
Every low-trust block, except possibly an initial block beginning at $t=1$, is also triggered by a preceding high-trust disagreement round in which $B_t^{ij}X_t^j=1$ for some $i\neq j$ and after which trust falls to or below $\tau_{\min}$. Under the Trust-Aware protocol and the stated assumptions on \(\eta\) and \(\tau_{\min}\), every low-trust block that begins after round \(1\) lasts at most two rounds. If round \(1\) is a low-trust round, the initial block lasts at most \(C_\tau\) rounds. 
Restricting to Bernoulli instances (in which $\Delta_i \leq 1$ for all $i \in [K]$), the regret
incurred within a low-trust block can therefore be associated to the
high-trust boundary event that caused entry into the block, up to a factor 2. 
Notably, with the help of \Cref{lem:acceptance-charging}, we then establish the following bounds on the regret contributions from high-trust rejection rounds and low-trust rounds.

\begin{lemma}[Regret Bound on High Trust Rejections:]
\label{lem:high_trust_regret_rejections}
    Under the Trust-Aware protocol, consider the regret corresponding to the high-trust rounds:
    $$ R_{H,D}(T):= \sum_{i=1}^K \Delta_i \sum_{t=1}^T \mathbf{1}(a_t^c=i, a_t^a\neq i, \tau_t > \tau_{\min})$$ 
    Then:
    \begin{align*}
        \mathbb{E}[R_{H,D}(T)] &\leq \frac{1-\tau_{\min}}{\tau_{\min}}A_T + \frac{1}{\tau_{\min}}G_T
    \label{high_trust_disagree_regret_equation}
    \end{align*}
\end{lemma}
\begin{lemma}[Regret Bound on Low-Trust Rounds:]
\label{lem:low_trust_regret}
    Under the conditions of Theorem 2, consider the regret corresponding to low-trust rounds, i.e.:
    \[R_L(T):= \sum_{i=1}^K \Delta_i \sum_{t=1}^T \mathbf{1}(a_t^h=i, \tau_t \leq \tau_{\min})\]
    Then:
    $\mathbb{E}[R_L(T)] \leq C_\tau+2A_T +3 G_T$. 
\end{lemma}
\subsubsection{\Cref{thm:general_regret} Proof:}
\begin{proof}
Consider the following decomposition of regret:
\begin{align*}
\mathbb{E}[R(T)]
&= \sum_{i=1}^K \Delta_i+
\sum_{i=1}^{K}
\Delta_i
\mathbb E\left[
\sum_{t=1}^{T}
\mathbf 1(a_t^c=i)
\right]\\
&\leq  K+\sum_{i=1}^K \Delta_i \mathbb{E}[\sum_{t=1}^T \mathbf{1}(a_t^c=i, \tau_t \leq \tau_{\min})]\\
&+ \sum_{i=1}^K \Delta_i \mathbb{E}[\sum_{t=1}^T \mathbf{1}(a_t^c=i, a_t^a=i, \tau_t > \tau_{\min})]\\
&+ \sum_{i=1}^K \Delta_i \mathbb{E}[\sum_{t=1}^T \mathbf{1}(a_t^c=i, a_t^a\neq i, \tau_t > \tau_{\min})]\\
&\leq K+\sum_{i=1}^K \Delta_i \mathbb{E}[\sum_{t=1}^T \mathbf{1}(a_t^h=i, \tau_t \leq \tau_{\min})]+A_T \\
&+ \sum_{i=1}^K \Delta_i \mathbb{E}[\sum_{t=1}^T \mathbf{1}(a_t^c=i, a_t^a\neq i, \tau_t > \tau_{\min})]
\end{align*}
Substituting the bounds from \Cref{lem:high_trust_regret_rejections} and \Cref{lem:low_trust_regret} into the above upper bound on $\mathbb{E}[R(T)]$, and for $C_\tau\geq 1$, then:

$$\mathbb{E}[R(T)] \leq K+(2+\frac{1}{\tau_{\min}})A_T + C_\tau + (3 + \frac{1}{\tau_{\min}})G_T 
$$
\end{proof}

\section{Numerical Analysis}
\label{sec:experiments}
\begin{figure}[t]
\centering
\includegraphics[width=0.95\columnwidth]{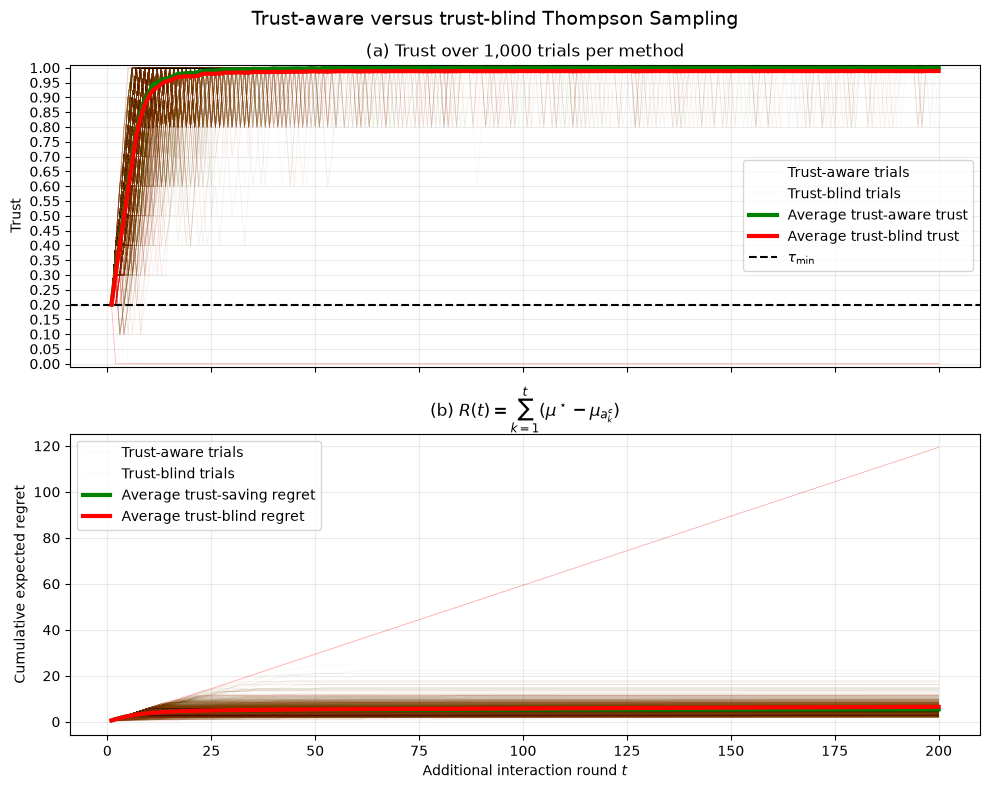} 
\caption{Trust (top) and cumulative regret excluding initialization (bottom) for trust-aware/blind Thompson sampling over $1{,}000$ trials, conditional on $r_{1,0}=0$ and $r_{2,0}=1$. The maximum final regrets are $119.4$ and $24.6$, for the trust-blind and aware protocols respectively; only the trust-blind trials experience trust-collapse.}
\label{fig1:ts}
\end{figure}
To compare the trust-blind and trust-aware protocols, we simulate a Thompson Sampling recommender on the $K=2$ Bernoulli instance from \Cref{sec:results_linear_regret}. We set $T=200$, $\tau_1=\tau_{\min}=0.2$, $\eta=0.1$, and initialization rewards $r_{1,0}=0$ and $r_{2,0}=1$, to match the settings of trust-blind protocol in \Cref{thm:trust-blind-linear-informal} and trust-aware protocol in \Cref{thm:general_regret}. Conditional on this fixed initialization rewards event, which occurs with probability $4\%$, trust collapses in $1.1\%$ of the $1{,}000$ independent trust-blind trials, with a maximum
final regret of $119.4$. In contrast, the trust-aware protocol keeps trust
strictly positive and has a substantially lower maximum final regret of
$24.6$. Refer to Appendix~\ref{appendix:more_experiments} for uncertainty estimates and corresponding results for UCB and MOSS.

\section{Conclusion and Discussion}
Overall, we adapt bandit recommenders to settings where success depends on both learning rewarding actions and maintaining users' trust in their recommendations. 

Our analysis demonstrates 
that standard bandit policies cannot be applied naively in this setting. In response, we proposed a trust-aware protocol that temporarily aligns its recommendation with the human's preferred action whenever trust falls below a prescribed threshold. We show that this new protocol prevents permanent trust collapse and hence disuse of the recommended arms while preserving the principal upper bounds on the regret rates of the base recommender policies, up to factors depending on the trust parameters: we summarize these trust-aware regret rates in contrast to standard regret results in \Cref{tab:summary_of_regret_trust_aware} of the Appendix. In particular, trust-aware MOSS preserves its original problem-independent upper regret bound $O(\sqrt{KT})$, and trust-aware Thompson sampling preserves the asymptotically optimal distribution-dependent regret upper bound up to a trust-dependent multiplicative constant. 

To isolate the mechanisms driving the interaction between learning and trust, we study a stylized model with Bernoulli rewards and a greedy human decision rule.
One natural extension is hence to consider broader classes of reward distributions and richer models of human decision-making. Another is to refine the problem-dependent regret analysis by reducing or eliminating its dependence on pairwise gap terms $\gamma_{ij},$ thereby obtaining sharper regret guarantees. Extending our framework to contextual bandits is also meaningful: in this setting, establishing regret guarantees would then require accounting for how additional contexts can further affect both learning and trust recovery.
\section*{Acknowledgments}
This research was supported by BSF Grant No.~2024208 and by a joint
NSF--BSF grant (BSF Grant No.~2024785 and NSF Award No.~2513504),  the Simons Foundation Collaboration on the Theory of Algorithmic Fairness, and the Simons Foundation investigators award 17351. CH also thanks Omer Reingold for his invaluable mentorship. 
\bibliography{aaai2027}
\clearpage

\appendix
\input{appendix}

%% file: introduction.tex
Algorithmic recommendations inform human decisions across various
settings, ranging from digital media platforms to AI-assisted clinical
decision support. In many such settings, even when the algorithm has
access to more information or is more accurate, the human makes the
final decision. The interaction between a human decision maker and an
algorithmic recommender has therefore inspired a great deal of both
experimental and theoretical work on how algorithms should assist human
decision makers, including what information to provide and when to
provide advice e.g., \citep{bansal2021does,noti2023learning,Noti_2025}.

A central feature of repeated human--algorithm interaction is learning.
The recommender may learn which actions perform well, while the human
may also learn from observed outcomes and revise which action they
prefer. These two learning processes are coupled: the recommender's
recommendations affect the actions and outcomes experienced by the
human, while the human's choices determine the observations available
to the recommender. This interaction has been studied theoretically in
bandit models of human--machine learning and assistance
\citep{chan2019assistive,bordt2022bandit}, and experimentally in
human--AI bandit teams \citep{pandya2019human}.

Trust is another key feature of these interactions: whether a human chooses to follow the algorithm's recommendation often depends on how much they trust it
\citep{dietvorst2015algorithm,zhang2020effect,Zhuoyan-human-trust}.
Moreover, trust may evolve over time in response to the outcomes of past
recommendations
\citep{yang2023toward,Zhuoyan-human-trust}. This creates a complex interplay between trust and learning: the chosen actions and their outcomes affect both the human's preferred action and their trust in the recommender, while trust determines whether future recommendations are followed and hence, which actions are chosen and observed.

Despite its importance, the effects of evolving trust on recommendation policies when both the human and the
recommender are learning remain largely unexplored. We study this question within the stochastic multi-armed bandit
framework. At each round, the recommender proposes an arm according to
a bandit policy, while the human has a preferred arm based on the
rewards observed so far. The human follows the recommendation with a
probability determined by their current trust and otherwise chooses
their preferred arm. The resulting reward is observed by both the human
and the recommender, and trust evolves according to the interaction
between the recommendation, the human's preferred arm, the chosen arm,
and the realized reward. We assume that zero trust is absorbing: once
trust reaches zero, it remains zero, and the human no longer follows
recommendations that differ from their preferred arm.

As a motivating example, consider a digital content platform that
repeatedly recommends content from one of several categories to a user.
Each category corresponds to an arm, and the reward reflects the user’s level of engagement with the selected content. At
each round, the platform recommends a category based on the user's
previous responses, while the user may instead select content from a
personally preferred category. Both the platform and the user learn from this experience. The platform updates its estimates of how likely the user is to enjoy each category, while the user may reassess which category they prefer. Because the platform observes feedback only for
the content ultimately chosen, its ability to explore uncertain
categories depends on the user's willingness to follow its
recommendations. Successful recommendations may strengthen trust in the
platform \citep{trust_in_automation}, whereas repeated poor
recommendations may lead the user to disregard future suggestions permanently. The platform must thus learn the user's most-desired preferences while preserving enough trust for exploratory recommendations to be followed.

\subsubsection{Contributions.}
We introduce a model of repeated human--AI interaction in a stochastic multi-armed bandit (MAB) setting in which both the human and the recommender learn from observed rewards. The human's willingness to follow the recommender's advice is determined by a dynamic trust parameter, which evolves according to the human's and the recommender's preferred arms, whether the recommendation is followed, and the realized rewards.

We first show that standard regret-minimizing bandit algorithms can fail
when applied without accounting for trust. In particular, for the upper confidence bound (UCB)
\citep{auer2002finite, lattimore2020bandit} algorithm , the minimax optimal strategy in the stochastic setting (MOSS)
\citep{audibert2009minimax} algorithm, and the Thompson sampling (TS)
\citep{thompson} algorithm, there exist instances on which trust collapses
with positive probability. Once trust collapses to zero, the human may continue choosing a suboptimal arm indefinitely, resulting in linear expected regret (\Cref{sec:results_linear_regret}).

Our main contribution is a general trust-aware protocol that can be
applied to a base bandit recommender. When trust is low, the protocol
temporarily overrides the arm proposed by the base recommender and
instead recommends the human's preferred arm. This creates agreement
between the human and the recommender and prevents trust from
collapsing. In \Cref{subsec:general-regret-decomposition}, we derive a general regret bound that separates the contribution of the base
recommender from the additional costs arising from rejected
recommendations and low-trust recovery periods.

We apply the general protocol to UCB, MOSS, and Thompson sampling in
\Cref{subsec:recommender_specific}. We show that trust-aware UCB
achieves logarithmic instance-dependent regret, while trust-aware MOSS
preserves the optimal problem-independent rate $O(\sqrt{KT})$ for sufficiently large time horizons $T$ and $K$ arms. For Thompson sampling, the trust-aware protocol preserves the logarithmic
Lai--Robbins dependence on the time horizon \citep{lai_and_robbins}, up to a multiplicative factor dependent on the trust parameters. These results are summarized via \Cref{tab:summary_of_regret_trust_aware} in the Appendix.

The analysis isn't a direct consequence of the standard regret bounds
for the base recommender algorithms. When the human rejects a recommendation, the recommender observes the reward of the human's preferred arm rather than
that of the arm it proposed. Thus, the recommender may receive
observations from arms its policy didn't select, while proposing an arm
doesn't guarantee that its reward will be observed. To address this
mismatch, we decompose regret according to whether recommendations are
followed and whether trust is high or low, and adapt the analyses of
the 3 studied bandit algorithms to the resulting nonstandard
observation process.

Finally, \Cref{sec:experiments} illustrates trust collapse under trust-blind recommendations and its prevention by the trust-aware protocol via numerical experiments.

%% file: appendix.tex
\onecolumn

\section{Summary of Trust-Aware Regret Bounds}
\begin{table}[H]
\centering
\begin{tabular}{lccc}
\toprule
Recommender Policy
&  Standard Regret Bound & Trust-Aware Regret Bound \\
\midrule
UCB
& $ \sum_{i=2}^K \frac{16 \ln T}{\Delta_i}+3\sum_{i=1}^K \Delta_i $ & $\alpha_\tau (\sum_{i=2}^K \frac{16 \ln T}{\Delta_i}+3\sum_{i=1}^K \Delta_i) +  O_{K, \mu, \tau_{min}, \eta}(1)$\\
MOSS
&  $40 \sqrt{KT}$ & $(87+\frac{42}{\tau_{min}})\sqrt{KT}+C_\tau $ \\
Thompson Sampling
& $ (1+\varepsilon)\sum_{i=2}^K \frac{\Delta_i \ln T}{d(\mu_i, \mu_1)} + O(\frac{K}{\varepsilon^2})$ & $\alpha_\tau(1+\varepsilon)\sum_{i=2}^K \frac{\Delta_i \ln T}{d(\mu_i, \mu_1)} + O_{K, \mu, \tau_{min}, \eta, \varepsilon}(1)$ \\
\bottomrule
\end{tabular}
\caption{Comparison of regret upper bounds in the standard multi-armed bandit setting and under the Trust-Aware Protocol for \(T \geq K\): the standard regret bounds for UCB and MOSS are from \cite{lattimore2020bandit}; the TS bound is the result stated in \cite{agrawal2017near}. The constants of $\alpha_\tau$ and $ C_\tau$ are defined per \Cref{thm:general_regret}.  Overall, the Trust-Aware Protocol preserves the leading logarithmic dependence on $T$ for UCB and Thompson Sampling on fixed problem instances, and the problem-independent regret of $O(\sqrt{KT})$ for MOSS, up to trust-dependent constants.}
\label{tab:summary_of_regret_trust_aware}
\end{table} 
\section{Complete Numerical Analysis}

\label{appendix:more_experiments}
\subsection{Additional Reproducibility Details}
As specified in the main manuscript, the reported ``regret" in our numerical analysis corresponds to the regret obtained \textit{after} the initialization rounds that produce rewards $(r_{1, 0}, r_{2, 0})=(0,1)$: adding $0.6$ to the stated values would result in the complete regret. Note we used trial-specific random seeds, with trial $r$ assigned seed $1000+r$ across the $r\in [1000]$ trials. All code, for reproducibility, can be found here: \url{https://github.com/connie-hh/Trust-Aware-Bandits/}.

\subsection{Corresponding Figures for UCB and MOSS}
Below, we replicate the corresponding figure of \Cref{fig1:ts} (i.e. for Thompson-Sampling) for MOSS and UCB. Specifically, we use the same Bernoulli Instance, as well as values of $T, \tau_1 \tau_{min}, \eta$ and initialization rewards used per \Cref{fig1:ts}.
\begin{figure}[H]
    \centering

    \begin{subfigure}[t]{0.48\textwidth}
        \centering
        \includegraphics[width=\linewidth]{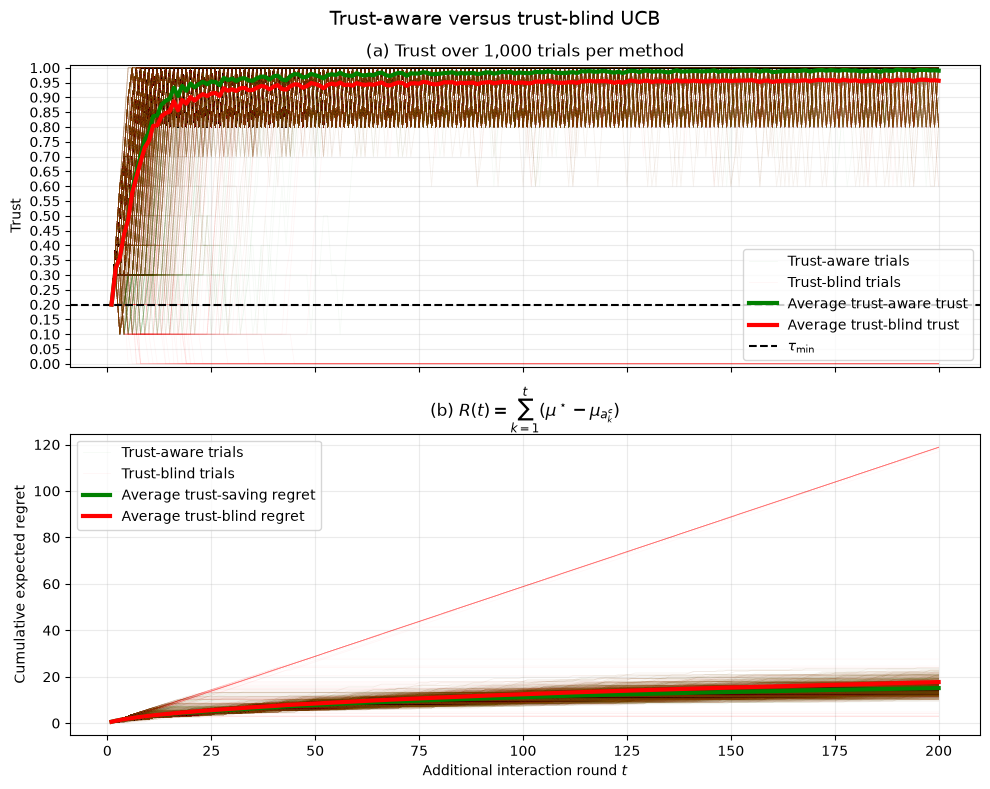}
        \caption{
        Trust-aware versus trust-blind UCB.
        Worst final regret: $24.0$ for trust-aware and $118.8$ for
        trust-blind. Trust reaches $\tau_t=0$ in $3.4\%$ of the
        trust-blind trials.
        }
        \label{fig:ucb}
    \end{subfigure}
    \hfill
    \begin{subfigure}[t]{0.48\textwidth}
        \centering
        \includegraphics[width=\linewidth]{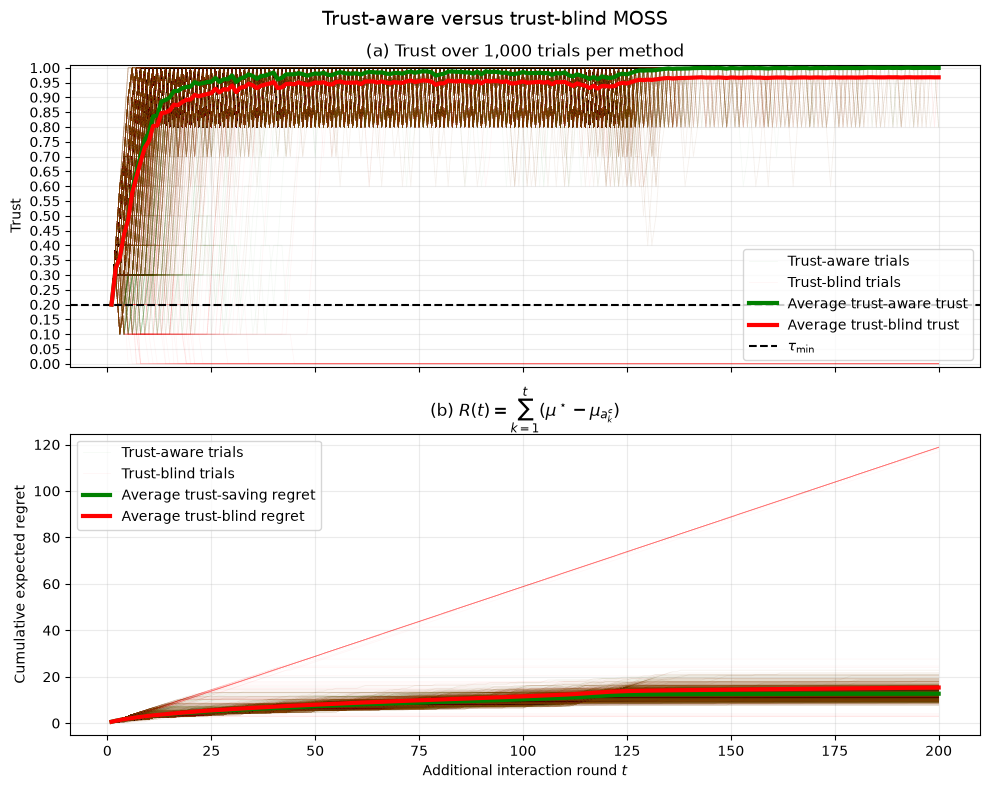}
        \caption{
        Trust-aware versus trust-blind MOSS.
        Worst final regret: $22.8$ for trust-aware and $118.8$ for
        trust-blind. Trust reaches $\tau_t=0$ in $3.2\%$ of the
        trust-blind trials.
        }
        \label{fig:moss}
    \end{subfigure}

    \caption{
    Comparison of the trust and cumulative-regret trajectories under
    the trust-aware and trust-blind protocols. Each panel displays
    trust above and cumulative regret below.
    }
    \label{fig:trust-comparison}
\end{figure}
\subsection{Uncertainty Estimates}
\begin{table}[H]
\centering
\caption{Empirical Trust-collapse rates and cumulative regret at
$T=200$ across 1,000 trials of the trust-blind protocol applied to the 3 base recommender policies, conditional on
$(r_{1,0},r_{2,0})=(0,1)$. Parentheses give $95\%$-bootstrap confidence intervals for reported mean regret.}
\label{table1:trust_blind}
\begin{tabular}{lrrr}
\toprule
Base policy & Trust Collapse Probability & Average Final Cumulative Regret & Max.\ Observed Cumulative Regret \\
\midrule
TS   & 1.1\% & $6.51\;(5.84,\,7.27)$   & 119.4 \\
UCB & 3.4\% & $17.70\;(16.75,\,18.74)$ & 118.8 \\
MOSS & 3.2\% & $15.35\;(14.37,\,16.42)$ & 118.8 \\
\bottomrule
\end{tabular}
\end{table}

\begin{table}[H]
\centering
\caption{Cumulative regret at
$T=200$ across 1,000 trials of the trust-aware protocol applied to the 3 base recommender policies, conditional on
$(r_{1,0},r_{2,0})=(0,1)$. Parentheses give $95\%$-bootstrap confidence intervals for reported mean regret.}
\label{table2:trust_aware}
\begin{tabular}{lrr}
\toprule
Base policy & Average Final Cumulative Regret & Max.\ Observed Cumulative Regret \\
\midrule
TS   & $5.38\;(5.22,\,5.54)$   & 24.6 \\
UCB &  $15.11\;(14.95,\,15.27)$ & 24.0 \\
MOSS & $12.68 \;(12.53,\,12.84)$ & 22.8 \\
\bottomrule
\end{tabular}
\end{table}
\section{Additional Related Works}
\label{app:discussion}

As mentioned in the main manuscript, \cite{cai2024minimax} study a related MAB bandit setting in which an implementer's evolving trust governs compliance with a recommendation algorithm. We provide an overview of their work here, though default to the main manuscript for a more detailed description, in order to illustrate the differences to our work. 

Similar to our work, their work models a setting in which at each round, the recommender selects an arm $a_t^a$ according to some policy, the implementer then choose either to follow the recommendation or take action according to their own policy, i.e. $a_t^h$, and ultimately implement $a_t^c$ based on their trust levels. Similarly, their trust then models the probability that the recommended arm $a_t^a$, is implemented via the human implementer rather than their own policy. 

However, their results make use of a key-modeling assumption of \textit{trust} with respect to a \textit{trust-set}. Specifically, the trust-set denotes a \textit{preferred} set of arms by the human-implementer. The trust-level at time $t$, i.e. $\tau_t$, simply then denotes the proportion of past recommendations that lied in the human-implementer's \textit{trust-set}: if a recommendation lies in the human's trust set, trust increases (and vice versa). The authors then also assume that the optimal arm is in the human's preferred \textit{trust-set} in order to then derive their regret guarantees. 

Our model, and resulting analysis, hence departs from this model of trust: as discussed previously, trust evolves in our model with respect to observed rewards, as opposed to a static fixed set. 

Namely, \cite{cai2024minimax} then design a two-stage UCB-modified re-commender: in the first stage, the recommender proposes each arm in a round-robin style for $2m$ consecutive rounds, in which $m$ is selected to identify the full trust set with high probability. In the second stage, the re-commender restricts UCB exploration and exploitation to the estimated trust set $\widehat{\mathcal T}$. Conditional on correct identification, every subsequent recommendation increases trust, regardless of its realized reward. The assumption that the optimal arm lies in the preferred set then supports the near-optimal regret guarantees from the second-stage of their proposed policy, in which this assumption allows for an alignment between the recommender building trust and identifying optimal arms. 

Instead of assuming this perfect alignment between trust and the optimality of $[K]$ arms, our analysis instead utilizes the human's evolving empirical preferences to specifically control the contribution of regret via non-compliance, without requiring trust to converge to one. Specifically, in \Cref{thm:general_regret}, the pairwise gap term $G_T$ accounts for bounding the regret in which the human prefers an arm $i$ for which, in comparison to recommended arm $j$, is such that $\mu_i < \mu_j$. Specifically, in order for the human to prefer $i$ then, $\hat \mu_j(t-1) \leq \hat \mu_i(t-1)$: we then subsequently bound the regret contribution of this event with concentration inequalities to control the cost in regret of these ``misorderings". This analysis hence allows us to recover standard regret rates of the underlying recommender policy (i.e. extending beyond UCB as per \cite{cai2024minimax}) without studying an event in which trust converges to $1$. 
\section{Trust-\textit{Blind} Algorithms \& Results}
\label{appendix:trust-blind}
\subsection{Algorithm: Trust-Blind Recommender Protocol}
See \Cref{alg:trust_blind_general} below.
    \begin{algorithm}[H]
\caption{Trust-Blind Recommender Protocol with Human Agent}
\label{alg:trust_blind_general}
\textbf{Input}: Arm set \([K]\), horizon \(T\), base recommender policy \(\pi\).\\
\textbf{Parameter}: \(\tau_1 \in (0, 1]\).
\begin{algorithmic}[1]
   \STATE \textbf{Initialize:} For each arm \(i\in[K]\), pull arm \(i\) once and observe reward \(r_{i, 0}\). Treat these \(K\) initialization rewards as artificial time-\(0\) observations, set \(n_i(0)=1\), and initialize the empirical means and recommender state accordingly. 
    \FOR{$t=1,\dots,T$}
        \STATE \(a_t^a \gets \pi(\mathcal{H}_{t-1})\) \hfill \COMMENT{recommender preferred arm}
        \STATE \(a_t^h\gets \min\arg\max_i \widehat \mu_i(t-1)\) \hfill \COMMENT{human preferred arm}
        \STATE \(a_t^r\gets a_t^a\)
        
        \IF{\(a_t^r=a_t^h\)}
            \STATE \(a_t^c\gets a_t^r\)
        \ELSE
            \STATE \(a_t^c\gets a_t^r\) with probability \(\tau_t\); otherwise \(a_t^c\gets a_t^h\).
        \ENDIF
        \STATE Play \(a_t^c\), observe reward \(r_t\).
        \STATE Update recommender state and empirical means using \((a_t^c,r_t)\).
        \STATE \(\tau_{t+1}\gets \textsc{TrustUpdate}(\tau_t,a_t^r,a_t^h,a_t^c,r_t)\).
        \STATE Append \((a_t^a,a_t^r,a_t^h,a_t^c,r_t)\) to \(\mathcal H_t\).
    \ENDFOR
    \end{algorithmic}
    \end{algorithm}

    \subsection{Suboptimality of Trust-Blind Recommenders}
    \subsubsection{Trust-Blind UCB}
    \begin{theorem}[Linear Regret of Trust-Blind UCB]
    \label{thm:trust_blind_ucb}
    For every $\eta \in (0, \frac12]$, there exists a $K=2$ armed Bernoulli Bandit Instance and constants $c_\eta >0$ such that the trust-blind UCB($\delta$) recommender policy initialized with trust $\tau_1=2\eta$ and $\delta = \frac{1}{T^2}$ of \cite{lattimore2020bandit} satisfies:
    \[\mathbb{E}[R(T)] \geq c_\eta T \qquad \text{for all }T\geq 7.\]
    Therefore, we have that:
    $$\mathbb{E}[R(T)] = \Omega(T)$$
    \end{theorem}

    \begin{proof}
        Consider the two-armed Bernoulli Bandit Instance where $\mu_1 = 0.8$ and  $\mu_2=0.2$, and the initialization event:
        \[E_{\mathrm{init}} := \{r_{1,0}=0,\ r_{2,0}=1\}\]
        where ($r_{i,0}$) denotes the initialization reward observed from arm (i). By independence of the initialization rewards,
         \[\mathbb{P}(E_{\mathrm{init}})=(1-\mu_1)\mu_2=0.2\cdot 0.2=0.04\]
        On ($E_{\mathrm{init}}$), the initial empirical means satisfy
        \[\hat{\mu}_1(0)=0, \qquad \hat{\mu}_2(0)=1\]
        and therefore the human initially prefers arm (2).

        Consider now the following recommendation sequence,
        \[a_1^a=2, a_2^a=1, a_3^a=2, a_4^a=1\]
        and the corresponding rewards sequence:
        \[r_1=r_2=r_3=r_4=0\]

         We will show three things, namely, that: for all $\eta \in (0, \frac12]$, then above initialization event and recommendation sequence happen with some constant probability $c_\eta$, lead to trust collapse (i.e. $\tau_t =0$ for some $t$), from which at the point of collapse, $a_t^h=2$, and we show linear regret from here.

         \paragraph{Round 1:}{Both arms have one observation, and $\hat{\mu}_1(0)=0, \quad \hat{\mu}_2(0)=1$, so $a_1^h=2$. Similarly, one can easily see that the UCB($\delta$) index of arm 2 (i.e. we define the UCB($\delta$) index of arm $i$ at round $t$ to be $U^{UCB}_i(t)$) is greater than that of arm 1, i.e. $U^{UCB}_2(1)>U^{UCB}_1(1)$, so $a_1^a=2$. Then arm $2$ is chosen and suppose a reward of zero is produced. Then:
         \[n_1(1)=1, n_2(1)=2, \hat\mu_1(1)=0, \hat\mu_2(1)=\frac{1}{2}\]}
          \paragraph{Round 2:}{
          We have that $\hat\mu_2(1)>\hat\mu_1(1)$ so $a_2^h=2$. For $T\geq 7$, then one can check that $U^{UCB}_1(2)>U^{UCB}_2(2)$ so $a_2^a=1$. Suppose the recommendation is accepted so $a_2^c=1$ yet reward zero is observed. Then:
          \[n_1(2)=2, n_2(2)=2, \hat\mu_1(2)=0, \hat\mu_2(2)=\frac{1}{2}\]}
          \paragraph{Round 3:}{
          First, if $\eta=\frac{1}{2}$, then trust will have reached 0, i.e. $\tau_3=0$. Furthermore, as zero-trust is absorbing, we have that $\tau_4=0$, for all $k \geq 3$, then $\tau_k=0$. For the remainder of the proof and four-round construction, we will assume $\eta < \frac{1}{2}$.

          Now, for $\eta < \frac{1}{2}$, from the round $t=2$, we have $a_3^h=2$. Similarly, one can see that $U^{UCB}_2(3)>U^{UCB}_1(3)$ so $a_3^a=2$. Arm 2 is then chosen and suppose a reward of zero is produced. Again:
          \[n_1(3)=2, n_2(3)=3, \hat\mu_1(3)=0, \hat\mu_2(3)=\frac{1}{3}\]
          }
          \paragraph{Round 4:}{
          Again, we have that $a_4^h=2$. Similarly, one can see that $U^{UCB}_1(4)>U^{UCB}_2(4)$ so $a_4^a=1$. Arm 1 is then chosen and suppose a reward of zero is produced.
          }

          Along the constructed sequence, rounds $1$ and $3$ are unsuccessful
        agreements, while rounds $2$ and $4$ are unsuccessful accepted
        disagreements. Starting from $\tau_1=2\eta$, the corresponding trust
        evolution is
        \[
        \tau_2=\min\{3\eta,1\},\qquad
        \tau_3=\max\{\tau_2-2\eta,0\},
        \]
        \[
        \tau_4=\min\{\tau_3+\eta,1\},\qquad
        \tau_5=\max\{\tau_4-2\eta,0\}.
        \]
        
        If $\eta=1/2$, then
        \[
        \tau_1=1,\qquad
        \tau_2=1,\qquad
        \tau_3=0,
        \]
        so trust collapses after round $2$.
        
        If $\eta\in(1/3,1/2)$, then
        \[
        \tau_2=1,\qquad
        \tau_3=1-2\eta,\qquad
        \tau_4=1-\eta,
        \]
        and hence $\tau_5=\max\{1-3\eta,0\}=0.$
        
        Finally, if $\eta\in(0,1/3]$, then
        \[
        \tau_2=3\eta,\qquad
        \tau_3=\eta,\qquad
        \tau_4=2\eta,
        \]
        and therefore $\tau_5=0.$
        Thus, trust reaches zero after at most four interaction rounds for every
        $\eta\in(0,1/2]$.

        Let $E_\eta$ denote the initialization event together with the required
        reward and acceptance realizations. For $\eta=1/2$, collapse occurs after
        round $2$, and
        \[
        \mathbb{P}(E_{1/2})
        =
        0.04\cdot 0.8\cdot 0.2
        =
        0.0064.
        \]
        For $\eta\in(0,1/2)$, the four-round event has probability
        \[
        \mathbb{P}(E_\eta)
        =
        0.04\cdot 0.8^2\cdot 0.2^2\cdot \tau_2\tau_4,
        \]
        and hence
        \[
        \mathbb{P}(E_\eta)
        =
        \begin{cases}
        0.006144\,\eta^2,
        & \eta\in(0,1/3],\\[1mm]
        0.001024\,(1-\eta),
        & \eta\in(1/3,1/2) \\[1mm]
        0.0064, 
        & \eta = 1/2
        \end{cases}
        \]
        In every case, $ \mathbb{P}(E_\eta)>0$ and is independent of $T$.

        Once trust collapses at time $t_0$ in our above sequence (i.e. $t_0=3$ for $\eta=0.5$, $t_0=5$ for $\eta \in (0, \frac{1}{2})$), we have that $\hat\mu_1(t_0-1)=0$ and $\hat\mu_2(t_0-1)>0$. Thus, $a_{t_0}^h=2$. Furthermore, we now have that $\tau_s=0 \forall s \geq t_0$ (per the absorbing zero-trust criteria).

        We next show by induction that arm \(2\) remains the human's preferred
        and chosen arm after trust collapses. Let \(t_0\) denote the first
        round such that \(\tau_{t_0}=0\). On the constructed event,
        \[
        \widehat{\mu}_1(t_0-1)=0
        \qquad\text{and}\qquad
        \widehat{\mu}_2(t_0-1)>0,
        \]
        so \(a_{t_0}^h=2\). Since \(\tau_{t_0}=0\), the 
        preferred arm is chosen, and hence \(a_{t_0}^c=2\).
        
        Suppose inductively that, for some \(s\geq t_0\),
        \[
        \tau_s=0,\quad
        a_s^h=a_s^c=2,\quad
        \widehat{\mu}_1(s-1)=0,\quad
        \widehat{\mu}_2(s-1)>0.
        \]
        Because zero trust is absorbing, \(\tau_{s+1}=0\). Moreover, $\hat\mu_1(s-1)<\hat\mu_2(s-1)$, so arm \(1\)
        is not chosen at round \(s\), so it receives no new observation
        and
        \[
        \widehat{\mu}_1(s)=\widehat{\mu}_1(s-1)=0.
        \]
        Arm \(2\) has observed at least one success, namely its initialization
        success. Therefore, regardless of the reward observed at round \(s\),
        \[
        \widehat{\mu}_2(s)
        =
        \frac{S_2(s)}{n_2(s)}
        \geq
        \frac{1}{n_2(s)}
        >
        0,
        \]
        where the strict inequality holds because \(n_2(s)<\infty\) at every
        finite round. Therefore,
        \[
        \widehat{\mu}_2(s)>\widehat{\mu}_1(s),
        \]
        so \(a_{s+1}^h=2\). Since \(\tau_{s+1}=0\), it follows that
        \(a_{s+1}^c=2\). Thus, by induction,
        \[
        a_s^h=a_s^c=2
        \qquad
        \text{for every }s\geq t_0.
        \]

        Now, let
        \[
        m_\eta
        :=
        \begin{cases}
        2,
        & \eta=\frac12,\\
        4,
        & \eta\in\left(0,\frac12\right).
        \end{cases}
        \]
        Thus, on \(E_\eta\), trust reaches zero after at most \(m_\eta\)
        interaction rounds. By the preceding induction argument, the  the suboptimal arm \(2\) is chosen in every subsequent round.
        Therefore,
        \begin{align*}
        \mathbb{E}[R(T)]
        &\geq
        \Delta_2(T-m_\eta) \mathbb{P}(E_\eta) + \Delta_2 \geq \Delta_2(T-m_\eta) \mathbb{P}(E_\eta)
        \end{align*}
        Since \(m_\eta\leq4\), for every \(T\geq7\), $T-m_\eta\geq \frac{T}{3}$.
        
        Therefore for $T \geq 7$,
        \begin{align*}
        \mathbb{E}[R(T)]
        &\geq
        \frac{\Delta_2 \mathbb{P}(E_\eta)}{3}\,T.
        \end{align*}
        Setting $c_\eta:=\frac{\Delta_2 \mathbb{P}(E_\eta)}{3}>0$,
        we conclude that
        \[\mathbb{E}[R(T)]\geq c_\eta T,\]
        and hence $\mathbb{E}[R(T)]=\Omega(T).$

    \end{proof}
    \subsubsection{Trust-Blind MOSS}
    \begin{theorem}[Linear Regret of Trust-Blind MOSS]
    For every $\eta \in (0, \frac12]$, there exists a $K=2$ armed Bernoulli Bandit Instance and a constant $c_\eta >0$ such that the trust-blind MOSS recommender policy initialized with trust $\tau_1=2\eta$ satisfies:
    \[\mathbb{E}[R(T)] \geq c_\eta T \qquad \text{for all }T\geq 16.\]
    Therefore, we have that:
    $$\mathbb{E}[R(T)] = \Omega(T)$$
    \end{theorem}

    \begin{proof}
        Fix $T\geq16$. We first verify that, under the same initialization and reward realizations used in the proof of \Cref{thm:trust_blind_ucb}, the trust-blind MOSS recommender produces the same sequence of base-policy arms. Namely, for $K=2$, define the MOSS index of arm $i$ at round $t$ by
        $$
        U_i^{\mathrm{MOSS}}(t):=
        \widehat{\mu}_i(t-1)
        +
        \sqrt{
        \frac{4}{n_i(t-1)}
        \ln^+\left(
        \frac{T}{2n_i(t-1)}
        \right)
        }.
        $$
        
        We show that, for every $T\geq16$, the initialization event
        $E_{\mathrm{init}}=\{r_{1,0}=0,r_{2,0}=1\}$ and the specified
        zero-reward realizations produce the recommendation sequence
        $$
        a_1^a=2,\qquad
        a_2^a=1,\qquad
        a_3^a=2,\qquad
        a_4^a=1.
        $$
        
        At round $1$, both arms have one observation, with
        $\widehat{\mu}_1(0)=0$ and $\widehat{\mu}_2(0)=1$. Hence,
        $$
        U_1^{\mathrm{MOSS}}(1)
        =
        2\sqrt{\ln(T/2)},
        $$
        whereas
        $$
        U_2^{\mathrm{MOSS}}(1)
        =
        1+2\sqrt{\ln(T/2)}
        >
        U_1^{\mathrm{MOSS}}(1).
        $$
        Therefore, $a_1^a=2$. Suppose arm $2$ is chosen and produces
        reward zero. Then
        $$
        n_1(1)=1,\qquad
        n_2(1)=2,\qquad
        \widehat{\mu}_1(1)=0,\qquad
        \widehat{\mu}_2(1)=\frac12.
        $$
        
        At round $2$,
        $$
        U_1^{\mathrm{MOSS}}(2)
        =
        2\sqrt{\ln(T/2)}, \quad \text{and} \quad 
        U_2^{\mathrm{MOSS}}(2)
        =
        \frac12+\sqrt{2\ln(T/4)}.
        $$
        Define
        $$
        f_2(T)
        :=
        2\sqrt{\ln(T/2)}
        -
        \sqrt{2\ln(T/4)}
        -
        \frac12.
        $$
        For $T>8$, $f_2'(T)>0$, and
        $$
        f_2(16)
        =
        2\sqrt{\ln 8}
        -
        \sqrt{2\ln 4}
        -
        \frac12
        >0.
        $$
        Thus, $U_1^{\mathrm{MOSS}}(2)>U_2^{\mathrm{MOSS}}(2)$ for every
        $T\geq16$, and hence $a_2^a=1$. Suppose this recommendation is
        accepted and arm $1$ produces reward zero. Then
        $$
        n_1(2)=2,\qquad
        n_2(2)=2,\qquad
        \widehat{\mu}_1(2)=0,\qquad
        \widehat{\mu}_2(2)=\frac12.
        $$
        
        At round $3$, the two arms have equal pull counts and therefore
        equal exploration bonuses. Since
        $$
        \widehat{\mu}_2(2)=\frac12>\widehat{\mu}_1(2)=0, \quad
        \implies \quad
        U_2^{\mathrm{MOSS}}(3)>U_1^{\mathrm{MOSS}}(3),
        $$
        and therefore $a_3^a=2$. Again, if $\eta=\frac{1}{2}$, then $\tau_3=0$ and zero-trust is hit. Otherwise, for the remainder of the proof again, we will assume that $\eta<\frac{1}{2}$, and suppose arm $2$ is chosen and produces
        reward zero. Then
        $$
        n_1(3)=2,\qquad
        n_2(3)=3,\qquad
        \widehat{\mu}_1(3)=0,\qquad
        \widehat{\mu}_2(3)=\frac13.
        $$
        
        At round $4$,
        $$
        U_1^{\mathrm{MOSS}}(4)
        =
        \sqrt{2\ln(T/4)}, \quad \text{and} \quad 
        U_2^{\mathrm{MOSS}}(4)
        =
        \frac13+
        \sqrt{\frac43\ln(T/6)}.
        $$
        Define
        $$
        f_4(T)
        :=
        \sqrt{2\ln(T/4)}
        -
        \sqrt{\frac43\ln(T/6)}
        -
        \frac13.
        $$
        For $T>27/2$, $f_4'(T)>0$, and
        $$
        f_4(16)
        =
        \sqrt{2\ln 4}
        -
        \sqrt{\frac43\ln(8/3)}
        -
        \frac13
        >0.
        $$
        Consequently,
        $$
        U_1^{\mathrm{MOSS}}(4)>U_2^{\mathrm{MOSS}}(4)
        $$
                
        for every $T\geq16$, and hence $a_4^a=1$. 
        From here on, we see that again that for the event  $E_\eta$ defined in the proof of \Cref{thm:trust_blind_ucb}: if $\eta=1/2$, then
        $E_\eta$ consists of the initialization event together with the
        required reward and acceptance realizations in rounds $1$ and $2$.
        If $\eta\in(0,1/2)$, then $E_\eta$ consists of the initialization
        event together with the required reward and acceptance realizations
        in rounds $1$ through $4$. Accordingly,
        \[
        \mathbb P(E_\eta)
        =
        \begin{cases}
        0.006144\,\eta^2,
        & \eta\in(0,1/3],\\[1mm]
        0.001024\,(1-\eta),
        & \eta\in(1/3,1/2),\\[1mm]
        0.0064,
        & \eta=1/2.
        \end{cases}
        \]
        In every case, $\mathbb P(E_\eta)>0$ and is independent of $T$. Now recall, $t_0$, which we define to be the first round beginning with zero trust.
        
        Once trust collapses at time $t_0$ in our above sequence (i.e. $t_0=3$ for $\eta=0.5$, $t_0=5$ for $\eta \in (0, 0.5)$), we have that $\hat\mu_1(t_0-1)=0$ and $\hat\mu_2(t_0-1)>0$. Thus, $a_{t_0}^h=2$. Furthermore, we now have that $\tau_s=0 \quad \forall s \geq t_0$ (per the absorbing zero-trust criteria).

        Similarly, we follow the same proof by induction from the proof of \Cref{thm:trust_blind_ucb} to see that once trust hits zero (i.e. say at $t_0$), then $\forall s \geq t_0$, we have that $a_s^c=2$.

        Again, let
        \[
        m_\eta
        :=
        \begin{cases}
        2,
        & \eta=\frac12,\\
        4,
        & \eta\in\left(0,\frac12\right).
        \end{cases}
        \]
        where, on \(E_\eta\), trust reaches zero after at most \(m_\eta\)
        interaction rounds. Again, recall the suboptimal arm \(2\) is chosen in every subsequent round and hence:
        \begin{align*}
        \mathbb{E}[R(T)]
        &\geq
        \Delta_2(T-m_\eta) \mathbb{P}(E_\eta)+ \Delta_2 \geq \Delta_2(T-m_\eta) \mathbb{P}(E_\eta)
        \end{align*}
        Since \(m_\eta\leq4\), for every \(T\geq8\), $T-m_\eta\geq \frac{T}{2}$.
        
        Therefore for $T \geq 16$,
        \begin{align*}
        \mathbb{E}[R(T)]
        &\geq
        \frac{\Delta_2 \mathbb{P}(E_\eta)}{2}\,T.
        \end{align*}
        Setting $c_\eta:=\frac{\Delta_2 \mathbb{P}(E_\eta)}{2}>0$,
        we conclude that
        \[\mathbb{E}[R(T)]\geq c_\eta T,\]
        and hence $\mathbb{E}[R(T)]=\Omega(T).$

    \end{proof}
    
    \subsubsection{Trust-Blind Thompson Sampling}
    
    \begin{theorem}\label{thm:ts-trust-blind-linear-regret}
        For every $\eta\in(0,1/2]$, there exists a two-armed Bernoulli
        bandit instance and a constant $c_\eta>0$ such that the trust-blind
        Thompson-sampling recommender initialized with $\tau_1=2\eta$
        satisfies
        \[
        \mathbb E[R(T)]\geq c_\eta T
        \]
        for every $T\geq1$. Consequently,
        \[
        \mathbb E[R(T)]=\Omega(T).
        \]
    \end{theorem}
    
    \begin{proof}
    Consider again the two-armed Bernoulli bandit instance with $\{\mu_1=0.8, \mu_2=0.2\}$ and the initialization event
    \[
        E_{\mathrm{init}}
        :=
        \{r_{1,0}=0,\; r_{2,0}=1\},
    \]
    which occurs with probability $ \mathbb{P}(E_{\mathrm{init}})=0.04$.
    On \(E_{\mathrm{init}}\), the empirical means after $K=2$ initialization rounds are
    \[
        \widehat \mu_1(0) =0,
        \qquad
        \widehat \mu_2(0) =1,
    \]
    so the human prefers the suboptimal arm at time $t=1$ after the initialization rounds, i.e. $a_1^h=2$.
    
    Now consider the Thompson Sampling recommender at the first decision round.
    Given \(E_{\mathrm{init}}\), the posterior distributions for $\theta_1$ and $\theta_2$ satisfy
    \[
       \theta_1(1)\sim\mathrm{Beta}(1,2),
        \qquad
        \theta_2(1)\sim\mathrm{Beta}(2,1), \quad \text{where} \quad 
        \mathbb{P}(\theta_1>\theta_2)
        =
        \int_0^1 2(1-x)x^2\,dx
        =
        \frac{1}{6}.
    \]
    Hence, with probability \(1/6\), $a_1^a=1$. On this event, the recommender and the human disagree, since
    \[
        a_1^a=1 \neq 2 =a_1^h
    \]
    Let's now further suppose that the trust-blind recommender does not modify its recommendation based on the
    current trust level. Since \(\tau_1=2\eta\), the human accepts this
    disagreeing recommendation with probability \(2\eta\). Conditional on
    acceptance, the chosen arm becomes $a_1^c=a_1^a=1$.
    Finally, the probability of
    observing reward \(0\) for chosen arm $1$ is hence:
    \[
        \mathbb{P}(r_1=0\mid a_1^c=1)
        =
        1-\mu_1
        =
        0.2.
    \]
    Let
    \[
    E
    :=
    E_{\mathrm{init}}
    \cap
    \{\theta_1(1)>\theta_2(1)\}
    \cap
    \{a_1^c=1\}
    \cap
    \{r_1=0\}.
    \]
    By the conditional structure of these events,
    \[
    \mathbb P(E)
    =
    0.04\cdot\frac16\cdot 2\eta\cdot0.2
    =
    \frac{\eta}{375}>0.
    \]
   
    On event \(E\), after the first decision round, trust immediately collapses as:
    \[
        \tau_2=\max\{0,\tau_1-2\eta\}=0.
    \]
    By the absorbing-trust assumption, once trust reaches zero it remains zero, so $\tau_t=0, \forall t\ge 2$. We now show by induction that, on $E$, the human chooses arm $2$
    in every round $t\geq2$. At the beginning of round $2$,
    \[
    \widehat\mu_1(1)=0,
    \qquad
    \widehat\mu_2(1)=1,
    \qquad
    \tau_2=0.
    \]
    Thus, $a_2^h=2$, and since $\tau_2=0$, the chosen arm is
    $a_2^c=2$.
    
    Suppose that, at the beginning of some round $t\geq2$,
    \[
    \widehat\mu_1(t-1)=0,
    \qquad
    \widehat\mu_2(t-1)>0,
    \qquad
    \tau_t=0.
    \]
    Then $a_t^h=2$, and zero trust implies $a_t^c=2$. Since arm $1$
    is not chosen,
    \[
    \widehat\mu_1(t)=\widehat\mu_1(t-1)=0.
    \]
    Moreover, arm $2$ has at least one success from initialization, so
    $S_2(t-1)\geq1$. Therefore,
    \[
    \widehat\mu_2(t)
    =
    \frac{S_2(t-1)+r_t}{n_2(t-1)+1}
    >0.
    \]
    Finally, because zero trust is absorbing,
    \[
    \tau_{t+1}=0.
    \]
    Thus, the induction hypothesis holds at the beginning of round
    $t+1$. Consequently, on $E$:
    \[
    a_t^h=a_t^c=2
    \qquad\text{for every }t\geq2
    \]

    Because $R(T)$ includes the initialization pulls, the initialization
pull of the suboptimal arm $2$ contributes the deterministic regret
$\Delta_2$. Moreover, on $E$, arm $2$ is chosen in every interaction
round $t=2,\ldots,T$. Therefore,
\begin{align*}
\mathbb E[R(T)]
&\geq
\Delta_2+\mathbb P(E)(T-1)\Delta_2=
\frac{3}{5}
+
\frac{\eta}{375}(T-1)\frac{3}{5}=
\frac{3}{5}
+
\frac{\eta}{625}(T-1).
\end{align*}
Since $\eta\leq1/2$, we have $\frac{3}{5}\geq\frac{\eta}{625}$.
Consequently,
\begin{align*}
\mathbb E[R(T)]\geq
\frac{\eta}{625}
+
\frac{\eta}{625}(T-1)=
\frac{\eta}{625}T.
\end{align*}
Thus, setting $c_\eta:=\frac{\eta}{625}>0$
gives
\[
\mathbb E[R(T)]\geq c_\eta T
\qquad\text{for every }T\geq1,
\]
and hence
\[
\mathbb E[R(T)]=\Omega(T).
\]
\end{proof}

\section{Trust-Aware Recommender Protocol}
\label{sec:trust_aware_general_alg}
\begin{algorithm}[H]
\caption{Trust-Aware Recommender Protocol}
\label{alg:trust_aware_general}
\textbf{Input}: Arm set \([K]\), horizon \(T\), base recommender policy \(\pi\).\\
\textbf{Parameter}: \(\tau_1 \in (0, 1]\),\(\eta \in (0, \frac{1}{4}]\), \(\tau_{\min} \in [2\eta, 1-2\eta]\), 
\begin{algorithmic}[1]
   \STATE \textbf{Initialize:} For each arm \(i\in[K]\), pull arm \(i\) once and observe reward \(r_{i, 0}\). Treat these \(K\) initialization rewards as artificial time-\(0\) observations, set \(n_i(0)=1\), and initialize the empirical means and recommender state. 
   \FOR{$t=1,\dots,T$}
        \STATE \(a_t^a \gets \pi(\mathcal{H}_{t-1})\) \hfill \COMMENT{recommender preferred arm}
        \STATE \(a_t^h\gets \min \arg\max_i \widehat \mu_i(t-1)\) \hfill \COMMENT{human preferred arm}
        \IF{\(\tau_t\leq \tau_{\min}\)}
            \STATE \(a_t^r\gets a_t^h\) \hfill \COMMENT{Trust-Aware mode}
        \ELSE
            \STATE \(a_t^r\gets a_t^a\)
        \ENDIF
        \IF{\(a_t^r=a_t^h\)}
            \STATE \(a_t^c\gets a_t^r\)
        \ELSE
            \STATE \(a_t^c\gets a_t^r\) with probability \(\tau_t\); otherwise \(a_t^c\gets a_t^h\).
        \ENDIF
        \STATE Play \(a_t^c\), observe reward \(r_t\).
        \STATE Update recommender state and empirical means using \((a_t^c,r_t)\).
        \STATE \(\tau_{t+1}\gets \textsc{TrustUpdate}(\tau_t,a_t^r,a_t^h,a_t^c,r_t)\).
        \STATE Append \((a_t^a,a_t^r,a_t^h,a_t^c,r_t)\) to \(\mathcal H_t\).
    \ENDFOR
\end{algorithmic}
\end{algorithm}
\section{\Cref{thm:general_regret} (Trust-Aware Protocol Regret) Proof and Related Lemmas}

\subsection{Proof of \Cref{lem:acceptance-charging}:}
\begin{proof}
Fix two distinct arms \(i,j\in[K]\). For every round \(t\), define the event
\[
    D_t^{ij}
    :=
    \left\{
        a_t^h=i,\;
        a_t^a=j,\;
        \tau_t>\tau_{\min}
    \right\},
\]
Note that $B_t^{ij} := \mathbf 1\{D_t^{ij}\}$. As \(D_t^{ij}\) is $F_t^-$ measurable, we can observe that \(\mathbb{E}[B_t^{ij} | \mathcal F_t^-] = B_t^{ij} \). On the event \(D_t^{ij}\), we further have
\[
    \{a_t^h=i,
    a_t^a=j,
    \tau_t>\tau_{\min} \} \implies \{a_t^r=a_t^a=j\}
\]
as $a_t^r=a_t^a$ when \(\tau_t>\tau_{\min}\).
Moreover, because \(i\neq j\), the recommended and preferred arms
disagree. 

On event $D_t^{ij}$, then $X_t^{j}=1$ implies that the human has accepted and chosen the recommendation $j$, whereas $X_t^{j}=0$ means it has rejected the recommendation and chosen its preferred arm $i$. Therefore,
\[
    \mathbb E\left[
        B_t^{ij}X_t^j
        \,\middle|\,
        \mathcal F_t^-
    \right]
    =
    B_t^{ij}\tau_t.
\]
Similarly,
\[
    \mathbb E\left[
        B_t^{ij}(1-X_t^j)
        \,\middle|\,
        \mathcal F_t^-
    \right]
    =
    B_t^{ij}(1-\tau_t).
\]

Since \(w_t^{ij}\), \(B_t^{ij}\), and \(\tau_t\) are
\(\mathcal F_t^-\)-measurable, then:
\begin{align*}
    \mathbb E\left[
        w_t^{ij}B_t^{ij}(1-X_t^j)
    \right]
    =
    \mathbb E\left[
        \mathbb E\left[
            w_t^{ij}B_t^{ij}(1-X_t^j)
            \,\middle|\,
            \mathcal F_t^-
        \right]
    \right] =
    \mathbb E\left[
        w_t^{ij}B_t^{ij}(1-\tau_t)
    \right].
\end{align*}
And,
\begin{align*}
    \mathbb E\left[
        w_t^{ij}B_t^{ij}X_t^j
    \right]
    &=
    \mathbb E\left[
        w_t^{ij}B_t^{ij}\tau_t
    \right]
\end{align*}

Whenever \(B_t^{ij}=1\), we have $\tau_t>\tau_{\min}$.
Hence:
\[
    1-\tau_t
    \leq
    \frac{1-\tau_{\min}}{\tau_{\min}}\tau_t.
\]
Because \(w_t^{ij}B_t^{ij}\geq0\), it follows that
\begin{align*}
    \mathbb E\left[
        w_t^{ij}B_t^{ij}(1-X_t^j)
    \right]=
    \mathbb E\left[
        w_t^{ij}B_t^{ij}(1-\tau_t)
    \right]\leq
    \frac{1-\tau_{\min}}{\tau_{\min}}
    \mathbb E\left[
        w_t^{ij}B_t^{ij}\tau_t
    \right]=
    \frac{1-\tau_{\min}}{\tau_{\min}}
    \mathbb E\left[
        w_t^{ij}B_t^{ij}X_t^j
    \right].
\end{align*}
Summing over \(t=1,\ldots,T\) and using linearity of expectation proves the final stated inequality in the lemma.
\end{proof}

\subsection{Proof of \Cref{lem:high_trust_regret_rejections} (i.e. High Trust Disagreement Rounds):}
\begin{proof}
Consider the following decomposition for the regret contribution corresponding to the high-trust rounds of disagreement:
\begin{align*}
    \mathbb{E}[R_{H, D}(T)]&=\sum_{i=1}^K \Delta_i \mathbb{E}[\sum_{t=1}^T \mathbf{1}(a_t^c=i, a_t^a \neq i,\tau_t > \tau_{\min}) ]\\
    &= \sum_{i=1}^K \Delta_i \mathbb{E}[\sum_{t=1}^T \sum_{j \neq i} \mathbf{1}(a_t^c=i, a_t^a =j,\tau_t > \tau_{\min})]\\
    &=  \mathbb{E}[\sum_{t=1}^T \sum_{\substack{j \neq i\\ i, j \in [K]}} \Delta_i \mathbf{1}(a_t^c=i, a_t^a =j,\tau_t > \tau_{\min})]
\end{align*}
Recall the R.V.s $B_t^{ij}$ and $X_t^j$ from \Cref{lem:acceptance-charging}. At round $t$ for which  $B_t^{ij}=1$, we have the following event:
\[D_t^{ij}=\{a_t^h = i, a_t^a=j, \tau_t > \tau_{\min}\}\]
As $a_t^a \neq a_t^h$, then for $a_t^c = a_t^h=i$, we can see that:
\[\mathbf{1}(a_t^c=i, a_t^a =j, \tau_t > \tau_{\min}) = B_t^{ij}(1-X_t^j)\]
Hence, we have that:
\begin{align*}
\mathbb{E}[R_{H, D}(T)] = \mathbb{E}[\sum_{t=1}^T \sum_{i \neq j} \Delta_i B_t^{ij}(1-X_t^j)] \leq \mathbb{E}[\sum_{t=1}^T \sum_{\substack{j \neq i\\ i, j \in [K]}} \Delta_j (B_t^{ij})(1-X_t^j)]+\mathbb{E}[\sum_{t=1}^T \sum_{(i, j) \in \mathcal{P}} (\gamma_{ij}) (B_t^{ij})(1-X_t^j)]
\end{align*}
where the last inequality follows from the decomposition $\Delta_i \leq \Delta_j + (\Delta_i-\Delta_j)_+$, and only considering terms for which $\Delta_i \geq \Delta_j$ (i.e. the chosen arm is \textit{worse} than the recommended arm). For notational simplicity, we see that this corresponds to $(i, j)$ contained in the following set:
\[\mathcal{P} := \{(i, j): i, j \in [K], i\neq j, \Delta_i > \Delta_j\}\]
Applying \Cref{lem:acceptance-charging} and summing over $(i, j)$ where $i \neq j$, we first see:
\begin{align*}
    \mathbb{E}[\sum_{t=1}^T \sum_{\substack{j \neq i\\ i, j \in [K]}} \Delta_j (B_t^{ij})(1-X_t^j)] \leq \frac{1-\tau_{\min}}{\tau_{\min}} \mathbb{E}[\sum_{t=1}^T \sum_{\substack{j \neq i\\ i, j \in [K]}} \Delta_j (B_t^{ij})(X_t^j)]
\end{align*}
We see when $(B_t^{ij})(X_t^j)=1$, then:
$$B_t^{ij}(X_t^j)=\mathbf{1}\{a_t^c=j,\ a_t^a=j,\ a_t^h=i,  \tau_t>\tau_{\min}\}\leq \mathbf{1} \{a_t^c=j, a_t^a=j, \tau_t > \tau_{\min}\}$$
Hence:
\begin{align*}
    \mathbb{E}[\sum_{t=1}^T \sum_{\substack{j \neq i\\ i, j \in [K]}} \Delta_j (B_t^{ij})(X_t^j)] \leq \mathbb{E} [\sum_{t=1}^T \sum_{j=1}^K \Delta_j  \mathbf{1} \{a_t^c=j, a_t^a=j, \tau_t > \tau_{\min}\} ] \leq A_T
\end{align*}
The inequality follows from the key observation that, although the summation below ranges over all ordered pairs of distinct arms
$(i,j)$, there is no overcounting. Specifically, at every fixed round $t$, both
the preferred arm ($a_t^h$) and the proposed arm ($a_t^a$) take unique
values. Therefore, at round $t$, there is at most one ordered pair $(i, j)$ for which $B_t^{ij}=1$, as $a_t^h$ and $a_t^a$ are uniquely determined. Hence:
\begin{align}
 \mathbb{E}[\sum_{t=1}^T \sum_{\substack{j \neq i\\ i, j \in [K]}} \Delta_j (B_t^{ij})(1-X_t^j)]  \leq \frac{1-\tau_{\min}}{\tau_{\min}}A_T
\label{term:disagreement_1}
\end{align}
It remains to consider $\mathbb{E}[\sum_{t=1}^T \sum_{(i, j) \in \mathcal{P}} (\gamma_{ij}) (B_t^{ij})(1-X_t^j)]$. From \Cref{general_regret_high_trust_omit}, we first have:
\begin{align*}
    \mathbb{E}[\sum_{t=1}^T \sum_{(i, j) \in \mathcal{P}} (\gamma_{ij}) (B_t^{ij})(1-X_t^j)] \leq \frac{1}{\tau_{\min}} \sum_{(i, j) \in \mathcal{P}}\frac{\gamma_{ij}}{\exp(\gamma_{ij}^2/2)-1}
\end{align*}
And by \Cref{lem:high_gap_free_disagreement_sqrt}:
\begin{align*}
    \mathbb{E}[\sum_{t=1}^T \sum_{(i, j) \in \mathcal{P}} (\gamma_{ij}) (B_t^{ij})(1-X_t^j)] \leq \frac{\sqrt{2KT}}{\tau_{\min}} 
\end{align*}
Hence:
\begin{align}
    \mathbb{E}[\sum_{t=1}^T \sum_{(i, j) \in \mathcal{P}} (\gamma_{ij}) (B_t^{ij})(1-X_t^j)] \leq \min \{\frac{1}{\tau_{\min}} \sum_{(i, j) \in \mathcal{P}}\frac{\gamma_{ij}}{\exp(\gamma_{ij}^2/2)-1}, \frac{\sqrt{2KT}}{\tau_{\min}} \}
    \label{term:disagreement_2}
\end{align}
Combining \Cref{term:disagreement_1} and \Cref{term:disagreement_2}, we have:
\begin{align}
    \mathbb{E}[R_{H, D}(T)] &\leq \frac{1-\tau_{\min}}{\tau_{\min}}A_T + \min \{\frac{1}{\tau_{\min}} \sum_{(i, j) \in \mathcal{P}}\frac{\gamma_{ij}}{\exp(\gamma_{ij}^2/2)-1}, \frac{\sqrt{2KT}}{\tau_{\min}} \}
\end{align}
One can also check that: $\frac{\gamma_{ij}}{\exp(\gamma_{ij}^2/2)-1} \leq \frac{2}{\gamma_{ij}}$. After all, $e^x-1\geq x$ for all $x\geq0$. Hence:
\begin{align}
    \mathbb{E}[R_{H, D}(T)] &\leq \frac{1-\tau_{\min}}{\tau_{\min}}A_T + \min \{\frac{1}{\tau_{\min}} \sum_{(i, j) \in \mathcal{P}}\frac{2}{\gamma_{ij}}, \frac{\sqrt{2KT}}{\tau_{\min}} \}
\end{align}
\end{proof}

\subsection{Proof of \Cref{lem:low_trust_regret}
(i.e. Low-Trust Rounds)}

\begin{proof}
By the trust-aware protocol, whenever $\tau_t\leq\tau_{\min}$, we have
$a_t^r=a_t^h$, and hence $a_t^c=a_t^h$. Therefore, pathwise,
$$
R_L(T)
=
\sum_{t=1}^T
\Delta_{a_t^h}
\mathbf 1\{\tau_t\leq\tau_{\min}\}.
$$

Let $\mathcal L_0$ denote the possible initial low-trust block, with
$\mathcal L_0=\varnothing$ when $\tau_1>\tau_{\min}$, and let
$\mathcal L_1,\ldots,\mathcal L_B$ denote the remaining low-trust
blocks. By \Cref{lem:low_trust_block_length}, every low-trust block has
length at most $C_\tau$. Thus,
$$
\sum_{t\in\mathcal L_0}\Delta_{a_t^h}
\leq
C_\tau\Delta_{\max}.
$$

Now fix a noninitial low-trust block
$$
\mathcal L_b=\{s_b,\ldots,e_b\},
\qquad b\in[B],
$$
and let
$$
j_b:=a_{s_b-1}^c.
$$
Since $s_b$ begins a low-trust block, we have
$$
\tau_{s_b-1}>\tau_{\min}
\qquad\text{and}\qquad
\tau_{s_b}\leq\tau_{\min}.
$$
Under the trust-update rule, trust can decrease only when the
recommendation and human-preferred arm disagree, the recommendation is
accepted, and the realized reward is zero. Consequently,
$$
a_{s_b-1}^c
=
a_{s_b-1}^a
=
j_b,
\qquad
a_{s_b-1}^h\neq j_b.
$$

For every $t\in\mathcal L_b$,
$$
\Delta_{a_t^h}
\leq
\Delta_{j_b}
+
\left(\Delta_{a_t^h}-\Delta_{j_b}\right)_+.
$$
Therefore, via \Cref{lem:low_trust_block_length} applied to $b \geq 1$:
\begin{align*}
\sum_{t\in\mathcal L_b}\Delta_{a_t^h}\leq
|\mathcal L_b|\Delta_{j_b}
+
\sum_{t\in\mathcal L_b}
\left(\Delta_{a_t^h}-\Delta_{j_b}\right)_+\leq
2\Delta_{j_b}
+
\sum_{(i,j)\in\mathcal P}
\gamma_{ij}
\mathbf 1\{j_b=j\}
\sum_{t\in\mathcal L_b}
\mathbf 1\{a_t^h=i\},
\end{align*}
where
\[
\mathcal P
:=
\{(i,j)\in[K]^2:i\neq j,\ \Delta_i>\Delta_j\} \quad \text{and} \quad
\gamma_{ij}
:=
\Delta_i-\Delta_j
=
\mu_j-\mu_i.
\]
Summing over the noninitial low-trust blocks gives
\begin{align}
R_L(T)
&=\sum_{t \in \mathcal{L}_0}  \Delta_{a_t^h} + \sum_{b \in [B]} \sum_{t \in \mathcal{L}_b}  \Delta_{a_t^h}\\
& \leq C_\tau\Delta_{\max}
+
2\sum_{b=1}^B\Delta_{j_b}+
\sum_{(i,j)\in\mathcal P}
\gamma_{ij}
\sum_{b=1}^B
\mathbf 1\{j_b=j\}
\sum_{t\in\mathcal L_b}
\mathbf 1\{a_t^h=i\}.
\label{eq:low-trust-decomposition}
\end{align}

Since the low-trust blocks are disjoint maximal intervals, their starting times $s_b$ take on distinct values, i.e. $s_m \neq s_n$ for $m, n \in [B]$ s.t. $m \neq n$. Consequently, the boundary rounds $s_b-1$ preceding the noninitial blocks are also distinct. Moreover, for every
$b\in[B]$,
$$
a_{s_b-1}^c
=
a_{s_b-1}^a
=
j_b
\qquad\text{and}\qquad
\tau_{s_b-1}>\tau_{\min}.
$$
It follows that
\begin{align*}
\sum_{b=1}^B\Delta_{j_b}
&\leq
\sum_{t=1}^T\sum_{j=1}^K
\Delta_j
\mathbf 1\{
a_t^c=j,\,
a_t^a=j,\,
\tau_t>\tau_{\min}
\}.
\end{align*}
Taking expectations and recalling the definition of $A_T$ yields
$$
\mathbb E\left[
2\sum_{b=1}^B\Delta_{j_b}
\right]
\leq 2A_T.
$$

For the remaining term, \Cref{general_regret_low_trust_omit} gives
\begin{align*}
&\mathbb E\left[
\sum_{(i,j)\in\mathcal P}
\gamma_{ij}
\sum_{b=1}^B
\mathbf 1\{j_b=j\}
\sum_{t\in\mathcal L_b}
\mathbf 1\{a_t^h=i\}
\right]\leq
3
\sum_{(i,j)\in\mathcal P}
\frac{\gamma_{ij}}
{\exp(\gamma_{ij}^2/2)-1}\leq
3
\sum_{(i,j)\in\mathcal P}
\frac{2}{\gamma_{ij}},
\end{align*}
where the final inequality follows from
$e^x-1\geq x$ for $x\geq0$.

Similarly, \Cref{lem:gap_free_low_trust} gives
\begin{align*}
&\mathbb E\left[
\sum_{(i,j)\in\mathcal P}
\gamma_{ij}
\sum_{b=1}^B
\mathbf 1\{j_b=j\}
\sum_{t\in\mathcal L_b}
\mathbf 1\{a_t^h=i\}
\right]\leq
3\sqrt{2KT}
\end{align*}

Substituting these bounds into
\eqref{eq:low-trust-decomposition} and taking expectations yields
\begin{align*}
\mathbb E[R_L(T)]
&\leq
C_\tau\Delta_{\max}
+
2 A_T +
\min\left\{
3\sum_{(i,j)\in\mathcal P}\frac{2}{\gamma_{ij}},
3\sqrt{2KT}
\right\}.
\end{align*}
Finally, since $\Delta_{\max}\leq1$ for Bernoulli rewards,
\begin{align*}
\mathbb E[R_L(T)]
&\leq
C_\tau + 2A_T +
3\min\left\{
\sum_{(i,j)\in\mathcal P}\frac{2}{\gamma_{ij}},
\sqrt{2KT}
\right\}.
\end{align*}
\end{proof}

\subsection{Low-Trust Blocks (Definitions \& Lemmas):}
\label{low_trust_things}
\begin{definition}[Low-Trust Block] \label{def:low_trust_block} 
For a fixed trajectory over horizon $T$, a low-trust block is a maximal interval 
\[\mathcal{L}_b := \{s_b,s_b+1,\ldots,e_b\} \subseteq [T] \]
such that $$ \tau_t\leq \tau_{\min} \qquad \text{for every }t\in\mathcal{L}_b. $$ Equivalently, its endpoints satisfy 
\[\{s_b=1 \quad\text{or}\quad \tau_{s_b-1}>\tau_{\min}\} \quad \text{and} \quad  \{e_b=T \quad\text{or}\quad \tau_{e_b+1}>\tau_{\min}\}\]
\end{definition}

\begin{lemma}
\label{lem:low_trust_block_length}
     Under \Cref{alg:trust_aware_general}, suppose $\tau_1 >0$ and $\tau_{\min} \in [2\eta, 1)$. Let $\mathcal L_0$ denote the initial trust-block, where $\mathcal L_0=\emptyset$ if $\tau_1 > \tau_{min}$. Let $\mathcal L_1, \ldots \mathcal L_B$ denote the noninitial low-trust blocks. Then, for $C_\tau:= \lceil \frac{\tau_{\min}}{\eta}\rceil$:
     \begin{align*}
         |\mathcal L_0| \leq C_\tau, \quad |\mathcal L_b| \leq 2 \quad \forall b \geq 1.
     \end{align*}
\end{lemma}

\begin{proof}

    Consider $\mathcal L_0$ rounds, and assume for the sake of contradiction that $|\mathcal L_0| > C_\tau$. Hence, $\tau_{C_\tau+1} \leq \tau_{min} $ As $\tau_1>0$, applying the agreement update to trust $m$ times means that:
    \[\tau_{C_\tau+1} \geq \min\{1, \tau_1+ C_\tau\eta\} > \tau_{min}\]
    as $C_\tau\eta \geq \tau_{min}$ by definition of $C_\tau$, $\tau_1>0$ and $1>\tau_{min}$. We have a contradiction on  $\tau_{C_\tau+1}$ and hence $|\mathcal L_0| \leq C_\tau$.

    Now consider some $\mathcal L_b$ for $b \geq 1$, where:
    $$
    \mathcal{L}_b:=\{s_b,s_b+1,\ldots,e_b\}.
    $$
    By \Cref{lem:trust_positive}, $\tau_t>0$ for every $t$. First and foremost, by definition $\tau_{s_{b-1}}> \tau_{min}$. Trust always decrease by at most $2\eta$ for each step, so:
    \[\tau_{s_b} = \tau_{s_{b-1}}-2\eta > \tau_{min}-2\eta \geq 0\]
    Moreover, for
    every $t\in\mathcal{L}_b$, we have $\tau_t\leq\tau_{\min}$, so the
    trust-aware protocol sets $a_t^r=a_t^h$. Assume for the sake of contradiction that the block has at least 3 rounds, then:
    \[\tau_{s_{b+2}} \geq \min\{1, \tau_{s_b}+2\eta\} > \tau_{min}\]
    This would contradict $s_b+2 \in \mathcal L _b$, so hence $|\mathcal L_b| \leq 2$ for $b \geq 1$.
\end{proof}

\begin{lemma}
\label{lem:trust_positive}
    Under \Cref{alg:trust_aware_general}, when $\tau_1 >0$ and $\tau_{\min} \geq 2\eta$, then for all $t \in [T]$, then $\tau_t > 0$.
\end{lemma}

\begin{proof}
We proceed by induction on \(t\). Already, $\tau_1 >0$.
Now suppose that \(\tau_t>0\). 

If $\tau_t\leq\tau_{\min}$, then the Trust-Aware protocol sets $a_t^r=a_t^h$. Hence the recommended and preferred arms agree, and the trust update satisfies $\tau_{t+1}
    \geq
    \min\{\tau_t+\eta,1\}
    >
    0$.

Now suppose that $\tau_t>\tau_{\min}$. Trust either increases, remains unchanged, or decreases by \(2\eta\). In the latter case, $\tau_{t+1}
    =
    \max\{0,\tau_t-2\eta\}$.
Since $\tau_t>\tau_{\min}\geq 2\eta$, then $\tau_t-2\eta
    >
    \tau_{\min}-2\eta
    \geq
    0$.
Therefore $ \tau_{t+1}
    =
    \tau_t-2\eta
    >
    0$.
Thus it is always true that $\tau_{t+1}>0$ when $\tau_t >0$. The proof by induction concludes.
\end{proof}

\begin{lemma}{Modified Hoeffding's Inequality:}
\label{lem:modified_hfding}
For every arm \(k\in[K]\), let $r_{k,1},r_{k,2},\ldots
    \overset{\mathrm{i.i.d.}}{\sim}
    \operatorname{Bernoulli}(\mu_k)$ denote the i.i.d. reward sequence associated with arm \(k\). We let $r_{k,1}$ correspond to the initialization reward. For every \(s\geq 1\), define
\[
    \widehat{\mu}_{k,s}
    :=
    \frac{1}{s}
    \sum_{\ell=1}^{s}r_{k,\ell}.
\]
The empirical mean available at the beginning of round \(t\) is hence $\widehat{\mu}_k(t-1)=\widehat{\mu}_{k,n_k(t-1)}$, where $n_k(t-1)$ denotes the pulls of arm $k$ up before time $t$. Fix \((i,j)\in\mathcal P\), and consider $\gamma_{ij}
    =
    \mu_j-\mu_i
    >
    0$.
We then have, when $\gamma_{ij}>0$, then, for events:
\begin{align*}
    U_{i, s}^{ij} := \{\hat{\mu}_{i,s}-\mu_i \geq \frac{\gamma_{ij}}{2}\}, \quad
    L_{j, s}^{ij} := \{\mu_j-\hat{\mu}_{j,s} \geq \frac{\gamma_{ij}}{2}\}
\end{align*}
Then:
\begin{align*}
    \sum_{s=1}^\infty \mathbb{P}(U_{i, s}^{ij}) \leq \frac{1}{\exp(\gamma_{ij}^2/2)-1} \quad \text{and} \quad \sum_{s=1}^\infty \mathbb{P}(L_{j, s}^{ij}) \leq \frac{1}{\exp(\gamma_{ij}^2/2)-1}
\end{align*}
\end{lemma}
\begin{proof}
    The proof invokes a straightforward application of Hoeffding's Inequality. First, we can see that:
    \begin{align}
        \mathbb{P}(U_{i, s}^{ij} ) &\leq \exp (\frac{-s\gamma_{ij}^2}{2}), \quad \mathbb{P}(L_{j, s}^{ij}) \leq \exp(\frac{-s\gamma_{ij}^2}{2})
        \label{sum}
    \end{align}
    Furthermore, we have that the infinite geometric series has bound:
    \begin{align}
        \sum_{s=1}^\infty \exp(\frac{-s\gamma_{ij}^2}{2}) \leq  \frac{1}{\exp(\gamma_{ij}^2/2)-1}
        \label{series}
    \end{align}
    from which we sum the terms in \Cref{sum} over $s\in [1, \infty]$ to apply \Cref{series} to receive the final lemma's bound. 
\end{proof}

\begin{lemma}[High-Trust Disagreement Bound for Additional Term]
\label{general_regret_high_trust_omit}
    Given the setup in \Cref{thm:general_regret} and its proof, we have:
    \begin{align}
        &\mathbb{E}[\sum_{t=1}^T \sum_{(i, j) \in \mathcal{P}} (\gamma_{ij}) (B_t^{ij})(1-X_t^j)]\leq \frac{1}{\tau_{\min}} \sum_{(i, j) \in \mathcal{P}}\frac{\gamma_{ij}}{\exp(\gamma_{ij}^2/2)-1}
        \label{final_high_trust_omit_term}
    \end{align}
\end{lemma}
\begin{proof}
Fix $(i,j)\in\mathcal P$. Since
$$
\gamma_{ij}
=
\Delta_i-\Delta_j
=
\mu_j-\mu_i
>
0,
$$
we have $\mu_j>\mu_i$. Moreover, whenever $B_t^{ij}=1$, the human
prefers arm $i$, so $\widehat\mu_i(t-1)\geq\widehat\mu_j(t-1)$. Hence:
\begin{align*}
\left\{
\widehat\mu_i(t-1)\geq\widehat\mu_j(t-1)
\right\}
\subseteq&
\left\{
\widehat\mu_i(t-1)-\mu_i
\geq
\frac{\gamma_{ij}}{2}
\right\}\cup
\left\{
\mu_j-\widehat\mu_j(t-1)
\geq
\frac{\gamma_{ij}}{2}
\right\}.
\end{align*}
Thus:
\begin{align*}
    &\mathbb{E}[\sum_{t=1}^T \sum_{(i, j) \in \mathcal{P}} (\gamma_{ij}) (B_t^{ij})(1-X_t^j)]=\sum_{(i, j) \in \mathcal{P}}
    \mathbb{E}[\sum_{t=1}^T(\gamma_{ij}) (B_t^{ij})(1-X_t^j)\mathbf{1}(\hat{\mu}_i(t-1) \geq \hat{\mu}_j(t-1)] 
\end{align*}
Furthermore, the above term inside the summation over $\sum_{(i, j) \in \mathcal{P}}$ is upper bounded by:
\begin{align}
    &\mathbb{E}[\sum_{t=1}^T(\gamma_{ij}) (B_t^{ij})(1-X_t^j)\mathbf{1}(\hat{\mu}_i(t-1) \geq \hat{\mu}_j(t-1)] \\
    &\leq \mathbb{E}[\sum_{t=1}^T  (\gamma_{ij}) (B_t^{ij})(1-X_t^j) (\mathbf{1} (\hat{\mu}_i(t-1) \geq \mu_i + \frac{\gamma_{ij}}{2}))]+\mathbb{E}[\sum_{t=1}^T (\gamma_{ij}) (B_t^{ij})(1-X_t^j)(\mathbf{1}( \hat{\mu}_j(t-1) \leq \mu_j - \frac{\gamma_{ij}}{2}))]
    \label{breakup}
\end{align}
Let us consider the first term in the above summation, and the event $U_{i,S}^{ij}$ from \Cref{lem:modified_hfding}.
Then, as every round counted when $B_{t}^{ij} (1-X_t^j)=1$ increments the count $n_i(t-1)$ by one: hence each possible sample size $s$ in the $\sum_{s=1}^\infty$ can occur also at most once, and thus, pathwise: 
\begin{align*}
    &\sum_{t=1}^T (B_t^{ij})(1-X_t^j) \big(\mathbf{1} (\hat{\mu}_i(t-1) \geq \mu_i + \frac{\gamma_{ij}}{2}) \big)\leq [\sum_{s=1}^{\infty} \mathbf{1}(U_{i,s}^{ij})]
\end{align*}
and thus, by using  $\sum_{s=1}^\infty \mathbb{P}(U_{i,s}^{ij}) \leq \frac{1}{\exp(\gamma_{ij}^2/2)-1}$ from \Cref{lem:modified_hfding}, then:
\begin{align}
    &\mathbb{E}[\sum_{t=1}^T (B_t^{ij})(1-X_t^j) \big(\mathbf{1} (\hat{\mu}_i(t-1) \geq \mu_i + \frac{\gamma_{ij}}{2}) \big)]\leq 
    \frac{1}{\exp(\gamma_{ij}^2/2)-1}
    \label{part_1}
\end{align}
Now, let us consider the second term in the above summation. Applying \Cref{lem:acceptance-charging}, we first bound the expectation of the following value: 
\begin{align*}
   \mathbb{E}[\sum_{t=1}^T \sum_{(i, j) \in \mathcal{P}} \gamma_{ij} B_t^{ij}(1-X_t^j)\mathbf{1}( \hat{\mu}_j(t-1) \leq \mu_j - \frac{\gamma_{ij}}{2})] \leq \frac{1-\tau_\text{min}}{\tau_\text{min}} \mathbb{E}[\sum_{t=1}^T \sum_{(i, j) \in \mathcal{P}} \gamma_{ij}B_t^{ij}X_t^j\mathbf{1}( \hat{\mu}_j(t-1) \leq \mu_j - \frac{\gamma_{ij}}{2})]
\end{align*}
as $\hat{\mu}_i(t-1)$ are well defined by filtration $\mathcal{F}_t^{-}$ (i.e they are the empirical means defined by counts \textit{prior} to round $t$, and arm-dependent constants $\gamma_{ij}$). Also consider the event $L_{j, s}^{ij}$ from \Cref{lem:modified_hfding} defined for arms ($i, j$). As every round counted when $B_t^{ij}(X_t^j)$ increments the count for $n_j(t-1)$ by 1, we can similarly see that for one trajectory determined by the algorithm:
\[\sum_{t=1}^T (B_t^{ij})(X_t^j) \big(\mathbf{1} (\hat{\mu}_j(t-1) \leq \mu_j - \frac{\gamma_{ij}}{2}) \big) \leq \sum_{s=1}^\infty \mathbf{1} (L_{j, s}^{ij})\]
Then, as $\sum_{s=1}^\infty \mathbb{P}(L_{j,s}^{ij}) \leq \frac{1}{\exp(\gamma_{ij}^2/2)-1}$ from \Cref{lem:modified_hfding} and using \Cref{lem:acceptance-charging} for a fixed ($(i, j) \in \mathcal{P}$):
\begin{align}
    \mathbb{E}[\sum_{t=1}^T (B_t^{ij})(1-X_t^j)\big(\mathbf{1}( \hat{\mu}_j(t-1) \leq \mu_j - \frac{\gamma_{ij}}{2})\big)
    &\leq \frac{1-\tau_\text{min}}{\tau_\text{min}} \mathbb{E}[\sum_{t=1}^T (B_t^{ij})X_t^j\big(\mathbf{1}( \hat{\mu}_j(t-1) \leq \mu_j - \frac{\gamma_{ij}}{2})\big)\\
    &\leq \frac{1-\tau_{\min}}{\tau_{\min}}  ( \frac{1}{\exp(\gamma_{ij}^2/2)-1}) \label{part_2}
\end{align}

Thus, multiplying \Cref{part_1} and \Cref{part_2} by $\gamma_{ij}$ and substituting the resulting bounds into \Cref{breakup} decomposition, and summing over $(i, j) \in \mathcal{P}$:
\begin{align*}
    &\mathbb{E}[\sum_{t=1}^T \sum_{(i, j) \in \mathcal{P}} (\gamma_{ij}) (B_t^{ij})(1-X_t^j)]\leq \frac{1}{\tau_{\min}} \sum_{(i, j) \in \mathcal{P}}\frac{\gamma_{ij}}{\exp(\gamma_{ij}^2/2)-1}
\end{align*}
\end{proof}

\begin{lemma}[Low-Trust Bound for Additional Term]
\label{general_regret_low_trust_omit}
    Given the setup in \Cref{thm:general_regret} and its proof, we have:
    \begin{align*}
    &\mathbb E\left[
    \sum_{(i,j)\in\mathcal P}
    \gamma_{ij}
    \sum_{b=1}^B
    \mathbf{1}(a_{s_b-1}^c=j)
    \sum_{t\in\mathcal L_b}
    \mathbf 1\{a_t^h=i\}
    \right]\leq
    3
    \sum_{(i,j)\in\mathcal P}
    \frac{\gamma_{ij}}
    {\exp(\gamma_{ij}^2/2)-1}
    \end{align*}
\end{lemma}
\begin{proof}
    Let us now consider for some $(i, j) \in \mathcal{P}$.
Recall that $\mathbf{1}(a_t^h=i) \leq \mathbf{1}(\hat{\mu}_i(t-1) \geq \hat{\mu}_j(t-1))$, and thus:
$$\sum_{b=1}^B \sum_{t \in \mathcal{L}_b} \mathbf{1}(a_{s_b-1}^c=j)\mathbf{1}(a_t^h=i) \leq \sum_{b=1}^B \sum_{t \in \mathcal{L}_b} \mathbf{1}(a_{s_b-1}^c=j)\mathbf{1}(a_t^h=i) \mathbf{1}(\hat{\mu}_i(t-1) \geq \hat{\mu}_j(t-1))$$
Also:
$$\mathbf{1}(\hat{\mu}_i(t-1) \geq \hat{\mu}_j(t-1)) \leq \mathbf{1}(U_{i, n_i(t-1)}^{ij}) + \mathbf{1}(L_{j, n_j(t-1)}^{ij})$$
We have first, for one fixed reward-action sequence over the Trust Aware Protocol, that:
\begin{align*}
    &\sum_{b=1}^B \sum_{t \in \mathcal{L}_b} \mathbf{1}(a_{s_b-1}^c=j)\mathbf{1}(a_t^h=i) \mathbf{1}(U_{i, n_i(t-1)}^{ij})\\
    &\leq \sum_{b=1}^B \sum_{t \in \mathcal{L}_b} \mathbf{1}(a_t^h=i) \mathbf{1}(U_{i, n_i(t-1)}^{ij}) \\
    &\leq \sum_{s=1}^\infty \mathbf{1}(U_{i, s}^{ij})
\end{align*}
For $\tau_t\leq\tau_{\min}$, the Trust-Aware protocol sets $a_t^c=a_t^h$. Thus, on every low-trust round for which $a_t^h=i$, arm $i$ is pulled. Let $\mathcal L_1,\ldots,\mathcal L_B$ denote the noninitial low-trust blocks, so that $s_b>1$ for every $b\in[B]$. Consequently, across successive rounds
$$t\in\bigcup_{b\in[B]}\mathcal L_b\qquad\text{such that}\qquad a_t^h=i,$$
the pre-round counts $n_i(t-1)$ are strictly increasing. Therefore, each sample-size index $s=n_i(t-1)$ can occur at most  once, which proves the second inequality above. Also consider, for fixed $(i, j) \in \mathcal{P}$:
\[\sum_{b=1}^B \sum_{t \in \mathcal{L}_b} \mathbf{1}(a_{s_b-1}^c=j)\mathbf{1}(a_t^h=i)\mathbf{1}(L_{j, n_j(t-1)}^{ij})\]
Here, $\mathbf 1(a_{s_b-1}^c=j)$ restricts attention to low-trust blocks whose preceding boundary round pulls arm (j). Consider two such blocks $\mathcal L_b$ and $\mathcal L_{b'}$ with non-zero values in the above summation, with (b<b'). Since the boundary round preceding $\mathcal L_{b'}$ occurs after every round in $\mathcal L_b$ and pulls arm (j), the values of $n_j(t)$ attained in these two blocks cannot overlap. In particular, the pull count of arm (j) at the beginning of block $b'$ is strictly greater than every value of $n_j(t)$  attained in $b$.

Within a fixed block $\mathcal L_b$ , however, the value of $n_j(t)$ need not increase at every round, since arm (j) need not be chosen during that block. Because $|\mathcal L_b|\leq 2$, any fixed sample-size index (s) can occur at most twice within that block. Since the sets of sample-size indices attained by distinct contributing blocks are disjoint, each (s) can occur at most two times in total.
\begin{align*}
    &\sum_{b=1}^B \sum_{t \in \mathcal{L}_b} \mathbf{1}(a_{s_b-1}^c=j)\mathbf{1}(a_t^h=i)\mathbf{1}(L_{j, n_j(t-1)}^{ij})\\
    &\leq \sum_{b=1}^B \sum_{t \in \mathcal{L}_b} \mathbf{1}(a_{s_b-1}^c=j)\mathbf{1}(L_{j, n_j(t-1)}^{ij})\\
    &\leq 2\sum_{s=1}^\infty \mathbf{1}(L_{j, s}^{ij})
\end{align*}
Combining the above observations as well as applying \Cref{lem:modified_hfding}, we have:
\begin{align*}
    &\mathbb{E}[\sum_{(i, j)\in \mathcal{P}}(\gamma_{ij}) \sum_{b=1}^B  \mathbf{1}(a_{s_b-1}^c=j) \sum_{t \in \mathcal{L}_b}\mathbf{1}(a_t^h=i)]\\
    &\leq \sum_{(i, j)\in \mathcal{P}}(\gamma_{ij}) (\mathbb{E}[2\sum_{s=1}^\infty \mathbf{1}(L_{j, s}^{ij})]+\mathbb{E}[\sum_{s=1}^\infty \mathbf{1}(U_{i, s}^{ij})])\\
    &\leq 3\sum_{(i, j)\in \mathcal{P}} (\frac{\gamma_{ij}}{\exp(\gamma_{ij}^2/2)-1})
\end{align*}
\end{proof}

\begin{lemma}[Gap-Free High-Trust Disagreement Bound for Additional Term]
\label{lem:high_gap_free_disagreement_sqrt}
Suppose that every arm is initialized once and that the human's preferred
arm satisfies
$$
a_t^h\in\arg\max_{k\in[K]}\widehat\mu_k(t-1).
$$
For distinct arms $i,j\in[K]$, recall from \Cref{lem:acceptance-charging} that:
$$
B_t^{ij}
:=
\mathbf 1\left\{
a_t^h=i,\;
a_t^a=j,\;
\tau_t>\tau_{\min}
\right\},
\qquad
X_t^j
:=
\mathbf 1\{a_t^c=j\}.
$$
Let
$$
\mathcal P
:=
\left\{
(i,j)\in[K]^2:\mu_j>\mu_i
\right\},
\qquad
\gamma_{ij}:=\mu_j-\mu_i.
$$
Then
$$
\mathbb E\left[
\sum_{t=1}^T
\sum_{(i,j)\in\mathcal P}
\gamma_{ij}B_t^{ij}(1-X_t^j)
\right]
\leq
\frac{\sqrt{2KT}}{\tau_{\min}}.
$$
\end{lemma}

\begin{proof}
Define
$$
\Gamma_T
:=
\mathbb E\left[
\sum_{t=1}^T
\sum_{(i,j)\in\mathcal P}
\gamma_{ij}B_t^{ij}(1-X_t^j)
\right].
$$

On the event $B_t^{ij}=1$, the human prefers arm $i$ to recommended arm $j$.
Therefore,
$$
\widehat\mu_i(t-1)
\geq
\widehat\mu_j(t-1).
$$
Since $(i,j)\in\mathcal P$, we have $\gamma_{ij}=\mu_j-\mu_i>0$, and
hence
\begin{align*}
\gamma_{ij}
&=
\mu_j-\mu_i\\
&=
\bigl(\mu_j-\widehat\mu_j(t-1)\bigr)
+
\bigl(\widehat\mu_j(t-1)-\widehat\mu_i(t-1)\bigr)
+
\bigl(\widehat\mu_i(t-1)-\mu_i\bigr)\\
&\leq
\bigl(\mu_j-\widehat\mu_j(t-1)\bigr)_+
+
\bigl(\widehat\mu_i(t-1)-\mu_i\bigr)_+ \quad \text{as $\widehat\mu_i(t-1)
\geq
\widehat\mu_j(t-1)$}
\end{align*}
Hence
$
\Gamma_T
\leq
\Gamma_T^+
+
\Gamma_T^-
$, where
\begin{align*}
\Gamma_T^+
&:=
\mathbb E\left[
\sum_{t=1}^T
\sum_{(i,j)\in\mathcal P}
B_t^{ij}(1-X_t^j)
\bigl(\widehat\mu_i(t-1)-\mu_i\bigr)_+
\right],\quad \text{and} \quad
\Gamma_T^-:=
\mathbb E\left[
\sum_{t=1}^T
\sum_{(i,j)\in\mathcal P}
B_t^{ij}(1-X_t^j)
\bigl(\mu_j-\widehat\mu_j(t-1)\bigr)_+
\right].
\end{align*}

We first bound $\Gamma_T^+$. For $x\in[0,1]$, define
$$
N_x^+
:=
\sum_{t=1}^T
\sum_{(i,j)\in\mathcal P}
B_t^{ij}(1-X_t^j)
\mathbf 1\left\{
\widehat\mu_i(t-1)-\mu_i\geq x
\right\}.
$$
On the event $B_t^{ij}(1-X_t^j)=1$, arm $j$ is recommended but
rejected, and the human-preferred arm $i$ is chosen. Thus, for
each fixed arm $i$, the pre-round counts $n_i(t-1)$ associated with
successive counted rounds are strictly increasing. Moreover, at every
round $t$, there is at most one ordered pair $(i,j)$ for which
$B_t^{ij}=1$, because $a_t^h$ and $a_t^a$ are uniquely determined.
Therefore,
\begin{align*}
N_x^+
&=
\sum_{t=1}^T
\sum_{(i,j)\in\mathcal P}
B_t^{ij}(1-X_t^j)
\mathbf 1\left\{
\widehat\mu_i(t-1)-\mu_i\geq x
\right\}\\
&\leq
\sum_{t=1}^T
\sum_{i=1}^K
\mathbf 1\{a_t^c=i\}
\mathbf 1\left\{
\widehat\mu_i(t-1)-\mu_i\geq x
\right\}\\
&\leq
\sum_{i=1}^K
\sum_{s=1}^T
\mathbf 1\left\{
\widehat\mu_{i,s}-\mu_i\geq x
\right\}.
\end{align*}
 Also, $N_x^+\leq T$. Hence,
\begin{align*}
\mathbb{E}[N_x^+]
&\leq
\min\left\{
T,\;
\sum_{k=1}^K
\sum_{s=1}^T
 \mathbb{P}\left(
\widehat\mu_{k,s}-\mu_k\geq x
\right)
\right\}.
\end{align*}
By Hoeffding's inequality, as $r_{k, l}$ are i.i.d. Bernoulli, then:
$$
 \mathbb{P}\left(
\widehat\mu_{k,s}-\mu_k\geq x
\right)
\leq
e^{-2sx^2}.
$$
Therefore,
\begin{align*}
\mathbb{E}[N_x^+]
&\leq
\min\left\{
T,\;
K\sum_{s=1}^{\infty}e^{-2sx^2}
\right\}=
\min\left\{
T,\;
\frac{K}{e^{2x^2}-1}
\right\}\leq
\min\left\{
T,\;
\frac{K}{2x^2}
\right\},
\end{align*}
where the last inequality follows from $e^u-1\geq u$.

Let's now return to 
$$\Gamma_T^+:=
\mathbb E\left[
\sum_{t=1}^T
\sum_{(i,j)\in\mathcal P}
B_t^{ij}(1-X_t^j)
\bigl(\widehat\mu_i(t-1)-\mu_i\bigr)_+
\right]$$
Let $Z_t^{ij} := B_t^{ij}(1-X_t^j)
\bigl(\widehat\mu_i(t-1)-\mu_i\bigr)_+ = B_t^{ij}(1-X_t^j)M_t^i$, where $M_t^i:=\bigl(\widehat\mu_i(t-1)-\mu_i\bigr)_+$ and we have that $Z_t^{ij} \in [0, 1]$.
As $M_t^i \in [0, 1]$ as we restrict ourselves to Bernoulli reward distributions, then:
\[M_t^i = \int_0^1 \mathbf{1}(M_t^i \geq x) dx\]
Multiplying by the additional binary variables $B_t^{ij}(1-X_t^j)$, we have:
\begin{align*}
    B_t^{ij}(1-X_t^j)M_t^i = \int_0^1 B_t^{ij}(1-X_t^j)\mathbf{1}(M_t^i \geq x) dx
\end{align*}
Therefore:
\begin{align*}
    \Gamma_T^+ &= \mathbb{E} \big[\sum_{t=1}^T
\sum_{(i,j)\in\mathcal P}  B_t^{ij}(1-X_t^j)M_t^i \big]\\
&=\mathbb{E}\big[\sum_{t=1}^T
\sum_{(i,j)\in\mathcal P}  \int_0^1 B_t^{ij}(1-X_t^j)\mathbf{1}(M_t^i \geq x) dx]\\
&=\mathbb{E} [\int_0^1 \sum_{t=1}^T
\sum_{(i,j)\in\mathcal P}  B_t^{ij}(1-X_t^j)\mathbf{1}(M_t^i \geq x) dx]\\
&= \int_0^1 \mathbb{E}[N_x^+]\,dx\\
& \leq \int_0^1 \min\{T, \frac{K}{2x^2}\}dx
\end{align*}
Now, let:
$$
x_0:=\sqrt{\frac{K}{2T}}.
$$
If $x_0\leq1$, then
\begin{align*}
\Gamma_T^+
&\leq
\int_0^{x_0}T\,dx
+
\int_{x_0}^1\frac{K}{2x^2}\,dx=
Tx_0
+
\frac{K}{2}
\left(
\frac{1}{x_0}-1
\right)\leq
\sqrt{\frac{KT}{2}}
+
\sqrt{\frac{KT}{2}}=
\sqrt{2KT}.
\end{align*}
If $x_0>1$, then $K>2T$, and the trivial estimate gives $\Gamma_T^+\leq T\leq\sqrt{2KT}$. Overall, we have that: 
$$
\Gamma_T^+
\leq
\sqrt{2KT}.
$$

We now bound $\Gamma_T^-$. For each $(i,j)\in\mathcal P$, set
$
w_t^{ij}
:=
\bigl(\mu_j-\widehat\mu_j(t-1)\bigr)_+.
$
This weight is nonnegative and $\mathcal F_t^-$-measurable. By \Cref{lem:acceptance-charging},
\begin{align*}
\Gamma_T^-
&\leq
\frac{1-\tau_{\min}}{\tau_{\min}}
\mathbb E\left[
\sum_{t=1}^T
\sum_{(i,j)\in\mathcal P}
B_t^{ij}X_t^j
\bigl(\mu_j-\widehat\mu_j(t-1)\bigr)_+
\right].
\end{align*}
For $x\in[0,1]$, define
\[N_x^-
:=
\sum_{t=1}^T
\sum_{(i,j)\in\mathcal P}
B_t^{ij}(X_t^j)
\mathbf 1\left\{\mu_j-
\widehat\mu_j(t-1)\geq x
\right\}\]
Under the same principles as the bounds on $N_x^+$, we note the following: first, on $B_t^{ij}X_t^j=1$, the recommendation is accepted and arm $j$ is chosen. Hence, for each fixed $j$, the corresponding values of
$n_j(t-1)$ are again distinct. Therefore:
\[N_x^- \leq \sum_{j=1}^K \sum_{s=1}^T \mathbf{1} \{\mu_j - \hat\mu_{j,s} \geq x\}\]
and hence, with using the lower-tail Hoeffding inequality
$
 \mathbb{P}\left(
\mu_k-\widehat\mu_{k,s}\geq x
\right)
\leq
e^{-2sx^2}
$,
we get:
\begin{align*}
    \mathbb E\left[
\sum_{t=1}^T
\sum_{(i,j)\in\mathcal P}
B_t^{ij}X_t^j
\bigl(\mu_j-\widehat\mu_j(t-1)\bigr)_+
\right]  = \int_0^1 \mathbb{E}[N_x^-] \,dx \leq \sqrt{2KT}
\end{align*}
Hence,
$$
\Gamma_T^-
\leq
\frac{1-\tau_{\min}}{\tau_{\min}}
\sqrt{2KT}.
$$
Combining the two upper bounds:
\begin{align*}
\Gamma_T\leq
\Gamma_T^+
+
\Gamma_T^-\leq
\left(
1+
\frac{1-\tau_{\min}}{\tau_{\min}}
\right)\sqrt{2KT}=
\frac{\sqrt{2KT}}{\tau_{\min}}.
\end{align*}
\end{proof}

\begin{lemma}[Gap-Free Low-Trust Misordering Bound]
\label{lem:gap_free_low_trust}
Suppose that every arm is initialized once and that the conditions of \Cref{thm:general_regret} hold. Let
$$
\mathcal B_\partial
:=
\{b\in[B]:s_b>1\}
$$
denote the set of low-trust blocks that do not start at $t=1$.
Then
\begin{align*}
&\mathbb E\left[
\sum_{(i,j)\in\mathcal P}
\gamma_{ij}
\sum_{b\in\mathcal B_\partial}
\sum_{t\in\mathcal L_b}
\mathbf 1\{a_{s_b-1}^c=j\}
\mathbf 1\{a_t^h=i\}
\right]\leq
3\sqrt{2KT}.
\end{align*}
\end{lemma}

\begin{proof}
Define
\begin{align*}
\Gamma_T^L
:=
\mathbb E\left[
\sum_{(i,j)\in\mathcal P}
\gamma_{ij}
\sum_{b\in\mathcal B_\partial}
\sum_{t\in\mathcal L_b}
\mathbf 1\{a_{s_b-1}^c=j\}
\mathbf 1\{a_t^h=i\}
\right].
\end{align*}

Fix $b\in\mathcal B_\partial$, $t\in\mathcal L_b$, and
$(i,j)\in\mathcal P$. On the event
$
\{a_{s_b-1}^c=j,\;a_t^h=i\},
$
the human prefers arm $i$ to arm $j$, and hence:
$
\widehat\mu_i(t-1)
\geq
\widehat\mu_j(t-1).
$
Similar to \Cref{lem:high_gap_free_disagreement_sqrt}, we then have that on the above event:
\begin{align*}
\gamma_{ij}\leq
\bigl(\widehat\mu_i(t-1)-\mu_i\bigr)_+
+
\bigl(\mu_j-\widehat\mu_j(t-1)\bigr)_+.
\end{align*}

It follows that
$$
\Gamma_T^L
\leq
\Gamma_{T,L}^+
+
\Gamma_{T,L}^-
$$
where
\begin{align*}
\Gamma_{T,L}^+
&:=
\mathbb E\left[
\sum_{b\in\mathcal B_\partial}
\sum_{t\in\mathcal L_b}
\sum_{(i,j)\in\mathcal P}
\mathbf 1\{a_{s_b-1}^c=j\}
\mathbf 1\{a_t^h=i\}
\bigl(\widehat\mu_i(t-1)-\mu_i\bigr)_+
\right],\\
\Gamma_{T,L}^-
&:=
\mathbb E\left[
\sum_{b\in\mathcal B_\partial}
\sum_{t\in\mathcal L_b}
\sum_{(i,j)\in\mathcal P}
\mathbf 1\{a_{s_b-1}^c=j\}
\mathbf 1\{a_t^h=i\}
\bigl(\mu_j-\widehat\mu_j(t-1)\bigr)_+
\right].
\end{align*}

We first bound $\Gamma_{T,L}^+$. For $x\in[0,1]$, define
\begin{align*}
N_{L,x}^+
:=
\sum_{b\in\mathcal B_\partial}
\sum_{t\in\mathcal L_b}
\sum_{(i,j)\in\mathcal P}
&\mathbf 1\{a_{s_b-1}^c=j\}
\mathbf 1\{a_t^h=i\}\times
\mathbf 1\left\{
\widehat\mu_i(t-1)-\mu_i\geq x
\right\}.
\end{align*}
On every low-trust round, the Trust-Aware protocol sets
$a_t^r=a_t^h$, and hence
$
a_t^c=a_t^h.
$
Therefore, whenever $a_t^h=i$, arm $i$ is chosen at round $t$. It follows that, for each fixed arm $i$, the values of $n_i(t-1)$ contributing to the $\hat\mu_i(t-1)$ terms appearing in $N_{L,x}^+$ are unique. 
Moreover, at every round there is only one preferred arm and only one
preceding boundary arm. Hence, the sum over $(i,j)$ creates no
multiplicity. We therefore have the pathwise bound:
\begin{align*}
N_{L,x}^+
&=
\sum_{b\in\mathcal B_\partial}
\sum_{t\in\mathcal L_b}
\sum_{(i,j)\in\mathcal P}
\mathbf 1\{a_{s_b-1}^c=j\}
\mathbf 1\{a_t^h=i\}\times
\mathbf 1\left\{
\widehat\mu_i(t-1)-\mu_i\geq x
\right\}\\
&\leq \sum_{b\in\mathcal B_\partial}
\sum_{t\in\mathcal L_b} \sum_{i=1}^K \mathbf{1}(a_t^h=i)
\mathbf 1\left\{
\widehat\mu_i(t-1)-\mu_i\geq x \right\}\\
&\leq \sum_{b\in\mathcal B_\partial}
\sum_{t\in\mathcal L_b} \sum_{i=1}^K \mathbf{1}(a_t^c=i)
\mathbf 1\left\{
\widehat\mu_i(t-1)-\mu_i\geq x \right\}\\
&\leq \sum_{t=1}^T \sum_{i=1}^K  \mathbf{1}(a_t^c=i)
\mathbf 1\left\{
\widehat\mu_i(t-1)-\mu_i\geq x \right\}\\
&\leq
\sum_{i=1}^K
\sum_{s=1}^T
\mathbf 1\left\{
\widehat\mu_{i,s}-\mu_i\geq x
\right\}.
\end{align*}
where we also note that $N_{L,x}^+\leq T$.
Taking expectations and applying Hoeffding's inequality gives
\begin{align*}
\mathbb{E}[N_{L,x}^+]
&\leq
\min\left\{
T,\;
\sum_{k=1}^K
\sum_{s=1}^T
 \mathbb{P}\left(
\widehat\mu_{k,s}-\mu_k\geq x
\right)
\right\}\\
&\leq
\min\left\{
T,\;
K\sum_{s=1}^{\infty}e^{-2sx^2}
\right\}\\
&=
\min\left\{
T,\;
\frac{K}{e^{2x^2}-1}
\right\}\\
&\leq
\min\left\{
T,\;
\frac{K}{2x^2}
\right\}.
\end{align*}
Similar to the techniques used in \Cref{lem:high_gap_free_disagreement_sqrt}, we can check that:
$$
\Gamma_{T,L}^+
=
\int_0^1
\mathbb{E}[N_{L,x}^+]\,dx \leq
\int_0^1
\min\left\{
T,\frac{K}{2x^2}
\right\}dx
\leq
\sqrt{2KT}.
$$

We now bound $\Gamma_{T,L}^-$. For $x\in[0,1]$, define
\begin{align*}
N_{L,x}^-
:=
\sum_{b\in\mathcal B_\partial}
\sum_{t\in\mathcal L_b}
\sum_{(i,j)\in\mathcal P}
&\mathbf 1\{a_{s_b-1}^c=j\}
\mathbf 1\{a_t^h=i\}
\mathbf 1\left\{
\mu_j-\widehat\mu_j(t-1)\geq x
\right\}.
\end{align*}

Fix an arm $j$. 
Within a fixed contributing block $\mathcal L_b$, arm $j$ need not be
selected, so the pre-round count $n_j(t-1)$ may remain constant across
several rounds $t \in \mathcal L_b$. Since $|\mathcal L_b|\leq 2$ via \Cref{lem:low_trust_block_length}, however, any fixed
sample-size index $s=n_j(t-1)$ can occur at most twice
within that block. Now consider two contributing blocks $\mathcal L_b$ and
$\mathcal L_{b'}$ with $b<b'$. Since the predecessor round
$s_{b'}-1$ occurs after every round in $\mathcal L_b$ and is such that
arm $j$ is chosen, we have
$$
n_j(s_{b'}-1)>n_j(t-1)
\qquad
\text{for every }t\in\mathcal L_b.
$$
Thus, the sample-size indices attained in distinct contributing blocks
are disjoint. Consequently, every pair $(j,s)$ can be counted at most
twice, and hence, pathwise,
$$N_{L,x}^-
\leq
2\sum_{j=1}^K
\sum_{s=1}^T
\mathbf 1\{
\mu_j-\widehat\mu_{j,s}\geq x
\}.
$$
where we also see that $
N_{L,x}^-\leq T.
$
Taking expectations and applying the lower-tail version of Hoeffding's
inequality,
\begin{align*}
\mathbb{E}[N_{L,x}^-]
&\leq
\min\left\{
T,\;
 2K
\sum_{s=1}^{\infty}e^{-2sx^2}
\right\}\leq
\min\left\{
T,\;
\frac{ K}{x^2}
\right\}.
\end{align*}
Again, applying the same tools for $T^+_T$ and $T^-_T$ from \Cref{lem:high_gap_free_disagreement_sqrt}:
$$
\Gamma_{T,L}^-
=
\int_0^1
\mathbb{E}[N_{L,x}^-]\,dx.
$$
We then see, as $K, T >0$:
$$
\Gamma_{T,L}^-
\leq
\int_0^1
\min\left\{
T,\frac{ K}{x^2}
\right\}dx
\leq
2\sqrt{KT}.
$$

Combining the two bounds,
\begin{align*}
\Gamma_T^L
&\leq
\Gamma_{T,L}^+
+
\Gamma_{T,L}^-\leq
\sqrt{2KT}
+
2\sqrt{KT}=
(1+\sqrt 2)\sqrt{2KT} \leq 3 \sqrt{2KT}
.
\end{align*}
\end{proof}
\section{Trust-Aware Recommender-Policy Dependent Results}
\label{app:trust_aware_recommender_specific}
Per \Cref{thm:general_regret}, it suffices to bound the term $A_T$ accordingly for each recommender policy. We hence state the necessary bounds on the following term:
\begin{align*}
    A_T &:=\mathbb{E}[\sum_{i=2}^K\Delta_i \sum_{t=1}^T \mathbf 1(a_t^c=i,\ a_t^a=i,\ \tau_t>\tau_{\min})]= \sum_{i=2}^K\Delta_i \mathbb{E}[P_i(T)]\\
    &\text{where } P_i(T) :=\sum_{t=1}^T \mathbf 1(a_t^c=i,\ a_t^a=i,\ \tau_t>\tau_{\min})
\end{align*}
and their proofs below: deriving final regret bounds are hence achieved by substituting in these upper bounds for $A_T$ into the upper bound expression from \Cref{thm:general_regret}. In the later proofs, we also refer to the ``recommended'' arm, $a_t^r$ interchangeably as $a_t^a$, as $a_t^r=a_t^a$ for $\tau_t > \tau_{\min}$ in \Cref{alg:trust_aware_general}. Also refer to \Cref{lem:modified_hfding} for the definitions of $\widehat{\mu}_{i,s}$. 
\subsection{Trust-Aware UCB}
\subsubsection{Proof of \Cref{thm:ucb_trust_aware}}
\begin{proof}
    Assume the settings of \Cref{thm:general_regret}. We then have that:
    $$
    \mathbb{E}[R(T)]
    \leq
    K+C_\tau+\alpha_\tau A_T+\beta_\tau G_T,
    $$
    Applying the bound on $A_T$ from \Cref{lem:ucb_trust_aware}, we then get the final result.
\end{proof}
\begin{lemma}{UCB($\delta$) Trust-Aware Regret:}\\
\label{lem:ucb_trust_aware}
    Suppose we follow \Cref{alg:trust_aware_general} with the UCB($\delta$) recommender policy with $\delta=T^{-2}$ \cite{lattimore2020bandit}, and $\tau_1>0$, $\eta \in (0, \frac{1}{4}]$ and $\tau_{\min} \in [2\eta, 1-2\eta]$ for a finite horizon $T$ on a $K$-armed bandit problem with Bernoulli rewards. Then:
    \[A_T \leq 3\sum_{i=2}^K\Delta_i + \sum_{i=2}^K \frac{16 \ln (T)}{\Delta_i}\]
\end{lemma}
\begin{remark}
    Fixing $\delta=T^{-2}$ matches that of the original assumptions of \cite{lattimore2020bandit}. Furthermore, the proof then follows from that of Theorem 7.1 of \cite{lattimore2020bandit} with modifications: most notably, we redefine the ``good event'' from the original proof. The full proof, adapted to the Trust-Aware Protocol (i.e. \Cref{alg:trust_aware_general}), is provided here.
\end{remark}
\begin{proof}
For $T=1$, we have
$$A_1\leq 3\sum_{i=2}^K\Delta_i,$$
so the result follows immediately, since $\ln(1)=0$. Hence, suppose throughout the remainder of the proof that $T\geq2$. Then $\delta=T^{-2}\in(0,1)$. Fix a suboptimal arm $i\in\{2,\ldots,K\}$ and let $u_i\in\mathbb N$
be chosen later. Define the modified good event
\begin{align*}
G_i(T)
:={}&
\left\{
\mu_1<
\min_{t\in[T]}UCB_1(t-1,\delta)
\right\}\cap
\left\{
\widehat\mu_{i,s}
+
\sqrt{\frac{2\ln(1/\delta)}{s}}
<
\mu_1
\quad
\text{for every }s\in\{u_i,\ldots,T\}
\right\}.
\end{align*}
The second condition is required uniformly over all sample sizes
$s\geq u_i$, since the number of actual pulls of arm $i$ may exceed the
number of rounds counted by $P_i(T)$.

We decompose
$$
\mathbb E[P_i(T)]
=
\mathbb E\left[
\mathbf 1\{G_i(T)\}P_i(T)
\right]
+
\mathbb E\left[
\mathbf 1\{G_i(T)^c\}P_i(T)
\right].
$$

We first show that
$$
P_i(T)\leq u_i
\qquad
\text{on }G_i(T).
$$

Assume for contradiction that $P_i(T)>u_i$ on $G_i(T)$, and let $t$
be the $(u_i+1)$st round contributing to $P_i(T)$. Then
$$
P_i(t-1)=u_i,
$$
and, because round $t$ contributes to $P_i(T)$, the recommender selects
arm $i$. Thus,
$$
a_t^a=i
\in
\arg\max_{k\in[K]}UCB_k(t-1,\delta).
$$
Moreover, every round counted by $P_i(t-1)$ also is such that arm $i$ is chosen, so
$$
n_i(t-1)\geq P_i(t-1)=u_i.
$$
Since $t\leq T$ and every arm is initialized once, we also have
$n_i(t-1)\in [u_i, \ldots T]$. Therefore, the second condition in $G_i(T)$ applies
with $s=n_i(t-1)$, giving
\begin{align*}
UCB_i(t-1,\delta)
=
\widehat\mu_i(t-1)
+
\sqrt{
\frac{2\ln(1/\delta)}{n_i(t-1)}
}=
\widehat\mu_{i,n_i(t-1)}
+
\sqrt{
\frac{2\ln(1/\delta)}{n_i(t-1)}
}<
\mu_1.
\end{align*}
At the same time, the first condition in $G_i(T)$ gives
$$
\mu_1<UCB_1(t-1,\delta).
$$
Consequently,
$$
UCB_i(t-1,\delta)
<
UCB_1(t-1,\delta),
$$
contradicting the fact that the UCB recommender selects arm $i$ at
round $t$. Hence,
$$
P_i(T)\leq u_i
\qquad
\text{on }G_i(T),
$$
and therefore
$$
\mathbb E\left[
\mathbf 1\{G_i(T)\}P_i(T)
\right]
\leq u_i.
$$

    Additionally, as $P_i(T) \leq T$, then:
    \[\mathbb{E}[P_i(T)] \leq u_i+ \mathbb{P}(G_i(T)^c)T\]
    Now upper bound $ \mathbb{P}(G_i(T)^c)$. By definition:
    \begin{align}
        G_i(T)^c &= \{\mu_1 \geq \min_{t \in [T]} UCB_1(t-1, \delta)\} \cup \{\exists s\in [u_i,\ldots,T]. \widehat{\mu}_{i,s}
    +
    \sqrt{\frac{2\ln(1/\delta)}{s}}
    \geq
    \mu_1\}
    \label{bad_event}
    \end{align}
    Consider first:
    $ \mathbb{P}(\mu_1 \geq \min_{t \in [T]} UCB_1(t-1, \delta))$. From the definition of $UCB_1(t-1, \delta)$:
    \begin{align*}
        \{\mu_1 \geq \min_{t \in [T]} UCB_1(t-1, \delta)\} &\subseteq \{\mu_1 \geq \min_{s \in [T]} \hat{\mu}_{1,s}+\sqrt{\frac{2\ln(1/\delta)}{s}}\} = \cup_{s \in [T]}\{ \mu_1 \geq \hat{\mu}_{1,s}+\sqrt{\frac{2\ln(1/\delta)}{s}} \}
    \end{align*}
    Hence, for $\delta \in (0, 1)$:
    \begin{align}
         \mathbb{P}(\mu_1 \geq \min_{t \in [T]} UCB_1(t-1, \delta)) 
        &\leq  \mathbb{P}(\cup_{s \in [T]}\{\mu_1 \geq\hat{\mu}_{1,s}+\sqrt{\frac{2\ln(1/\delta)}{s}} \})\leq \sum_{s=1}^T  \mathbb{P}(\mu_1 \geq\hat{\mu}_{1,s}+\sqrt{\frac{2\ln(1/\delta)}{s}})\leq T\delta
        \label{first_bad_term}
    \end{align}
    The second inequality follows from a union bound, and the third from a concentration bound as stated per Corollary 5.5 of \cite{lattimore2020bandit}. Now we bound the second event in \Cref{bad_event}. 

    Assume that $u_i$ is chosen large enough for some $c \in (0,1)$ to be specified later in the proof where:
    \begin{align}
        \Delta_i - \sqrt{\frac{2\ln(1/\delta)}{u_i}}\geq c\Delta_i
        \label{u_condition}
    \end{align}
    Since $\mu_1 = \mu_i + \Delta_i$, and with Corollary 5.5 of \cite{lattimore2020bandit}, then, for terms $s \in [u_i, \ldots T]$:
    \begin{align}
    \mathbb{P}( \widehat{\mu}_{i,s} +
    \sqrt{\frac{2\ln(1/\delta)}{s}} \geq \mu_1) 
    = \mathbb{P}(\widehat{\mu}_{i,s} -\mu_i \geq \Delta_i -  \sqrt{\frac{2\ln(1/\delta)}{s}})
     \leq  \mathbb{P}(\widehat{\mu}_{i,s} -\mu_i \geq c\Delta_i)
     \leq  \exp(-\frac{u_ic^2\Delta_i^2}{2})
    \label{second_bad_term}
    \end{align}
    Hence, combining \Cref{first_bad_term} and \Cref{second_bad_term} per the definition of $G_i(T)^c$, then, as $| [ u_i, \ldots T ] | \leq \max\{0, (T-u_i+1)\} \leq T$, we have:
    \[ \mathbb{P}(G_i(T)^c) \leq T\delta+ T\cdot \exp(-\frac{u_ic^2\Delta_i^2}{2})\]
    Now, we choose $c=0.5$ and $u_i$ to the minimum quantity for which \Cref{u_condition} holds, i.e.:
    \[u_i = \lceil \frac{2\ln (1/\delta)}{(1-c)^2\Delta_i^2}\rceil = \lceil \frac{16 \ln T}{\Delta_i^2}\rceil \]
    If $u_i>T$, then
    $$
    \mathbb E[P_i(T)]
    \leq T
    <u_i
    \leq
    \frac{16\ln T}{\Delta_i^2}+1,
    $$
    so the desired bound follows. Hence, for the remainder of the proof,
    suppose that $u_i\leq T$. Hence, substituting in $\delta = 1/T^2$ and the above expression for $u_i$, and $c=0.5$, then:
    \begin{align*}
         \mathbb{P}(G_i(T)^c) &\leq \frac{1}{T} + T \exp(-\frac{u_ic^2\Delta_i^2}{2})\leq \frac{1}{T} + (T^{1-2c^2/(1-c)^2})\leq \frac{1}{T}+\frac{1}{T} \leq \frac{2}{T}
    \end{align*}
    And:
    \begin{align*}
        \mathbb{E}[P_i(T)] \leq u_i+ \mathbb{P}(G_i(T)^c)T\leq \frac{16\ln (T)}{\Delta_i^2}+3
    \end{align*}
    Substituting in our above expression for $\mathbb{E}[P_i(T)]$, then:
     \begin{align*}
        A_T = \sum_{i=2}^K\Delta_i \mathbb{E}[P_i(T)]\leq \sum_{i=2}^K \frac{16\ln (T)}{\Delta_i}+3\sum_{i=2}^K \Delta_i
    \end{align*}
\end{proof}
\subsection{Trust-Aware MOSS}

\subsubsection{Proof of \Cref{thm:moss_trust_aware}}
\begin{proof}
Recall from \Cref{lem:moss_trustaware} that
$$
A_T
\leq
39\sqrt{KT}
+
\sum_{i=2}^K\Delta_i \leq 39\sqrt{KT}+K$$
where the second inequality follows from the fact that rewards are Bernoulli, and hence $\Delta_i \leq 1, \forall i \in [K]$. Assuming the settings of \Cref{thm:general_regret}, we hence first get, by applying the bound on $A_T$ from \Cref{lem:moss_trustaware}, that:
\[\mathbb{E}[R_{MOSS}(T)] \leq K + C_\tau+\alpha_\tau (39\sqrt{KT}
+
\sum_{i=2}^K\Delta_i)+\beta_\tau G_T\]
Now, suppose that $T \geq K$, then $A_T \leq 40\sqrt{KT}$.
Furthermore, then $G_T \leq \sqrt{2KT}$, and:
\begin{align*}
    \mathbb{E}[R_{MOSS}(T)] \ &\leq K + C_\tau+\alpha_\tau (39\sqrt{KT}
+
\sum_{i=2}^K\Delta_i)+\beta_\tau G_T\\
&\leq C_\tau+ K +\alpha_\tau(40\sqrt{KT})+\beta_\tau G_T \\
&\leq  C_\tau+(1+40\alpha_\tau+2\beta_\tau)\sqrt{KT} \\
&=C_\tau+(87+\frac{42}{\tau_{min}})\sqrt{KT}
\end{align*}
\end{proof}

\begin{lemma}{MOSS Trust-Aware Regret:}\\
\label{lem:moss_trustaware}
    Suppose we follow \Cref{alg:trust_aware_general} with the MOSS recommender policy, and $\tau_1>0$, $\eta \in (0, \frac{1}{4}]$, and $\tau_{\min} \in [2\eta, 1-2\eta]$, for a finite horizon $T$ on a $K$-armed bandit problem with Bernoulli rewards. Then:
    \[A_T \leq 39\sqrt{KT} + \sum_{i=1}^K \Delta_i\]
\end{lemma}
\begin{remark}
    The proof follows the structure of the proof of Theorem 9.1 in
    \cite{lattimore2020bandit}. The optimal-arm peeling argument and
    the concentration bound for each pull-indexed reward sequence remain
    unchanged because rewards observed on successive actual pulls of an
    arm are i.i.d. The main modification is that $P_i(T)$ counts only
    high-trust rounds on which arm $i$ is both selected by the base
    policy and chosen. We thus map these rounds to the
    distinct pull counts appearing in $\kappa_i$.
\end{remark}
\begin{proof}
    Define:
    \begin{align*}
        \Delta := (\mu_1-\min_{s\leq T} \big(\hat{\mu}_{1,s}+\sqrt{\frac{4}{s}\ln^+(\frac{T}{Ks})}\big))^+
    \end{align*}
    We first follow the exact split of $\Delta_i$'s for $i \in [K]$ as the proof of Theorem 9.1 from \cite{lattimore2020bandit}.
    \begin{align*}
        A_T &= \sum_{i=2}^K\Delta_i \mathbb{E}[P_i(T)]\leq \mathbb{E}[2T\Delta + \sum_{i:\Delta_i>2\Delta}\Delta_iP_i(T)]\leq \mathbb{E}[2T\Delta + 8\sqrt{KT}+\sum_{i:\Delta_i>\max \{2\Delta, 8\sqrt{K/T}\}}\Delta_i P_i(T)]
    \end{align*}
    First:
    \[\mathbb{E}[2T\Delta] \leq 2T\mathbb{E}[\Delta] \leq 2T \int_{0}^\infty  \mathbb{P}(\Delta \geq x)dx \leq 16\sqrt{KT}\]
    This bound follows exactly from the proof of Theorem 9.1 of \cite{lattimore2020bandit}, using the tail-integral formula for expectation together with Lemma 9.3 of \cite{lattimore2020bandit} on the term $ \mathbb{P}(\Delta \geq x)$. Indeed, Lemma 9.3 is stated for an i.i.d. reward sequence of the optimal arm and doesn't depend on $t\in[T]$ at which $i$ is selected: this assumption is preserved per the definition of $\Delta$. For a suboptimal arm, now define:
    \[\kappa_i := \sum_{s=1}^T \mathbf{1}\{\hat{\mu}_{i,s} + \sqrt{\frac{4}{s}\ln^+(\frac{T}{Ks})} \geq \mu_i + \frac{\Delta_i}{2}\}\]

    The reason for choosing $\kappa_i$ is that for arms $i$ with $\Delta_i > 2\Delta$, it holds that the MOSS index of the optimal arm ($i=1$) is always larger than $\mu_i + \frac{\Delta_i}{2}$.
    
    Recall that, for MOSS, we define the selection index as:
    \[
    I_i(t)
    :=
    \widehat\mu_i(t-1)
    +
    \sqrt{
    \frac{4}{n_i(t-1)}
    \ln^+\left(
    \frac{T}{Kn_i(t-1)}
    \right)
    }.
    \]

    Then by the definition of $\Delta$:
    \[I_1(t) \geq \mu_1-\Delta > \mu_1 -\frac{\Delta_i}{2} = \mu_i + \frac{\Delta_i}{2}\]

    Now consider some $t$ counted by $P_i(T)$, i.e. s.t.:
    $$a_t^a =i, \quad a_t^c=i, \quad \tau_t > \tau_{\min}$$
    Hence, as $a_t^a =i$, notice then:
    \[\hat{\mu}_i(t-1)+\sqrt{\frac{4}{n_i(t-1)}\ln^+(\frac{T}{Kn_i(t-1)})} \geq I_1(t) > \mu_i+\frac{\Delta_i}{2}\]
    Hence the sample-size index $s=n_i(t-1)$ contributes to $\kappa_i$ for $n_i(t-1)\in [1, \ldots T]$. Moreover, every round counted by $P_i(T)$ chooses arm $i$, from which we claim that $P_i(T) \leq \kappa_i$. The logic for this claim is as follows:
    \begin{enumerate}
        \item First, for all rounds $t$ counted by $P_i(T)$, arm $i$ is \textit{recommended} and \textit{chosen}.
        \item Since $i$ is \textit{chosen}, the corresponding pre-round counts, $n_i(t-1)$ are distinct and \textit{increasing} in contributing to the sample size term $s=n_i(t-1)$, where $n_i(t-1) \in [1, \ldots T]$.
        \item Furthermore, since $i$ is \textit{recommended}, the rounds satisfy the event defining $\kappa_i$ on the $\Delta_i$ where $\Delta_i > 2\Delta$.
    \end{enumerate}
    Hence, along the chronologically ordered rounds counted by $P_i(T)$, the values of
    $n_i(t-1)$ are unique and strictly increasing. Unlike in the original MOSS proof, these
    sample-size indices need not be consecutive, because arm $i$ may also be
    chosen at rounds not counted by $P_i(T)$. Thus, the observed sequence
    may have the form $1, 2, 5, 8$ as opposed to $1, 2, 3, 4$. Nevertheless, strict increase is sufficient: each round counted by
    $P_i(T)$ is mapped to a distinct sample-size index $s\leq T$ counted by
    $\kappa_i$, for which $\kappa_i \leq T$.
    Consequently, we have that when $\Delta_i > 2\Delta$, then $P_i(T) \leq \kappa_i$ (note that in the original proof of Theorem 9.1 of \cite{lattimore2020bandit},
    $\kappa_i$ upper-bounds the total pull count of arm $i$). We now bound $\Delta_i\mathbb{E}[\kappa_i]$ directly from the techniques of \cite{lattimore2020bandit}. First notice that:
    \[\kappa_i := \sum_{s=1}^T \mathbf{1}\{\hat{\mu}_{i,s}-\mu_i+ \sqrt{\frac{4}{s}\ln^+(\frac{T}{Ks})} \geq \frac{\Delta_i}{2}\}\]
    and that for all $s \geq \frac{1}{\Delta_i^2}$, then:
    \[\frac{T}{Ks} \leq \frac{T\Delta_i^2}{K} \implies \ln^+(\frac{T}{Ks}) \leq \ln^+(\frac{T\Delta_i^2}{K})\]
    where the implication follows from the monotonicity of $\ln^+$. Therefore, while also accounting for the terms $s \in [1, \ldots T]$ where $s <  \frac{1}{\Delta_i^2}$,:
    \[\kappa_i \leq \frac{1}{\Delta_i^2} + \sum_{s=1}^T \mathbf{1}(\hat{\mu}_{i,s}-\mu_i+ \sqrt{\frac{4}{s}\ln^+(\frac{T\Delta_i^2}{K})} \geq \frac{\Delta_i}{2})\]
     Provided that $\Delta_i \geq 8\sqrt{K/T}$, we then apply Lemma 8.2 of \cite{lattimore2020bandit} for sub-gaussian R.V.s and with $\varepsilon=\frac{\Delta_i}{2}$ and $a=2\ln^+(\frac{T\Delta_i^2}{K})$ then:
    \begin{align*}
    \mathbb{E}[\kappa_i]  \leq \frac{1}{\Delta_i^2}+1+\frac{8}{\Delta_i^2}\big(2\ln^+ (\frac{T\Delta_i^2}{K})+\sqrt{2\pi\ln^+(\frac{T\Delta_i^2}{K}})+1\big)
    \end{align*}
    Hence:
    \begin{align*}
        \Delta_i \mathbb{E}[\kappa_i] &\leq \frac{1}{\Delta_i}+\Delta_i+\frac{8}{\Delta_i}\big(2\ln^+ (\frac{T\Delta_i^2}{K})+\sqrt{2\pi\ln^+(\frac{T\Delta_i^2}{K}})+1\big)
    \end{align*}
    Again, from the fact that we are considering $i$ where $\Delta_i \geq 8\sqrt{K/T}$, and the monotonicity of $x \mapsto x^{-1-p}\ln^+(ax^2)$ for $p \in [0,1]$, $a >0$, and $x \geq \frac{e}{\sqrt{a}}$, we then simplify the preceding expression to obtain the upper bound of $\Delta_i \mathbb{E}[\kappa_i]$ as:
    \begin{align*}
        &\frac{1}{8}\sqrt{\frac{T}{K}} + \Delta_i + \sqrt{\frac{T}{K}}(4\ln 8 + 2\sqrt{\pi \ln8}+1)\leq \Delta_i + 15\sqrt{\frac{T}{K}}
    \end{align*}
    The final line follows from the fact that:
    \[\frac{1}{8}+4\ln 8 + 2\sqrt{\pi \ln8}+1 \leq 15\]
    Then as $P_i(T) \leq \kappa_i$:
    \begin{align*}
        \mathbb{E}[\sum_{i:\Delta_i>\max \{2\Delta, 8\sqrt{K/T}\}}\Delta_i P_i(T)] &\leq \mathbb{E}[\sum_{i:\Delta_i> 8\sqrt{K/T}}\Delta_i \kappa_i]\\
        &\leq \sum_{i:\Delta_i> 8\sqrt{K/T}} (\Delta_i + 15\sqrt{\frac{T}{K}})\\
        &\leq 15 \sqrt{KT} + \sum_{i=2}^K \Delta_i
    \end{align*}
    Combining all bounds together, we finally obtain $A_T \leq 39\sqrt{KT} + \sum_{i=2}^K \Delta_i$.
\end{proof}

\subsection{Trust-Aware Thompson Sampling}
\label{appendix:ts_trust_aware}

\subsubsection{Proof of \Cref{thm:ts_trust_aware}}
\begin{proof}
    Given \Cref{lem:modified-ts}, we have that, for all $\varepsilon' \in (0, 3)$:
    \[A_T \leq \sum_{i=2}^K \big(O(\frac{\Delta_i}{\tau_{\min}})+(1+\varepsilon')\frac{\ln T}{d(\mu_i, \mu_1)}\Delta_i \big) + O_{\mu, K, \tau_{min}, \varepsilon'}(1) \]
    Applying the above bound to the $A_T$ term in \Cref{thm:general_regret}, we first establish the upper bound on $\mathbb{E}[R_{TS}(T)]$ per the theorem statement. Taking the upper regret bound on $\mathbb{E}[R_{TS}(T)]$ and then dividing by $\ln T$, we then see that, for every fixed $\varepsilon'\in(0,3)$,
    \begin{align*}
    \limsup_{T\to\infty}
    \frac{\mathbb{E}[R_{\mathrm{TS}}(T)]}{\ln T}
    &\leq
    \left(2+\frac{1}{\tau_{\min}}\right)
    (1+\varepsilon')
    \sum_{i=2}^K
    \frac{\Delta_i}{d(\mu_i,\mu_1)}.
    \end{align*}
    Since this inequality holds for every $\varepsilon'\in(0,3)$, we further take $\varepsilon' \downarrow0$ to obtain:
    \begin{align*}
    \limsup_{T\to\infty}
    \frac{\mathbb{E}[R_{\mathrm{TS}}(T)]}{\ln T}
    &\leq
    \inf_{\varepsilon'\in(0,3)}
    \left\{
    \left(2+\frac{1}{\tau_{\min}}\right)
    (1+\varepsilon')
    \sum_{i=2}^K
    \frac{\Delta_i}{d(\mu_i,\mu_1)}
    \right\}=
    \left(2+\frac{1}{\tau_{\min}}\right)
    \sum_{i=2}^K
    \frac{\Delta_i}{d(\mu_i,\mu_1)}.
    \end{align*}
\end{proof}
\begin{lemma}{Modified T.S. Bound.}
        \label{lem:modified-ts}
         Suppose we follow \Cref{alg:trust_aware_general} with the Thompson Sampling recommender policy, and $\tau_1>0$, $\eta \in (0, \frac{1}{4}]$, $\tau_{\min} \in [2\eta, 1-2\eta]$ for a finite horizon $T$ on a $K$-armed bandit problem with Bernoulli rewards where $\mu_1<1$. Then, for every fixed $\varepsilon' \in (0, 3)$, we have:
            \begin{align*}
                A_T \leq \sum_{i=2}^K \big(O(\frac{\Delta_i}{\tau_{\min}})+(1+\varepsilon')\frac{\ln T}{d(\mu_i, \mu_1)}\Delta_i \big) + O_{\mu, K, \tau_{min}, \varepsilon'}(1) 
            \end{align*}
            The constants hidden in the big-$O$ notation may depend on the instance parameters $(\mu_i,\Delta_i)_{i\in[K]}$, but not on $T$.
    \end{lemma}

    \paragraph{Proof Outline.}{The proof follows the argument of \cite{agrawal2017near}, with one critical modification. To extend Lemma 2.8 of \cite{agrawal2017near} to the trust-aware setting, as stated in \Cref{lem:modified-ts-lemma-2a}, we must account for the distinction between the recommended and chosen arms. In the standard bandit setting, whenever the algorithm selects arm $i$, that arm is chosen with probability one. In our setting, however, $a_t^a=i$ does not necessarily imply $a_t^c=i$, because the human may reject the recommendation. On high-trust rounds, for which we consider a history $\mathcal{H}_{t-1}$ where $\tau_t > \tau_{\min}$, we instead use the lower bound:
    \[\mathbb{P}\bigl(
    a_t^c=i
    \mid
    a_t^a=i,\mathcal{H}_{t-1}, \tau_t > \tau_{\min}
    \bigr)
    \geq\tau_{\min}, \forall i \in [K]\]
    This introduces the additional factor $1/\tau_{\min}$ in the corresponding probability-ratio argument. Apart from this modification, the standard concentration and posterior-sampling arguments used to control the Thompson samples $\theta_i(t)$ carry over unchanged.}

    We first introduce some new notation from \cite{agrawal2017near} that will be used in  the proof of \Cref{lem:modified-ts} . 
    \begin{definition}[Alternate Mean:]
        Let:
        \[\tilde\mu_i(t) := \frac{r_{i, 0}+\sum_{s=1}^{t-1} \mathbf{1}(a_s^c=i)r_s}{n_i(t-1)+1}\]
        Note that $\tilde\mu_i(t)$ is similar to our defined $\hat\mu_i(t-1)$, but ``smoothed'' in the denominator by an extra $+1$ term.
    \end{definition}

    \begin{definition}[Quantities ($x_i, y_i$)]
        For each arm $i \in [K]$ for $i\neq 1$, we choose constants $x_i, y_i$ such that:
        \[\mu_i < x_i < y_i < \mu_1\]
    \end{definition}
    
    \begin{definition}{KL Divergence of Bernoulli Distributions}
        For two Bernoulli distributions $\text{Ber}(a)$ and $\text{Ber}(b)$, The KL Divergence between two Bernoulli distributions $\text{Ber}(a)$ and $\text{Ber}(b)$ is:
        \[d(a, b) = a\ln \frac ab+(1-a)\ln \frac{1-a}{1-b}\]
    \end{definition}

    \begin{definition}[Events ($E_i^\mu(t)$ and $E_i^\theta(t)$)]
        Define:
        \[E_i^\mu(t):=\{\tilde\mu_i(t) \leq x_i\}, E_i^\theta(t) = \{\theta_i(t) \leq y_i\}\]
    \end{definition}
    \begin{proof}
        
      Per the definition of $\mathbb{E}[P_i(T)]$, we have:
        \begin{align*}
            &\mathbb{E}[P_i(T)]=\sum_{t=1}^T \mathbb{P}(a_t^c=i, a_t^a=i, \tau_t>\tau_{\min})\\
            &=\sum_{t=1}^T \mathbb{P}(a_t^c=i, a_t^a=i, \tau_t>\tau_{\min},  E_i^\mu(t), E_i^\theta(t))\\
            &+\sum_{t=1}^T \mathbb{P}(a_t^c=i, a_t^a=i, \tau_t>\tau_{\min}, E_i^\mu(t), \overline{E_i^\theta(t)})\\
            &+\sum_{t=1}^T \mathbb{P}(a_t^c=i, a_t^a=i, \tau_t>\tau_{\min},\overline{E_i^\mu(t)})
        \end{align*}
    We bound each of the three terms in the above decomposition as follows:
     \begin{align*}
    &\sum_{t=1}^T 
    \mathbb{P}\big(a_t^c=i,a_t^a=i,\tau_t>\tau_{\min},E_i^\mu(t),E_i^\theta(t)
    \big)
    \le
    \frac{1}{\tau_{\min}}\big(\frac{24}{\Delta_i'^2}
    +
    \mathcal{O}\left(
    \frac{1}{\Delta_i'^2}
    +
    \frac{1}{\Delta_i'^2D_i}
    +
    \frac{1}{\Delta_i'^4}
    \right)\big) \quad &\text{from \Cref{lem:modified-ts-lemma-1}}\\
    &\sum_{t=1}^T  \mathbb{P}(a_t^c=i, a_t^a=i, \tau_t>\tau_{\min}, E_i^\mu(t), \overline{E_i^\theta(t)})  \leq L_i(T) +1 \quad &\text{from \Cref{lem:modified-ts-lemma-2}}\\
    &\sum_{t=1}^T  \mathbb{P}(a_t^c=i, a_t^a=i, \tau_t>\tau_{\min}, \overline{E_i^\mu(t)}) \leq \frac{1}{d(x_i, \mu_i)}+1 \quad &\text{from \Cref{lem:modified-ts-lemma-3}}
    \end{align*} 
    where $L_i(T) := \frac{\ln(T)}{d(x_i, y_i)}$, $\Delta_i':=\mu_1-y_i$, and $D_i = y_i \ln \frac{y_i}{\mu_1}+(1-y_i)\ln\frac{1-y_i}{1-\mu_1}$.
    We now specify our choices for the constants $x_i, y_i$ with respect to the instance-dependent parameters to simplify the above upper bounds. Namely, for some $\varepsilon\in (0, 1)$, let us set $x_i, y_i$ such that, as $\mu_1<1$ \footnote{Notice when $\mu_1=1$, then $d(\mu_i, \mu_1)=\infty$. However, as by construction, $x_i<y_i<1$, then $d(x_i, y_i) <\infty$ while $d(\mu_i, \mu_1)=\infty$. Hence $x_i, y_i$ are only defined in our proof when our assumption that $\mu_1<1$ holds.}, then:
    \[d(x_i, \mu_1)=\frac{d(\mu_i, \mu_1)}{1+\varepsilon} \quad \text{and} \quad d(x_i, y_i)=\frac{d(x_i, \mu_1)}{(1+\varepsilon)}=\frac{d(\mu_i, \mu_1)}{(1+\varepsilon)^2}\]
    From which through some algebraic manipulations, one can see that, when $\mu_i>0$, then:
    \[L_i(T) = (1+\varepsilon)^2\frac{\ln T}{d(\mu_i, \mu_1)}, \quad \text{and} \quad \frac{1}{d(x_i, \mu_i)} \leq \frac{1}{2(x_i-\mu_i)^2} \leq O(\frac{1}{\varepsilon^2})\]
    Otherwise, if $\mu_i=0$, then $\frac{1}{d(x_i, \mu_i)} =0$. Furthermore, for fixed $\varepsilon \in (0, 1)$, and a fixed bandit instance, notice that $x_i$ and $y_i$ are independent of $T$. Then, we have that the $\Delta_i'$ and $D_i$ term from \Cref{lem:modified-ts-lemma-1} are constants independent of $T$ as well. The same holds for the upper bound term from \Cref{lem:modified-ts-lemma-3}.
    Putting together the upper bounds of the three terms in the summation for $\mathbb{E}[P_i(T)]$ and bounding $T$-independent terms via big-Oh notation, we have:
    \begin{align*}
        \mathbb{E}[P_i(T)] &\leq L_i(T) + O_{\mu, \tau_{min}, \varepsilon}(1)
    \end{align*}
    Multiplying the above term by $\Delta_i$ and summing over $i \in [K]$ where $\Delta_i >0$, we have:
    \begin{align*}
        A_T &\leq \sum_{i=2}^K \big(O(\frac{\Delta_i}{\tau_{\min}})+(1+\varepsilon)^2\frac{\ln T}{d(\mu_i, \mu_1)}\Delta_i \big) + O_{\mu,K, \tau_{min}, \varepsilon}(1)\\
        &\leq \sum_{i=2}^K \big(O(\frac{\Delta_i}{\tau_{\min}})+(1+\varepsilon')\frac{\ln T}{d(\mu_i, \mu_1)}\Delta_i \big)+ O_{\mu,K, \tau_{min}, \varepsilon'}(1) \quad \text{for $\varepsilon'=3\varepsilon$}
    \end{align*}
    \end{proof}
    
    We first state and prove two lemmas (\Cref{lem:modified-ts-lemma-2a} and \Cref{lem:modified-ts-lemma-2b}) that will then help prove \Cref{lem:modified-ts-lemma-1}.
    \begin{lemma}
\label{lem:modified-ts-lemma-2a}
Fix $i\neq 1$ and define
$
p_{i,t}
:=
\mathbb{P}\bigl(\theta_1(t)>y_i\mid \mathcal{H}_{t-1}\bigr).
$ Then, for every $t\in[T]$:
\begin{align*}
&P\bigl(
a_t^c=a_t^a=i,\,
\tau_t>\tau_{\min},\,
E_i^\mu(t),\,
E_i^\theta(t)
\mid \mathcal{H}_{t-1}
\bigr)
\leq
\frac{1-p_{i,t}}
{\tau_{\min}p_{i,t}}
P\big(
a_t^c=a_t^a=1,\,
\tau_t>\tau_{\min},\,
E_i^\mu(t),\,
E_i^\theta(t)
\mid \mathcal{H}_{t-1}
\big)
\end{align*}
\end{lemma}

\begin{proof}
Let
$
G_t
:=
\{\tau_t>\tau_{\min}\}\cap E_i^\mu(t).
$ First note that  $\tilde\mu_i(t)$ is $\mathcal{H}_{t-1}$, measurable, as it accounts for the empirical mean of $\hat\mu_i(t-1)$ but smoothed by an extra +1 term in the denominator. Also note that $\tau_t$ is determined by $\mathcal{H}_{t-1}$, as once have fixed a $\tau_1$, the deterministic trust update function allows us to recover the final trust from the sequence of chosen, recommended, and preferred arms along with the observe rewards. For this reason, the event $G_t$ is also $\mathcal{H}_{t-1}$-measurable.

If $G_t$ does not occur for a fixed $\mathcal{H}_{t-1}$, then both sides of the claimed inequality in the lemma statement are zero. For the remainder of the proof, it therefore suffices to consider a fixed history $\mathcal{H}_{t-1}$ for
which $G_t$ occurs.

Also let:
$$
Q_t
:=
\{\theta_j(t)\leq y_i
\text{ for every }j\neq 1\}.
$$
Recall first that the values $\theta_j(t)$, $j\in[K]$, are conditionally
independent given $\mathcal H_{t-1}$. In particular, $\theta_1(t)$ is conditionally independent of $E_i^\theta(t)$ and $Q_t$ given $\mathcal{H}_{t-1}$.

First, suppose that $a_t^a=i$ and $E_i^\theta(t)$ occurs. Since Thompson
sampling selects an arm with the largest posterior sample:
$$
\theta_j(t)\leq\theta_i(t)\leq y_i
\qquad
\text{for every }j\in[K].
$$
Thus,
$$
\{a_t^a=i\}\cap E_i^\theta(t)
\subseteq
\{\theta_1(t)\leq y_i\}\cap Q_t.
$$
Consequently,
\begin{align*}
\mathbb{P}\bigl(
a_t^c=i,a_t^a=i
\mid \mathcal{H}_{t-1},E_i^\theta(t)
\bigr)&\leq
\mathbb{P}\bigl(
a_t^a=i
\mid \mathcal{H}_{t-1},E_i^\theta(t)
\bigr)\\
&\leq
\mathbb{P}\bigl(
\theta_1(t)\leq y_i,\,
Q_t
\mid \mathcal{H}_{t-1},E_i^\theta(t)
\bigr)\\
&=
\mathbb{P}\bigl(
\theta_1(t)\leq y_i
\mid \mathcal{H}_{t-1}
\bigr)
\mathbb{P}\bigl(
Q_t
\mid \mathcal{H}_{t-1},E_i^\theta(t)
\bigr)\\
&=
(1-p_{i,t})
\mathbb{P}\bigl(
Q_t
\mid \mathcal{H}_{t-1},E_i^\theta(t)
\bigr).
\end{align*}
As:
\begin{align*}
    \mathbb{P}\bigl(
a_t^c=i,a_t^a=i
\mid \mathcal{H}_{t-1},E_i^\theta(t)
\bigr) \geq \mathbb{P}\bigl(
a_t^c=i,a_t^a=i, \tau_t > \tau_{\min}
\mid \mathcal{H}_{t-1},E_i^\theta(t)
\bigr)
\end{align*}
Then we have:
\begin{align*}
    \mathbb{P}\bigl(
a_t^c=i,a_t^a=i, \tau_t > \tau_{\min}
\mid \mathcal{H}_{t-1},E_i^\theta(t)
\bigr) \leq (1-p_{i,t})
\mathbb{P}\bigl(
Q_t
\mid \mathcal{H}_{t-1},E_i^\theta(t)
\bigr)
\end{align*}

We next lower-bound the corresponding probability for the optimal arm.
On the history $\mathcal H_{t-1}$ where $\mathbf{1}(G_t)=1$ under consideration, we have that $\tau_t>\tau_{\min}$. Therefore,
conditional on $a_t^a=1$, the probability that arm $1$ is
chosen satisfies
$$
\mathbb{P}\bigl(
a_t^c=1
\mid
a_t^a=1,\mathcal{H}_{t-1}
\bigr)
\geq\tau_{\min}.
$$
Indeed, if $a_t^h=1$, then recommender and human agree and arm $1$ is
chosen with probability one. If $a_t^h\neq1$, then the human accepts
the recommendation with probability $ \tau_t>\tau_{\min}$. It follows that, on histories where $G_t$ occur, then, as the acceptance probability is independent of the samples $\theta_i(t)$: 
\begin{align*}
&\mathbb{P}\bigl(
a_t^c=1,a_t^a=1
\mid \mathcal{H}_{t-1},E_i^\theta(t)
\bigr)\geq
\tau_{\min}
\mathbb{P}\bigl(
a_t^a=1
\mid \mathcal{H}_{t-1},E_i^\theta(t)
\bigr).
\end{align*}
Moreover, the event
$$
\{\theta_1(t)>y_i\}\cap Q_t
$$
implies that $\theta_1(t)>\theta_j(t)$ for every $j\neq1$, and hence
$a_t^a=1$. Therefore, again noting we are considering a fixed $\mathcal{H}_{t-1}$ for which the event $G_t$ occurs, then:
\begin{align*}
\mathbb{P}\bigl(
a_t^c=1,a_t^a=1
\mid \mathcal{H}_{t-1},E_i^\theta(t)
\bigr)&\geq
\tau_{\min}
\mathbb{P}\bigl(
\theta_1(t)>y_i,\,
Q_t
\mid \mathcal{H}_{t-1},E_i^\theta(t)
\bigr)\\
&=
\tau_{\min}
\mathbb{P}\bigl(
\theta_1(t)>y_i
\mid \mathcal{H}_{t-1}
\bigr)
\mathbb{P}\bigl(
Q_t
\mid \mathcal{H}_{t-1},E_i^\theta(t)
\bigr)\\
&=
\tau_{\min}p_{i,t}
\mathbb{P}\bigl(
Q_t
\mid \mathcal{H}_{t-1},E_i^\theta(t)
\bigr).
\end{align*}
Combining the two bounds gives, again for $\mathcal{H}_{t-1}$ at which event $G_t$ occurs, then:
\begin{align*}
\mathbb{P}\bigl(
a_t^c=i,a_t^a=i
\mid \mathcal{H}_{t-1},E_i^\theta(t)
\bigr)
&\leq
\frac{1-p_{i,t}}
{\tau_{\min}p_{i,t}}
\mathbb{P}\bigl(
a_t^c=1,a_t^a=1
\mid \mathcal{H}_{t-1},E_i^\theta(t)
\bigr).
\end{align*}
Multiplying the preceding inequality by
\[
\mathbf 1\{G_t\}
\mathbb P\bigl(E_i^\theta(t)\mid\mathcal H_{t-1}\bigr)
\]
gives
\begin{align*}
\mathbb P\bigl(
a_t^c=a_t^a=i,\,
\tau_t>\tau_{\min},\,
E_i^\mu(t),\,
E_i^\theta(t)
\mid\mathcal H_{t-1}
\bigr)\leq
\frac{1-p_{i,t}}{\tau_{\min}p_{i,t}}
\mathbb P\bigl(
a_t^c=a_t^a=1,\,
\tau_t>\tau_{\min},\,
E_i^\mu(t),\,
E_i^\theta(t)
\mid\mathcal H_{t-1}
\bigr),
\end{align*}
which proves the claim.
\end{proof}

We also consider Lemma 2.9 of \cite{agrawal2017near}, which holds true for a Beta-Bernoulli Bandit selection mechanism of $\theta_i(t) \sim \text{Beta}(S_i(t-1)+1, F_i(t-1)+1)$ and which we will claim also holds for our expanded history $\mathcal{H}_{t-1}$ (Note that their original filtration $\mathcal{F}_{t-1}:= \{(a_s^c, r_s) \forall s \leq t-1\}$. 

\begin{lemma}[Beta--Bernoulli concentration]
\label{lem:modified-ts-lemma-2b}
Fix a suboptimal arm $i\neq1$. Let
\[
r_{1,1},r_{1,2},\ldots
\overset{\mathrm{i.i.d.}}{\sim}
\operatorname{Bernoulli}(\mu_1)
\]
denote the pull-indexed reward sequence of arm $1$, where
$r_{1,k}$ is the reward associated with the $k$-th total pull of
arm $1$, including initialization. Define
\[
S_{1,k}:=\sum_{\ell=1}^k r_{1,\ell}.
\]
Given $S_{1,k}$, let
\[
\theta_{1,k}
\sim
\operatorname{Beta}
\big(
S_{1,k}+1,\,
k-S_{1,k}+1
\big),
\]
and define
\[
\bar p_{i,k}
:=
\mathbb P\big(
\theta_{1,k}>y_i
\mid S_{1,k}
\big).
\]

Let
\[
\Delta_i':=\mu_1-y_i,
\qquad
D_i:=d(y_i,\mu_1).
\]
Then there exists a universal numerical constant $C>0$ such that,
for every $k\geq1$,
\[
\mathbb E\left[
\frac{1}{\bar p_{i,k}}-1
\right]
\leq
\begin{cases}
\displaystyle
\frac{3}{\Delta_i'},
&
k<\dfrac{8}{\Delta_i'},
\\[1.25em]
\displaystyle
C\left(
\exp\left(-\frac{(\Delta_i')^2k}{2}\right)
+
\frac{\exp(-D_i k)}
{(k+1)(\Delta_i')^2}
+
\frac{1}
{\exp\left((\Delta_i')^2k/4\right)-1}
\right),
&
k\geq\dfrac{8}{\Delta_i'}.
\end{cases}
\]
\end{lemma}

\begin{proof}
Conditional on $S_{1,k}=s$, we have
\[
\theta_{1,k}
\sim
\operatorname{Beta}(s+1,k-s+1).
\]
Therefore, by the Beta--Binomial identity,
\begin{align*}
\bar p_{i,k}
&=
\mathbb P\big(
\theta_{1,k}>y_i
\mid S_{1,k}
\big)\\
&=
1-
F_{S_{1,k}+1,k-S_{1,k}+1}^{\mathrm{Beta}}(y_i)\\
&=
F_{k+1,y_i}^{B}(S_{1,k}).
\end{align*}

Moreover, since the pull-indexed rewards of arm $1$ are i.i.d.
Bernoulli$(\mu_1)$,
\[
S_{1,k}\sim\operatorname{Binomial}(k,\mu_1).
\]
Consequently,
\begin{align*}
\mathbb E\left[
\frac{1}{\bar p_{i,k}}
\right]
&=
\sum_{s=0}^k
\mathbb P(S_{1,k}=s)
\frac{1}{F_{k+1,y_i}^{B}(s)}\\
&=
\sum_{s=0}^k
\frac{f_{k,\mu_1}^{B}(s)}
{F_{k+1,y_i}^{B}(s)}.
\end{align*}

This is the same Beta--Binomial expression that appears in the
standard Thompson-sampling concentration analysis. Applying the
corresponding numerical estimates gives
\[
\mathbb E\left[
\frac{1}{\bar p_{i,k}}
\right]
\leq
\begin{cases}
\displaystyle
1+\frac{3}{\Delta_i'},
&
k<\dfrac{8}{\Delta_i'},
\\[1.25em]
\displaystyle
1+
C\left(
\exp\left(-\frac{(\Delta_i')^2k}{2}\right)
+
\frac{\exp(-D_i k)}
{(k+1)(\Delta_i')^2}
+
\frac{1}
{\exp\left((\Delta_i')^2k/4\right)-1}
\right),
&
k\geq\dfrac{8}{\Delta_i'}.
\end{cases}
\]
Subtracting $1$ from both sides proves the claim.
\end{proof}

\begin{lemma}
    \label{lem:modified-ts-lemma-1}
        For $i\neq 1$, we have:
         \begin{align*}
    &\sum_{t=1}^T 
    \mathbb{P}\big(
    a_t^c=i,a_t^a=i,\tau_t>\tau_{\min},E_i^\mu(t),E_i^\theta(t)
    \big)
    \le
    \frac{1}{\tau_{\min}}\big(\frac{24}{\Delta_i'^2}
    +
    \mathcal{O}\left(
    \frac{1}{\Delta_i'^2}
    +
    \frac{1}{\Delta_i'^2D_i}
    +
    \frac{1}{\Delta_i'^4}
    \right)\big)
    \end{align*}
    where the order notation hides constants not dependent on $\Delta_i$ and the time-horizon $T$.
    \end{lemma} 
    \begin{proof}

First, let $Z_t:= \mathbf{1}(a_t^c=a_t^a=1, \tau_t>\tau_{\min}, E_i^\mu(t), E_i^\theta(t))$. By the tower property of expectations, and applying \Cref{lem:modified-ts-lemma-2a}, we get:

 \begin{align*}
    \sum_{t=1}^T 
    \mathbb{P}\big(
    a_t^c=i,a_t^a=i,\tau_t>\tau_{\min},
    E_i^\mu(t),E_i^\theta(t)
    \big) \leq \frac{1}{\tau_{\min}} \sum_{t=1}^T \mathbb{E} [(\frac{1}{p_{i,t}}-1)Z_t]
\end{align*}

    For each $k\in\{1,\ldots,T\}$, define
    \[
    \mathcal I_k:=\{t\in[T]:n_1(t-1)=k\}.
    \]
    Recall from \Cref{lem:modified-ts-lemma-2b} that
    \[
    S_{1,k}:=\sum_{\ell=1}^k r_{1,\ell},
    \qquad
    \bar p_{i,k}:=F_{k+1,y_i}^{B}(S_{1,k}).
    \]
    For every $t\in\mathcal I_k$, the posterior of arm $1$ is based on
    exactly the first $k$ observations, and therefore
    \[
    p_{i,t}=\bar p_{i,k}.
    \]
    Hence:
    \[ \frac{1}{\tau_{\min}} \sum_{t=1}^T \mathbb{E} [(\frac{1}{p_{i,t}}-1)Z_t] \leq \frac{1}{\tau_{\min}} \mathbb{E} [(\sum_{k=1}^T (\frac{1}{\bar{p}_{i,k}}-1)\sum_{t \in \mathcal I_k}Z_t)]\]

    For each fixed \(k\), the inner sum is at most one. Indeed, on the interval
    \(\mathcal I_k\), arm \(1\) can be chosen at most once, as $n_1(t-1) = k$, for all $t \in \mathcal I_k$. Thus,
    $\sum_{t\in\mathcal I_k}
    Z_t
    \le 1$.
    Hence,
    \begin{align*}
    \sum_{t=1}^T 
    \mathbb{P}\big(
    a_t^c=i,a_t^a=i,\tau_t>\tau_{\min},
    E_i^\mu(t),E_i^\theta(t)
    \big) \leq 
    \frac{1}{\tau_{\min}} \mathbb{E} [(\sum_{k=1}^T (\frac{1}{\bar{p}_{i,k}}-1)\sum_{t \in \mathcal I_k}Z_t)]
    \leq
    \frac{1}{\tau_{\min}}
    \sum_{k=1}^{T}
    \mathbb{E}\left[
    \frac{1}{\bar{p}_{i, k}}-1
    \right].
    \end{align*}
    By \Cref{lem:modified-ts-lemma-2b}:
    \begin{align*}
    \sum_{k=1}^{T}
    \mathbb{E}\left[
    \frac{1}{\bar{p}_{i,k}}-1
    \right] 
    &\leq
\sum_{\substack{k\geq1\\k<8/\Delta_i'}}
\frac{3}{\Delta_i'}+
\sum_{\substack{k\geq1\\k\geq8/\Delta_i'}}^{T}
\mathcal O\left(
e^{-(\Delta_i')^2k/2}
+
\frac{e^{-D_i k}}{(k+1)(\Delta_i')^2}
+
\frac{1}{e^{(\Delta_i')^2k/4}-1}
\right)\\
&\leq
\frac{24}{(\Delta_i')^2}
+
\mathcal O\left(
\frac{1}{(\Delta_i')^2}
+
\frac{1}{(\Delta_i')^2D_i}
+
\frac{1}{(\Delta_i')^4}
\right).
    \end{align*}
    Therefore, for a fixed instance,
    \begin{align*}
    &\sum_{t=1}^T 
    \mathbb{P}\big(
    a_t^c=i,a_t^a=i,\tau_t>\tau_{\min},E_i^\mu(t),E_i^\theta(t)
    \big)
    \le
    \frac{1}{\tau_{\min}}\big(\frac{24}{\Delta_i'^2}
    +
    \mathcal{O}\left(
    \frac{1}{\Delta_i'^2}
    +
    \frac{1}{\Delta_i'^2D_i}
    +
    \frac{1}{\Delta_i'^4}
    \right)\big)
    \end{align*}
    \end{proof}

    \begin{lemma}
    \label{lem:modified-ts-lemma-2}
    
    Fix $i\neq 1$ and let
    $$
    L_i(T)
    :=
    \frac{\ln T}{d(x_i,y_i)}.
    $$
    Then
    $$
    \sum_{t=1}^T
    \mathbb{P}\big(
    a_t^c=i,\,
    a_t^a=i,\,
    \tau_t>\tau_{\min},\,
    E_i^\mu(t),\,
    \overline{E_i^\theta(t)}
    \big)
    \leq
    L_i(T)+1.
    $$
    \end{lemma}

\begin{proof}
Dropping the high-trust condition gives
\begin{align*}
&\sum_{t=1}^T
\mathbb{P}\big(
a_t^c=i,\,
a_t^a=i,\,
\tau_t>\tau_{\min},\,
E_i^\mu(t),\,
\overline{E_i^\theta(t)}
\big)\leq
\sum_{t=1}^T
\mathbb{P}\big(
a_t^c=i,\,
a_t^a=i,\,
E_i^\mu(t),\,
\overline{E_i^\theta(t)}
\big).
\end{align*}

We split the latter sum according to whether
$n_i(t-1)+1\leq L_i(T)$:
\begin{align*}
&\sum_{t=1}^T
\mathbb{P}\big(
a_t^c=i,\,
a_t^a=i,\,
E_i^\mu(t),\,
\overline{E_i^\theta(t)}
\big)\\
&=
\sum_{t=1}^T
\mathbb{P}\big(
a_t^c=i,\,
a_t^a=i,\,
n_i(t-1)+1\leq L_i(T),\,
E_i^\mu(t),\,
\overline{E_i^\theta(t)}
\big)\\
&\quad+
\sum_{t=1}^T
\mathbb{P}\big(
a_t^c=i,\,
a_t^a=i,\,
n_i(t-1)+1>L_i(T),\,
E_i^\mu(t),\,
\overline{E_i^\theta(t)}
\big).
\end{align*}

For the first sum, every counted round satisfies $a_t^c=i$, and hence
increments $n_i$. Consequently,
$$
\sum_{t=1}^T
\mathbf 1\big\{
a_t^c=i,\,
n_i(t-1)+1\leq L_i(T)
\big\}
\leq
L_i(T).
$$
It remains to bound the second sum. Define the
$\mathcal H_{t-1}$-measurable event
$$
B_t
:=
\{n_i(t-1)+1>L_i(T)\}
\cap
E_i^\mu(t).
$$
By the tower property,
\begin{align*}
&\sum_{t=1}^T
\mathbb{P}\big(
a_t^c=i,\,
a_t^a=i,\,
B_t,\,
\overline{E_i^\theta(t)}
\big)=
\sum_{t=1}^T
\mathbb E\left[
\mathbf 1\{B_t\}
\mathbb{P}\big(
a_t^c=i,\,
a_t^a=i,\,
\overline{E_i^\theta(t)}
\mid
\mathcal H_{t-1}
\big)
\right]\leq
\sum_{t=1}^T
\mathbb E\left[
\mathbf 1\{B_t\}
\mathbb{P}\big(
\overline{E_i^\theta(t)}
\mid
\mathcal H_{t-1}
\big)
\right].
\end{align*}

Fix a realization of $\mathcal H_{t-1}$ for which $B_t$ occurs, and define
$$
n:=n_i(t-1),
\qquad
S:=S_i(t-1).
$$
The posterior sample at round $t$ satisfies
$$
\theta_i(t)\mid\mathcal H_{t-1}
\sim
\operatorname{Beta}(S+1,n-S+1).
$$
Therefore, by the Beta-Binomial identity (see \Cref{fact:beta-binomial}),
\begin{align*}
\mathbb{P}\big(
\theta_i(t)>y_i
\mid
\mathcal H_{t-1}
\big)
&=
F_{n+1,y_i}^{B}(S).
\end{align*}

On the event $E_i^\mu(t)$,
$$
\widetilde\mu_i(t)
=
\frac{S_i(t-1)}{n_i(t-1)+1}
=
\frac{S}{n+1}
\leq x_i, \quad \implies \quad S\leq x_i(n+1).$$
Since a binomial distribution function is nondecreasing in its argument,
\begin{align*}
F_{n+1,y_i}^{B}(S)
&\leq
F_{n+1,y_i}^{B}
\left(
 x_i(n+1)
\right)\leq
\exp\left(
-(n+1)d(x_i,y_i)
\right),
\end{align*}
where the last inequality follows from the Chernoff-Hoeffding bound for
$x_i<y_i$ (i.e. Fact 1. of \cite{agrawal2017near}). Moreover, on $B_t$,
$
n+1>L_i(T),
$
and hence
\begin{align*}
\mathbb{P}\big(
\theta_i(t)>y_i
\mid
\mathcal H_{t-1}
\big)\leq
\exp\left(
-(n+1)d(x_i,y_i)
\right)\leq
\exp\left(
-L_i(T)d(x_i,y_i)
\right)=
\frac{1}{T}.
\end{align*}

It follows that
\begin{align*}
\sum_{t=1}^T
\mathbb{P}\big(
a_t^c=i,\,
a_t^a=i,\,
B_t,\,
\overline{E_i^\theta(t)}
\big) \leq 
\sum_{t=1}^T
\mathbb E\left[
\mathbf 1\{B_t\}
\mathbb{P}\big(
\overline{E_i^\theta(t)}
\mid
\mathcal H_{t-1}
\big)
\right]\leq
\sum_{t=1}^T\frac{1}{T}
=
1.
\end{align*}

Combining the upper bounds for the two terms yields
$$
\sum_{t=1}^T
\mathbb{P}\big(
a_t^c=i,\,
a_t^a=i,\,
\tau_t>\tau_{\min},\,
E_i^\mu(t),\,
\overline{E_i^\theta(t)}
\big)
\leq
L_i(T)+1.
$$
\end{proof}

   \begin{lemma}
\label{lem:modified-ts-lemma-3}
For $i\neq1$, we have
\[
\sum_{t=1}^T
\mathbb P\big(
a_t^c=i,\,
a_t^a=i,\,
\tau_t>\tau_{\min},\,
\overline{E_i^\mu(t)}
\big)
\leq
1+\frac{1}{d(x_i,\mu_i)}.
\]
\end{lemma}

\begin{proof}
Observe first that
\[
\{
a_t^c=i,\,
a_t^a=i,\,
\tau_t>\tau_{\min},\,
\overline{E_i^\mu(t)}
\}
\subseteq
\{
a_t^c=i,\,
\overline{E_i^\mu(t)}
\}.
\]
Therefore,
\begin{align*}
&\sum_{t=1}^T
\mathbb P\big(
a_t^c=i,\,
a_t^a=i,\,
\tau_t>\tau_{\min},\,
\overline{E_i^\mu(t)}
\big)\leq
\mathbb E\left[
\sum_{t=1}^T
\mathbf 1\{a_t^c=i\}
\mathbf 1\{\overline{E_i^\mu(t)}\}
\right].
\end{align*}

Let
\[
\rho_1^i:=0,
\qquad
\rho_k^i
:=
\inf\{t\geq1:n_i(t)=k\},
\quad k\geq2,
\]
with the convention that $\inf\varnothing=\infty$.
Thus, $\rho_k^i$ is the time of the $k$-th total pull of arm $i$,
including initialization. Let $S_{i,k}$ denote the number of successes among the first $k$
total pulls of arm $i$, including initialization. Each interaction
round in which arm $i$ is chosen (i.e. $a_t^c=i$) is uniquely equal to
$\rho_{k+1}$ for some $k\in\{1,\ldots,T\}$. Hence
\begin{align*}
&\mathbb E\left[
\sum_{t=1}^T
\mathbf 1\{a_t^c=i\}
\mathbf 1\{\overline{E_i^\mu(t)}\}
\right]=
\mathbb E\left[
\sum_{k=1}^{T}
\mathbf 1\{\rho_{k+1}^i\leq T\}
\mathbf 1\left\{
\frac{S_{i,k}}{k+1}>x_i
\right\}
\right].
\end{align*}
Indeed, immediately before round $\rho_{k+1}$, arm $i$ has been
observed exactly $k$ times, so
\[
n_i(\rho_{k+1}^i-1)=k, \quad \text{and} \quad
\widetilde\mu_i(\rho_{k+1}^i)
=
\frac{S_i(\rho_{k+1}^i-1)}{k+1}
=
\frac{S_{i,k}}{k+1}.
\]

Dropping the event $\{\rho_{k+1}^i\leq T\}$ and using
\[
\frac{S_{i,k}}{k+1}
\leq
\frac{S_{i,k}}{k}
\]
gives
\begin{align*}
&\mathbb E\left[
\sum_{t=1}^T
\mathbf 1\{a_t^c=i\}
\mathbf 1\{\overline{E_i^\mu(t)}\}
\right] \leq
\sum_{k=1}^{T}
\mathbb P\left(
\frac{S_{i,k}}{k}>x_i
\right).
\end{align*}

The rewards on successive actual pulls of arm $i$ are i.i.d.
Bernoulli$(\mu_i)$, so $S_{i,k}\sim\operatorname{Binomial}(k,\mu_i)$. Since $x_i>\mu_i$, the Chernoff-Hoeffding bound (Fact 1 of \cite{agrawal2017near}) gives
\[
\mathbb P\left(
\frac{S_{i,k}}{k}>x_i
\right)
\leq
\exp\bigl(-k d(x_i,\mu_i)\bigr).
\]
Consequently,
\begin{align*}
\sum_{k=1}^{T}
\mathbb P\left(
\frac{S_{i,k}}{k}>x_i
\right)\leq
\sum_{k=1}^{T}
\exp\bigl(-k d(x_i,\mu_i)\bigr)\leq
\frac{1}{e^{d(x_i,\mu_i)}-1}\leq
\frac{1}{d(x_i,\mu_i)}\leq
1+\frac{1}{d(x_i,\mu_i)}.
\end{align*}
This proves the claim.
\end{proof}

    \begin{fact}[Beta-Binomial Identity:]
    \label{fact:beta-binomial}
    For parameters, $\alpha, \beta \in \mathbb{Z}_{+}$, we have, for $y\in [0,1]$: $F^{\text{beta}}_{\alpha, \beta}(y) =1-F^{B}_{\alpha+ \beta-1, y}(\alpha-1)$.
    \end{fact}